%% file: main.tex
\documentclass[a4paper, 11pt]{article}
\ifdefined\pdfoutput\pdfoutput=1\fi 
\usepackage{etoolbox,verbatim}

\newtoggle{arxiv}
\toggletrue{arxiv}

\newtoggle{customthms}
\toggletrue{customthms}

\newtoggle{colt}
\togglefalse{colt}

\newtoggle{final}
\toggletrue{final}

\newtoggle{toc}
\toggletrue{toc}

\input{preamble/_preamble_includes}

\title{
\ourmodel: Real-Time, Long-Context Robot Intelligence
}

\author{
Haoru Xue\textsuperscript{1,3*},
Tonghe Zhang\textsuperscript{2,3*},
Douglas Chen\textsuperscript{2,3*},
Wenli Xiao\textsuperscript{2,3*}, \\
Chaoyi Pan\textsuperscript{2,3},
Ziqi Pang\textsuperscript{3},
Toru Lin\textsuperscript{3},
Sumedh Sontakke\textsuperscript{3}, \\
Max Fu\textsuperscript{1},
Ken Goldberg\textsuperscript{1},
Pieter Abbeel\textsuperscript{1,3},
Rocky Duan\textsuperscript{3}, \\
Peter Chen\textsuperscript{3},
Max Simchowitz\textsuperscript{2,3},
Shankar Sastry\textsuperscript{1},
Guanya Shi\textsuperscript{2,3} \\
\vspace{-.3em}
\rule{.38\textwidth}{.7pt}
\\
\footnotesize
\textsuperscript{1}UC Berkeley \quad
\textsuperscript{2}Carnegie Mellon University \quad
\textsuperscript{3}Amazon FAR \\[-0.2em]
\footnotesize
\textsuperscript{*}Equal contribution; work performed during an internship at Amazon FAR.
}

\date{December 15, 2026}
\paperwebsite{https://ora-omni.github.io}
\papercode{https://github.com/amazon-far/Ora}
\metadata[Weights]{\url{https://huggingface.co/collections/Amazon-FAR/ora}}
\metadata[Playground]{\url{https://huggingface.co/spaces/Amazon-FAR/Ora}}

\begin{document}

\begin{tcolorbox}[
    colback=omniPaper, colframe=omniFaint, 
    boxrule=0pt,
    arc=2mm
  ]
  \maketitle
  \tcbline
  \input{body/teaser_fig}
  \tcbline
  \makeatletter
  \ifdefempty{\metadatalist}{}{\metadatalist\par}
  \makeatother
\end{tcolorbox}

\begin{abstract}
  \input{body/abstract}

\end{abstract}


\iftoggle{toc}{
  \newpage
  {\hypersetup{linkcolor=black}\tableofcontents}
  \newpage
}{}


\input{body/intro}
\input{body/overview}
\input{body/capabilities}
\input{body/evaluation}

\input{body/architecture}
\input{body/data}

\input{body/training}
\input{body/infrastructure}

\input{body/conclusion}
\input{body/related}

\newpage
\bibliographystyle{plainnat}
\bibliography{refs}


\newpage
\appendix
\input{body/appendix}

\end{document}

%% file: preamble/_preamble_includes.tex
\input{preamble/color_defs}
\input{preamble/header}

\input{preamble/theorem_styles}
\input{preamble/characters}
\input{preamble/general_macros}
\input{preamble/specific_macros}
\input{preamble/brand_style}

\iftoggle{final}
{\usepackage[suppress]{preamble/color-edits}}
{\usepackage{preamble/color-edits}}
\input{preamble/comment_macros}

\iftoggle{arxiv}
{
\input{preamble/arxiv_title}
}
{}

%% file: preamble/color_defs.tex
\usepackage{xcolor}
\usepackage{tcolorbox}
\input{preamble/brand_colors}
\tcbuselibrary{skins,breakable}

\tcbset{
  aibox/.style={
      width=\linewidth,
      top=6pt,
      bottom=2pt,
      left=4pt,
      right=4pt,
      colback=omniPaper,
      colframe=omniInk,
      boxrule=0.5pt,
      arc=1.5pt,
      colbacktitle=omniPaper,
      coltitle=omniMuted,
      fonttitle=\sffamily\small,
      enhanced,
      center,
      attach boxed title to top left={yshift=-0.1in,xshift=0.15in},
      boxed title style={boxrule=0pt,colframe=omniPaper,colback=omniPaper},
    }
}
\newtcolorbox{AIbox}[2][]{aibox,title=#2,#1}

\colorlet{primalcolor}{omniTerracottaDeep}
\colorlet{contrarycolor}{omniSlate}
\colorlet{primaldarkcolor}{omniOchreDeep}
\colorlet{contrarydarkcolor}{omniSlate}
\colorlet{irongray}{omniFaint}
\colorlet{steelgray}{omniPaper}
\newcommand{\linkcolor}{omniSlate}
\newcommand{\urlcolor}{omniSlate}
\newcommand{\citecolor}{omniSlate}

\newcommand{\thmcolordark}{omniOchreDeep}


%% file: preamble/brand_colors.tex
\definecolor{omniPaper}{HTML}{F4F2EC}      
\definecolor{omniInk}{HTML}{1D1B18}        
\definecolor{omniMuted}{HTML}{615C55}      
\definecolor{omniFaint}{HTML}{958F85}      
\definecolor{omniHairline}{HTML}{ECE8DF}   

\definecolor{omniOchre}{HTML}{B07C06}      
\definecolor{omniSlate}{HTML}{37649E}      
\definecolor{omniSage}{HTML}{3D936A}       
\definecolor{omniTerracotta}{HTML}{CF5F33} 

\definecolor{omniOchreTint}{HTML}{FBF1D6}      
\definecolor{omniModel}{HTML}{E8C464}          
\definecolor{omniOchreDeep}{HTML}{8F6200}      
\definecolor{omniTerracottaDeep}{HTML}{A8461F} 

%% file: preamble/header.tex
\usepackage{iftex}
\ifpdftex\usepackage[T1]{fontenc}\fi 

\usepackage{natbib}
\usepackage{amssymb,upgreek,bm}
\usepackage{mathtools}
\usepackage[english]{babel}
\usepackage{multirow,tcolorbox,tikz-cd,turnstile,xspace,xparse}
\usepackage{relsize,breakcites,appendix}
\usepackage{longtable,tablefootnote,booktabs,float,makecell}
\usepackage[normalem]{ulem}
\usepackage{tabu}
\usepackage[shortlabels]{enumitem}
\usepackage{footnote}
\usepackage{boxedminipage}
\usepackage{multirow,nicefrac}
\usepackage{verbatim} 
\usepackage{nicematrix}
\usepackage{subcaption}
\usepackage{siunitx}

\usepackage[colorlinks=true,linkcolor=\linkcolor,urlcolor=\urlcolor,citecolor=\citecolor,breaklinks]{hyperref}

\usepackage{prettyref}

\usepackage[capitalise,nameinlink]{cleveref}

\iftoggle{colt}{
    \DeclareRobustCommand{\qed}{
        \usepackage{thmtools}
        \ifmmode \mathqed
        \else
            \leavevmode\unskip\penalty9999 \hbox{}\nobreak\hfill
            \quad\hbox{\qedsymbol}%
        \fi
    }
}
{
    \usepackage{amsthm}

}
\usepackage{thm-restate}

\iftoggle{arxiv}
{
    \usepackage{mathrsfs}
    \usepackage[
        a4paper,
        top=1in,
        bottom=1in,
        left=1in,
        right=1in]{geometry}
    \usepackage[bitstream-charter]{mathdesign}
    
    \ifpdftex\usepackage[scaled=0.92]{PTSans}\fi
    \input{preamble/brand_fonts} 

    \usepackage{fullpage}
    \usepackage[noend]{algpseudocode}
    \usepackage{algorithm}

}
{
    \usepackage{mathrsfs}
}

\DeclareMathAlphabet{\mathbfsf}{\encodingdefault}{\sfdefault}{bx}{n}

\numberwithin{equation}{section}

\newcommand{\colorbold}[1]{\textbf{#1}}
\iftoggle{arxiv}
{
    
}
{
    
}

%% file: preamble/brand_fonts.tex


\usepackage{iftex}
\iftutex
  \usepackage[no-math]{fontspec}
  \setmainfont{XCharter}[
    Extension = .otf,
    UprightFont = *-Roman,
    ItalicFont = *-Italic,
    BoldFont = *-Bold,
    BoldItalicFont = *-BoldItalic,
  ]
  \setsansfont{PTS55F}[
    Extension = .ttf,
    ItalicFont = PTS56F,
    BoldFont = PTS75F,
    BoldItalicFont = PTS76F,
    Scale = 0.92,
  ]
  \setmonofont{PaperMono}[
    Path = fonts/,
    Extension = .otf,
    UprightFont = *-Regular,
    BoldFont = *-Medium,
    Scale = MatchLowercase,
  ]
  \newfontfamily\omniserif{Newsreader16pt}[
    Path = fonts/,
    Extension = .ttf,
    UprightFont = *-Regular,
    ItalicFont = *-Italic,
    Ligatures = TeX,
  ]
\else
  \newcommand{\omniserif}{} 
\fi

%% file: preamble/theorem_styles.tex
\usepackage{thmtools}

\makeatletter
\@ifundefined{newcounteralias}{}{%
  \let\omni@kernel@newcounteralias\newcounteralias
  \renewcommand\newcounteralias[2]{%
    \@ifundefined{c@#1}{\omni@kernel@newcounteralias{#1}{#2}}{}}%
}
\makeatother

\Crefname{equation}{Eq.}{Eqs.}
\Crefname{assumption}{Assumption}{Assumptions}
\Crefname{condition}{Condition}{Conditions}
\Crefname{claim}{Claim}{Claims}
\Crefname{property}{Property}{Properties}
\Crefname{construction}{Construction}{Constructions}

\declaretheoremstyle[
    headformat=\normalfont\textcolor{\thmcolordark}{\bfseries\NAME\,\NUMBER}\NOTE,%
    notefont={\normalfont\textcolor{\thmcolordark}{\bfseries}}, 
    notebraces={}{},
    bodyfont=\normalfont\itshape,
    spaceabove = 6pt,
    spacebelow = 6pt,
    ]{coloredthmversion}

\declaretheoremstyle[
    headformat=\normalfont\textcolor{\thmcolordark}{\bfseries\NAME\,\NUMBER}\NOTE,%
    bodyfont=\normalfont\itshape,
    spaceabove = 6pt,
    spacebelow = 6pt,
    ]{coloredthm}

\declaretheoremstyle[
    headformat=\normalfont\textcolor{\thmcolordark}{\bfseries\NAME\,\NUMBER}\NOTE,%
    bodyfont=\normalfont,
    spaceabove = 6pt,
    spacebelow = 6pt,
    ]{coloreddef}

\iftoggle{customthms}
{
    \theoremstyle{coloredthmversion}
}
{}

\iftoggle{customthms}{
  \theoremstyle{coloredthm}
  \newtheorem{theorem}{Theorem}
  \newtheorem{lemma}{Lemma}[section]
  \newtheorem{corollary}{Corollary}[section]
  \newtheorem{proposition}[lemma]{Proposition}
}
{}

\newtheorem*{thminformal*}{Informal Theorem}

\iftoggle{customthms}{
    \theoremstyle{coloreddef}
    \newtheorem{definition}{Definition}[section]

    \newtheorem{property}{Property}[section]
}
{
  
}

\newtheorem{assumption}{Assumption}[section]
\newtheorem{condition}{Condition}[section]

\makeatletter
\newcommand{\neutralize}[1]{\expandafter\let\csname c@#1\endcsname\count@}
\makeatother

\iftoggle{customthms}{
    \newtheoremstyle{named}{}{}{\itshape}{}{\bfseries}{}{.5em}{\Cref{#3} {\normalfont (informal)} }{}
    \theoremstyle{named}
    
    \theoremstyle{plain}
}
{}

\newtheorem*{theorem*}{Theorem}
\newtheorem*{lemma*}{Lemma}
\newtheorem*{corollary*}{Corollary}
\newtheorem*{proposition*}{Proposition}
\newtheorem*{claim*}{Claim}
\newtheorem*{fact*}{Fact}
\newtheorem*{observation*}{Observation}
\newtheorem*{definition*}{Definition}
\newtheorem*{remark*}{Remark}
\newtheorem*{example*}{Example}

%% file: preamble/characters.tex
\def\ddefloop#1{\ifx\ddefloop#1\else\ddef{#1}\expandafter\ddefloop\fi}
\def\ddef#1{\expandafter\def\csname bb#1\endcsname{\ensuremath{\mathbb{#1}}}}
\ddefloop ABCDEFGHIJKLMNOPQRSTUVWXYZ\ddefloop

\def\ddefloop#1{\ifx\ddefloop#1\else\ddef{#1}\expandafter\ddefloop\fi}
\def\ddef#1{\expandafter\def\csname frak#1\endcsname{\ensuremath{\mathfrak{#1}}}}
\ddefloop ABCDEFGHIJKLMNOPQRSTUVWXYZ\ddefloop

\def\ddefloop#1{\ifx\ddefloop#1\else\ddef{#1}\expandafter\ddefloop\fi}
\def\ddef#1{\expandafter\def\csname fr#1\endcsname{\ensuremath{\mathfrak{#1}}}}
\ddefloop ABCDEFGHIJKLMNOPQRSTUVWXYZ\ddefloop

\def\ddefloop#1{\ifx\ddefloop#1\else\ddef{#1}\expandafter\ddefloop\fi}
\def\ddef#1{\expandafter\def\csname eul#1\endcsname{\ensuremath{\EuScript{#1}}}}
\ddefloop ABCDEFGHIJKLMNOPQRSTUVWXYZ\ddefloop

\def\ddefloop#1{\ifx\ddefloop#1\else\ddef{#1}\expandafter\ddefloop\fi}
\def\ddef#1{\expandafter\def\csname scr#1\endcsname{\ensuremath{\mathscr{#1}}}}
\ddefloop ABCDEFGHIJKLMNOPQRSTUVWXYZ\ddefloop

\def\ddefloop#1{\ifx\ddefloop#1\else\ddef{#1}\expandafter\ddefloop\fi}
\def\ddef#1{\expandafter\def\csname b#1\endcsname{\ensuremath{\mathbf{#1}}}}
\ddefloop ABCDEFGHIJKLMNOPQRSTUVWXYZ\ddefloop

\def\ddefloop#1{\ifx\ddefloop#1\else\ddef{#1}\expandafter\ddefloop\fi}
\def\ddef#1{\expandafter\def\csname bhat#1\endcsname{\ensuremath{\hat{\mathbf{#1}}}}}
\ddefloop ABCDEFGHIJKLMNOPQRSTUVWXYZ\ddefloop

\def\ddefloop#1{\ifx\ddefloop#1\else\ddef{#1}\expandafter\ddefloop\fi}
\def\ddef#1{\expandafter\def\csname btil#1\endcsname{\ensuremath{\tilde{\mathbf{#1}}}}}
\ddefloop ABCDEFGHIJKLMNOPQRSTUVWXYZ\ddefloop

\def\ddefloop#1{\ifx\ddefloop#1\else\ddef{#1}\expandafter\ddefloop\fi}
\def\ddef#1{\expandafter\def\csname bst#1\endcsname{\ensuremath{\mathbf{#1}^\star}}}
\ddefloop ABCDEFGHIJKLMNOPQRSTUVWXYZ\ddefloop

\def\ddefloop#1{\ifx\ddefloop#1\else\ddef{#1}\expandafter\ddefloop\fi}
\def\ddef#1{\expandafter\def\csname bst#1\endcsname{\ensuremath{\mathbf{#1}^\star}}}
\ddefloop abcdeghijklmnopqrstuvwxyz\ddefloop

\def\ddefloop#1{\ifx\ddefloop#1\else\ddef{#1}\expandafter\ddefloop\fi}
\def\ddef#1{\expandafter\def\csname bhat#1\endcsname{\ensuremath{\hat{\mathbf{#1}}}}}
\ddefloop abcdefghijklmnopqrstuvwxyz\ddefloop

\def\ddefloop#1{\ifx\ddefloop#1\else\ddef{#1}\expandafter\ddefloop\fi}
\def\ddef#1{\expandafter\def\csname b#1\endcsname{\ensuremath{\mathbf{#1}}}}
\ddefloop abcdeghijklnopqrstuvwxyz\ddefloop

\def\ddefloop#1{\ifx\ddefloop#1\else\ddef{#1}\expandafter\ddefloop\fi}
\def\ddef#1{\expandafter\def\csname barb#1\endcsname{\ensuremath{\bar{\mathbf{#1}}}}}
\ddefloop abcdefghijklmnopqrstuvwxyz\ddefloop

\def\ddef#1{\expandafter\def\csname c#1\endcsname{\ensuremath{\mathcal{#1}}}}
\ddefloop ABCDEFGHIJKLMNOPQRSTUVWXYZ\ddefloop
\def\ddef#1{\expandafter\def\csname h#1\endcsname{\ensuremath{\widehat{#1}}}}
\ddefloop ABCDEFGHIJKLMNOPQRSTUVWXYZ\ddefloop
\def\ddef#1{\expandafter\def\csname hc#1\endcsname{\ensuremath{\widehat{\mathcal{#1}}}}}
\ddefloop ABCDEFGHIJKLMNOPQRSTUVWXYZ\ddefloop
\def\ddef#1{\expandafter\def\csname t#1\endcsname{\ensuremath{\widetilde{#1}}}}
\ddefloop ABCDEFGHIJKLMNOPQRSTUVWXYZ\ddefloop
\def\ddef#1{\expandafter\def\csname tc#1\endcsname{\ensuremath{\widetilde{\mathcal{#1}}}}}
\ddefloop ABCDEFGHIJKLMNOPQRSTUVWXYZ\ddefloop

%% file: preamble/general_macros.tex
\newcommand{\ballkr}[1][r]{\cB_{k}(r)}

\DeclareMathSymbol{\shortminus}{\mathbin}{AMSa}{"39}

\newcommand{\R}{\mathbb{R}}

\makeatletter
\newcommand\addtometadatalist[5][]{%
    \begingroup
    \if\relax#3\relax\def\sep{}\else\def\sep{#5}\fi
    \let\protect\@unexpandable@protect
    \xdef#3{\expandafter{#3}\sep #4[#1]{#2}}%
    \endgroup
}

\newcommand\metadatalist{}
\newcommand\metadataformat[2][]{{\small \textbf{#1:} #2}}
\newcommand\metadata[2][]{\addtometadatalist[#1]{#2}{\metadatalist}{\metadataformat}{\\}}
\makeatother

\newcommand{\paperwebsite}[1]{\metadata[Website]{\url{#1}}}
\newcommand{\papercode}[1]{\metadata[Code]{\url{#1}}}
\newcommand{\paperdocs}[1]{\metadata[Documentation]{\url{#1}}}
\newcommand{\paperblog}[1]{\metadata[Blog]{\url{#1}}}
\renewcommand\date[1]{\metadata[Date]{#1}}

%% file: preamble/specific_macros.tex
\newcommand{\ourfamily}{ROMA\xspace}                       
\newcommand{\ourfamilies}{ROMAs\xspace}                    
\newcommand{\ourfamilylong}{Realtime Omni Action Model\xspace}      
\newcommand{\ourfamilieslong}{Realtime Omni Action Models\xspace}   

\newcommand{\ourmodel}{Ora\xspace}                  

\newcommand{\figctrlhz}{6\,Hz}          
\newcommand{\figactionhz}{30\,Hz}       
\newcommand{\figchunk}{5}               
\newcommand{\figdeadline}{166.7\,ms}    
\newcommand{\figcodecsize}{12.6M}       
\newcommand{\figbackbonename}{Qwen3.5-9B}
\newcommand{\figcontext}{1M tokens ($\approx$\,5--10\,min, depending on camera resolution)}
\newcommand{\figblocks}{8}              
\newcommand{\figlayers}{32}
\newcommand{\figcodebook}{4096}         

\definecolor{forestgreen}{RGB}{34,139,34}
\definecolor{cmRoyalBlue}{HTML}{2F5DA8}
\definecolor{cmOrchid}{HTML}{B04FB0}
\definecolor{cmBurntOrange}{HTML}{D9731A}
\definecolor{cmTeal}{HTML}{1F8A8A}
\definecolor{cmMulberry}{HTML}{A3306E}
\definecolor{cmOliveGreen}{HTML}{6B7A1E}
\definecolor{cmBittersweet}{HTML}{C8513A}
\definecolor{cmCadetBlue}{HTML}{4C7F95}
\definecolor{cmPlum}{HTML}{7A3E8F}
\definecolor{cmSepia}{HTML}{7A4A2A}
\definecolor{cmNavyBlue}{HTML}{1F3A78}
\definecolor{cmMagenta}{HTML}{C2188F}
\definecolor{cmRedViolet}{HTML}{9E2F65}
\newcommand{\commenterlist}{}
\newcommand{\makecommenter}[3]{
  \expandafter\newcommand\csname #1\endcsname[1]{\iftoggle{final}{}{{\color{#3}\textbf{#2:} ##1}}}%
  \expandafter\def\expandafter\commenterlist\expandafter{\commenterlist
    \mbox{{\color{#3}\texttt{\textbackslash #1\{...\}}}~#2}\hspace{1.2em plus 0.5em}}}
\definecolor{forestgreen}{RGB}{34,139,34}
\makecommenter{tonghe}{Tonghe}{forestgreen}
\makecommenter{haoru}{Haoru}{cmRoyalBlue}
\makecommenter{douglas}{Douglas}{cmOrchid}
\makecommenter{wenli}{Wenli}{cmBurntOrange}
\makecommenter{chaoyi}{Chaoyi}{cmTeal}
\makecommenter{ziqi}{Ziqi}{cmMulberry}
\makecommenter{guanya}{Guanya}{cmOliveGreen}
\makecommenter{maxf}{Max Fu}{cmBittersweet}
\makecommenter{maxs}{Max Simchowitz}{cmCadetBlue}
\makecommenter{peter}{Peter}{cmPlum}
\makecommenter{pieter}{Pieter}{cmSepia}
\makecommenter{rocky}{Rocky}{cmNavyBlue}
\makecommenter{sumedh}{Sumedh}{cmMagenta}
\makecommenter{toru}{Toru}{cmRedViolet}

%% file: preamble/brand_style.tex
\usepackage{titlesec}

\usepackage[skip=0.55\baselineskip plus 2pt]{parskip}

\providecommand{\omniserif}{} 

\titleformat{\section}{\normalfont\omniserif\LARGE}{\textcolor{omniFaint}{\thesection}}{0.6em}{}
\titleformat{\subsection}{\normalfont\omniserif\Large}{\textcolor{omniFaint}{\thesubsection}}{0.6em}{}
\titleformat{\subsubsection}{\normalfont\omniserif\large\itshape}{\textcolor{omniFaint}{\upshape\thesubsubsection}}{0.6em}{}
\titlespacing*{\section}{0pt}{3.4ex plus 1ex minus .2ex}{1.4ex plus .2ex}
\titlespacing*{\subsection}{0pt}{2.6ex plus 1ex minus .2ex}{1.0ex plus .2ex}
\titlespacing*{\subsubsection}{0pt}{2.0ex plus .8ex minus .2ex}{0.8ex plus .2ex}

\newcommand{\colhead}[1]{{\color{omniMuted}\ttfamily\footnotesize #1}}
\newtcolorbox{takeaway}{
  colback=omniPaper, colframe=omniPaper, boxrule=0pt, arc=2mm,
  left=9pt, right=9pt, top=7pt, bottom=7pt,
  before skip=0.9\baselineskip, after skip=0.9\baselineskip
}

%% file: preamble/comment_macros.tex
\addauthor{hx}{blue}

\newcommand{\ignore}[1]{}

%% file: body/teaser_fig.tex

\begin{minipage}[t]{1.0\linewidth}
    \centering
    \includegraphics[width=\linewidth]{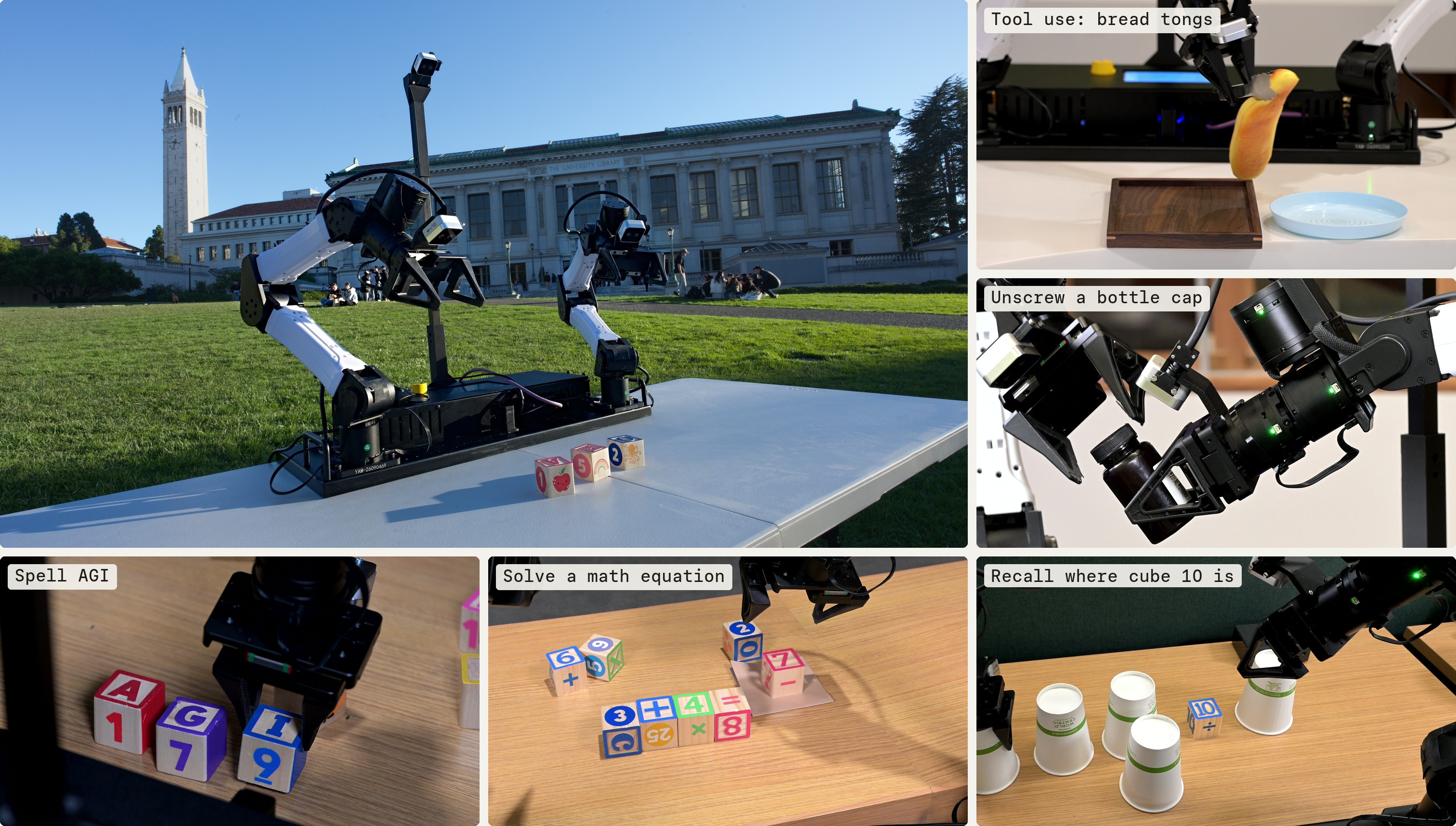}
\end{minipage}

%% file: body/abstract.tex


We introduce \ourmodel, a 9B-parameter \ourfamilylong (\ourfamily)---a new paradigm of multimodal, long-context robot foundation models that take text, images, and video as input and autoregressively generate natural-language reasoning and discrete robot actions in a single, interleaved token stream. Rather than bolting a separate action expert, diffusion head, or tool-calling harness onto a vision-language model, \ourmodel absorbs robot demonstrations directly inside \figbackbonename{} using five fixed discrete FSQ tokens per five-step \figactionhz{} bimanual chunk, deciding with its first output token at every \figctrlhz{} step whether to reason in camera-grounded text or act within a \figdeadline{} budget. Pairing hybrid Gated DeltaNet / full attention with exact-match training-time masking and inference-time KV eviction sustains 1M-token (5--10 minute) episodes, while DFlash2 speculative decoding hides reasoning latency behind execution. Because reasoning and actions share one vocabulary and exact token likelihoods, mid-training on 13.5k hours of grounded embodied reasoning and vision-language data, VLM-supervised \emph{Agentic DAgger}, and end-to-end on-policy reinforcement learning (Dr.~GRPO) run directly on standard LLM infrastructure (Megatron, Miles, and SGLang). From a single generalist checkpoint with no task-specific fine-tuning, \ourmodel follows unseen human video demonstrations in context, recalls objects seen minutes earlier, recovers from failed grasps, adapts to mid-episode human or VLM steering, and executes dexterous real-world bimanual skills. On independent zero-shot physical benchmarks on bimanual YAM robots (Dec.\ 2026), \ourmodel is the highest-scoring open-weights robot model on RoboColosseum (Open Bimanual YAM track, without fine-tuning) and RoboCurve RoboDojo-RC Tier~1 (53.5\% score in 32\,s, fastest of 19 tested systems), and anchors the real-time Pareto frontier on XDOF Ember-0 (44.7\% subtask completion in 3.1\,min at 0.13\,s prediction latency). In simulation, on-policy RL lifts task success from 45.3\% to 72.6\% across 29 ABC tasks (69.0\% in FP8 at 25.7\,s mean solved time under live \figactionhz{} control) and from 10.5\% to 36.2\% across 75 tabletop reasoning tasks, while retaining 65.5\% average accuracy across nine vision-language benchmarks (vs.\ 70.3\% for \figbackbonename{}, +1.3\,pp over pre-RL). We release model weights, training recipes, inference code, and an interactive playground.

%% file: body/intro.tex

\section{Introduction}
\label{sec:intro}


Robot foundation models (RFMs) need real-time multimodal intelligence: understanding long visual and conversational context, reasoning about task plans, and controlling physical embodiments with dexterity. Recent RFMs---including vision-language-action (VLA) models and world-action models (WAMs)---show that scaling robotics-specialized architectures on demonstration data yields strong direct control \citep{pi07,gr00t2}. Yet their generalization consistently lags behind the base vision-language models (VLMs) and world models they are built on: broad visual and semantic generality rarely survives the transition to a specialized action architecture \citep{lin2026cotraining,capx}.

Recent work in agentic robotics reinforces this gap. Paired with a code or tool-calling harness, off-the-shelf VLM agents already generalize broadly across manipulation tasks without any native action modality \citep{openrua,yuan2026robotuse}, and reasoning models can be trained to operate real robots through those same text interfaces \citep{tang2026native}. Although they still struggle with high-frequency dexterity, the rapid progress of VLMs in 3D modeling, mechanical design automation, and real-time computer use \citep{skydive2026} suggests that pure VLMs may soon close much of the gap in physical intelligence on their own.

This poses an existential challenge to today's specialized robot foundation models. Frontier VLMs ride proven scaling laws in parameters, compute, and data; bespoke RFM architectures have yet to demonstrate the same.

That does not make learning from demonstrations obsolete---it changes its role. Even as frontier models grow stronger, human demonstrations remain essential for two reasons. First, they provide a far more efficient prior for physical skills than discovering contact-rich control from scratch through code-as-policy search. Second, a native action representation remains critical for speed and expressiveness as degrees of freedom and control frequencies climb---especially on humanoids and dexterous hands.

\begin{takeaway}
\textbf{Absorb robot demonstrations inside a frontier VLM rather than bolting a separate robotics architecture onto it.} Representing actions as discrete tokens in the language model's own vocabulary maintains architectural parity with frontier VLMs, preserves general multimodal reasoning, and runs directly on standard LLM training and serving infrastructure.
\end{takeaway}

\begin{figure}[t]
    \centering
    \includegraphics[width=\textwidth]{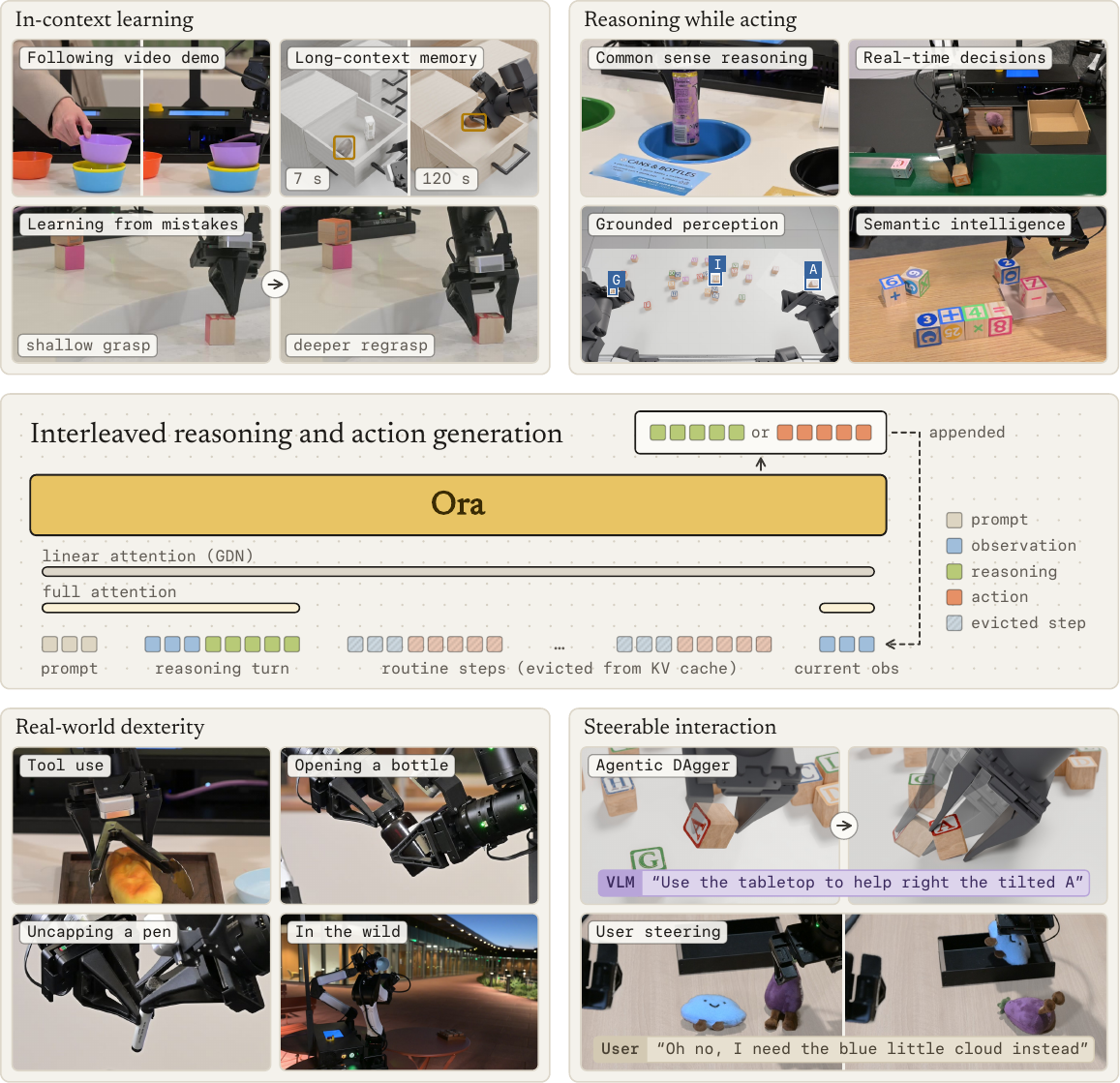}
    \caption{%
        \textbf{\ourmodel: one model over one interleaved token stream.}
        \emph{Center:} \ourmodel reads one stream of prompts, observations, reasoning and actions, and after each new observation emits reasoning or action tokens, which are appended to the stream (\Cref{sec:arch:stream}).
        \emph{Top left:} the whole episode is in context, so \ourmodel adapts within an episode as a VLM does within a conversation.
        \emph{Top right:} \ourmodel thinks in real time while it acts, mapping semantic intelligence to robot action.
        \emph{Bottom left:} \ourmodel learns dexterity from human demonstrations and encodes it in a latent action representation.
        \emph{Bottom right:} \ourmodel can be steered by a user or a VLM mid-episode, enabling large-scale, parallelizable Agentic DAgger in post-training.
    }
    \label{fig:main}
\end{figure}

We therefore introduce \textbf{\ourmodel}, a 9B-parameter generalist robot foundation model built directly on \figbackbonename{} that autoregressively interleaves textual reasoning and discrete robot actions in a single token stream (\Cref{fig:main}). At every control step, \ourmodel decides on its own whether to reason in text or emit dynamics-level action tokens that drive 30\,Hz bimanual control---\textbf{without any separate planner, action expert, or tool-calling layer}. We call this new paradigm of robot foundation models \textbf{\ourfamilieslong (\ourfamilies)}. \ourmodel advances physical intelligence along three dimensions:

\colorbold{In-Context Reasoning and Long-Horizon Memory.}
\ourmodel brings native VLM long-context capability to robot control: a 1M-token window covering 5--10 minutes (depending on camera resolution) of continuous visual, textual, and action history. Because reasoning and actions live in the same token stream, \ourmodel grounds its plans in its camera views and conditions motor execution directly on that reasoning. 
This allows a single generalist checkpoint to follow video demonstrations in context, recall objects seen minutes earlier, decompose multi-step tasks, verify its own progress, and recover from failed grasps (\Cref{sec:cap:icl,sec:cap:rea-time}), while vision-language co-training preserves semantic generalization to unseen tasks and environments.

\colorbold{Real-Time Interactive Steering.}
Trained on curated trajectories that tightly align language and action, \ourmodel follows fine-grained user specifications and adapts immediately when interrupted mid-episode to correct a mistake, update a goal, or answer a question, drawing inspiration from recent interaction-model formulations \citep{tml_interaction2026} (\Cref{sec:cap:action}). This makes \ourmodel a natural fast System~1 controllable by a human or by a stronger VLM acting as System~2 over minutes to hours. The same steerability accelerates post-training: in reinforcement learning, actions condition directly on sampled reasoning to explore distinct strategies; and for failures recoverable through verbal cues, a stronger VLM supervisor can steer rollouts in words rather than requiring a human teleoperator to intervene, enabling an automated on-policy data flywheel we call \emph{Agentic DAgger} (\Cref{sec:cap:action,sec:data:dagger}).

\colorbold{Scalable Architecture for Training and Inference.}
Compared with VLAs and WAMs, \ourmodel maintains architectural parity with conventional VLMs---with no separate action expert, external memory module, or diffusion/flow-matching head. In line with recent work on discrete action representations for robot control \citep{fast,galaxea_g05,oat2026,nac2026,yi2026discrete}, a compact 5-token discrete action interface delivers dynamics-level dexterity and supports FP8 quantization for real-time deployment with a modest accuracy gap relative to BF16 (69.0\% vs.\ 72.6\% on ABC; \Cref{sec:eval:action}), while decoupling per-step token budgets from actuator dimensionality for future extension to humanoids and dexterous hands \citep{sonic,leverb,vqace}. Because actions are ordinary discrete tokens, mid-training, on-policy reinforcement learning, and serving run directly on standard LLM infrastructure---Megatron, Miles, and SGLang (\Cref{sec:train:posttrain,sec:infrastructure}).

We demonstrate \ourmodel on real-world dexterous manipulation, third-party zero-shot physical benchmarks, 75 tabletop reasoning puzzles, nine general vision-language benchmarks, and the 29-task ABC simulation suite (Dec.\ 2026). On independent zero-shot real-world evaluations, \ourmodel defines the real-time Pareto frontier on both RoboCurve RoboDojo-RC Tier~1 (53.5\% score in 32\,s---fastest of 19 tested systems and top open-weights robot model; \citealp{robocurve2026}) and XDOF Ember-0 (44.7\% subtask completion in 3.1\,min at 0.13\,s latency, matching mid-tier frontier models 6$\times$ faster; \citealp{xdof_ember0}), and is the best-performing open-source RFM on RoboColosseum (Open Bimanual YAM track, without fine-tuning). In simulation, on-policy RL lifts a single generalist checkpoint from 45.3\% to 72.6\% task success on ABC in BF16 (69.0\% in FP8, 25.7\,s mean solved completion time and 0.24M input tokens at 30\,Hz) and from 10.5\% to 36.2\% on 75 tabletop reasoning tasks (49 of 75 solved), while \ourmodel retains 65.5\% average accuracy across nine vision-language benchmarks (vs.\ 70.3\% for \figbackbonename{}, recovering +1.3\,pp over the pre-RL checkpoint; \Cref{sec:evaluation}). We release model weights, training recipes, inference code, and an interactive playground.

%% file: body/overview.tex

\section{\ourmodel Overview}
\label{sec:overview}
\begin{figure}[t]
    \centering
    \includegraphics[width=\textwidth]{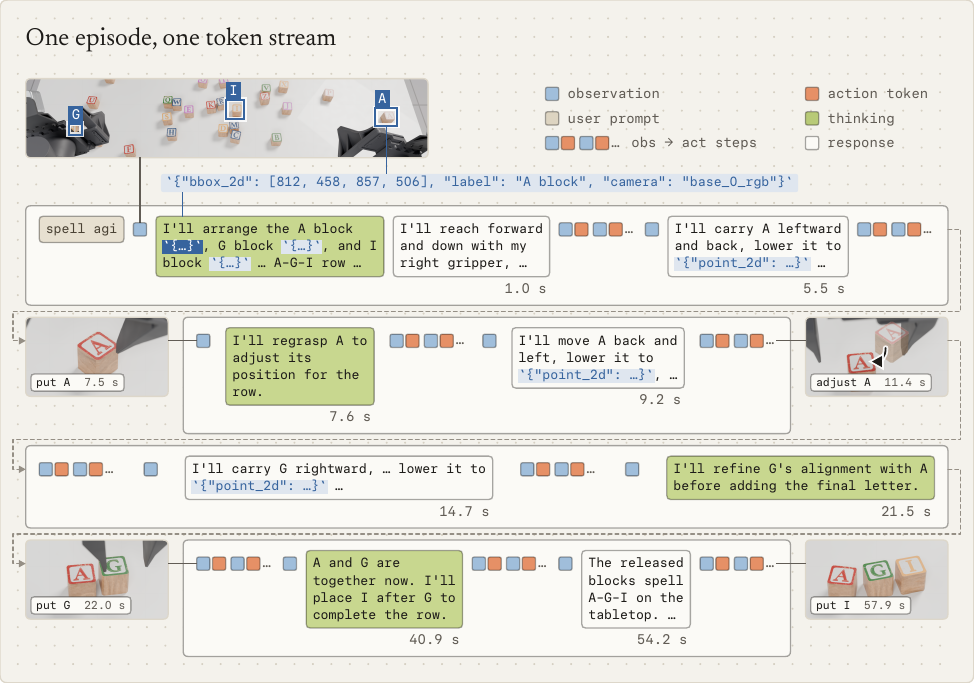}
    \caption{%
        \textbf{\ourmodel decides for itself when to think, and uses it to correct its own placements.}
        One Spell AGI episode in ABC simulation \citep{abc2026}, drawn as a single token stream read row by row. After each observation the model emits an action token or a text turn (green: thinking; white: response). Quotes are verbatim, with cuts marked \ldots{} and groundings shortened to \texttt{\{\ldots\}}. \ourmodel switches between reasoning and acting on its own, as needed.
    }
    \label{fig:spell-agi}
\end{figure}


\ourmodel is a \ourfamilylong (\ourfamily): a single autoregressive model that interleaves textual reasoning and robot actions in one continuous context to fulfill a user request (\Cref{fig:spell-agi}). It can reason while the robot executes the previous action chunk, collapsing the slow ``System~2'' planner and fast ``System~1'' controller of prior RFM architectures \citep{pi05,gr00t2} into one unified model capable of grounded reasoning and dexterous control over 5--10 minute episodes (\Cref{fig:architecture}). Throughout this report, we evaluate \ourmodel as a single generalist checkpoint with no task-specific fine-tuning, spanning fine real-world manipulation (such as uncapping pens, twisting bottles open, and using tongs) through general multimodal understanding (e.g., MMMU and ERQA). Full architectural, training, and serving details appear in \Cref{sec:architecture}--\Cref{sec:infrastructure}.

\colorbold{Inputs and Outputs.}
Like a VLM agent, \ourmodel conditions on the full history of its interaction with the world alongside new observations prefilled at every control step. It operates over alternating user--assistant turns: at every \figctrlhz{} step, a user turn supplies camera images at native aspect ratio, robot proprioceptive state, and any optional user input (text, images, or video). \ourmodel then emits an assistant turn consisting of either discrete action tokens (\emph{action turn}) or grounded natural-language text (\emph{reasoning turn}). Action tokens pass through a frozen transformer decoder to produce a \figchunk{}-step, non-overlapping action chunk executed while the next step runs.

\colorbold{Architecture.}
\ourmodel is initialized from \figbackbonename{} \citep{qwen3.5}, a hybrid transformer interleaving full-attention layers with linear-attention Gated DeltaNet (GDN) layers \citep{gdn}. We exploit this hybrid design to compress routine control steps while preserving exact recall of key context:
\begin{itemize}[leftmargin=*,itemsep=1pt,topsep=3pt]
    \item \emph{Action.} A frozen chunk-level latent action codec trained with Finite Scalar Quantization (FSQ, \citealt{fsq}; \figcodecsize{} parameters each for encoder and decoder) maps \figchunk{} discrete tokens to \figchunk{} robot actions in a \figactionhz{} control loop (\Cref{sec:arch:action}).
    \item \emph{Image, Text, Video.} The standard \figbackbonename{} vision tower and tokenizer process all non-action modalities; the vision encoder is trained jointly during mid-training and frozen during RL (\Cref{sec:arch:observations}).
    \item \emph{Eviction.} Retaining full-attention key--value (KV) caches for every frame is too costly for real-time control. We therefore evict the KV cache of routine action turns while permanently retaining user instructions, reasoning turns, and their triggering observations \citep{streamingvlm} (\Cref{sec:arch:stream}). Evicted steps remain summarized inside the GDN state, balancing real-time speed with multi-minute recall.
\end{itemize}

\colorbold{Real-Time Inference.}
At \figctrlhz{}, \ourmodel outputs non-overlapping \figchunk{}-step chunks for \figactionhz{} control. Conditioning on past actions keeps consecutive chunks continuous without the long horizons, overlapping chunks, or smoothing used in VLAs and WAMs \citep{rtc}. Five-step delay compensation absorbs inference latency: from observation $t$, \ourmodel predicts actions for $[t{+}5,\,t{+}10)$. In simulation with SGLang and DFlash2 speculative decoding \citep{dflash2}, median action latency is 58.1\,ms on a B200 (FP4), 80.5\,ms on an H200 (FP8), and 107.9\,ms on an RTX PRO 6000 (FP4). All three medians fall within the \figdeadline{} control period (\Cref{fig:latency}).

%% file: body/capabilities.tex

\section{\ourmodel Capabilities}
\label{sec:capabilities}
\begin{figure}[!b]
    \centering
    \includegraphics[width=\textwidth]{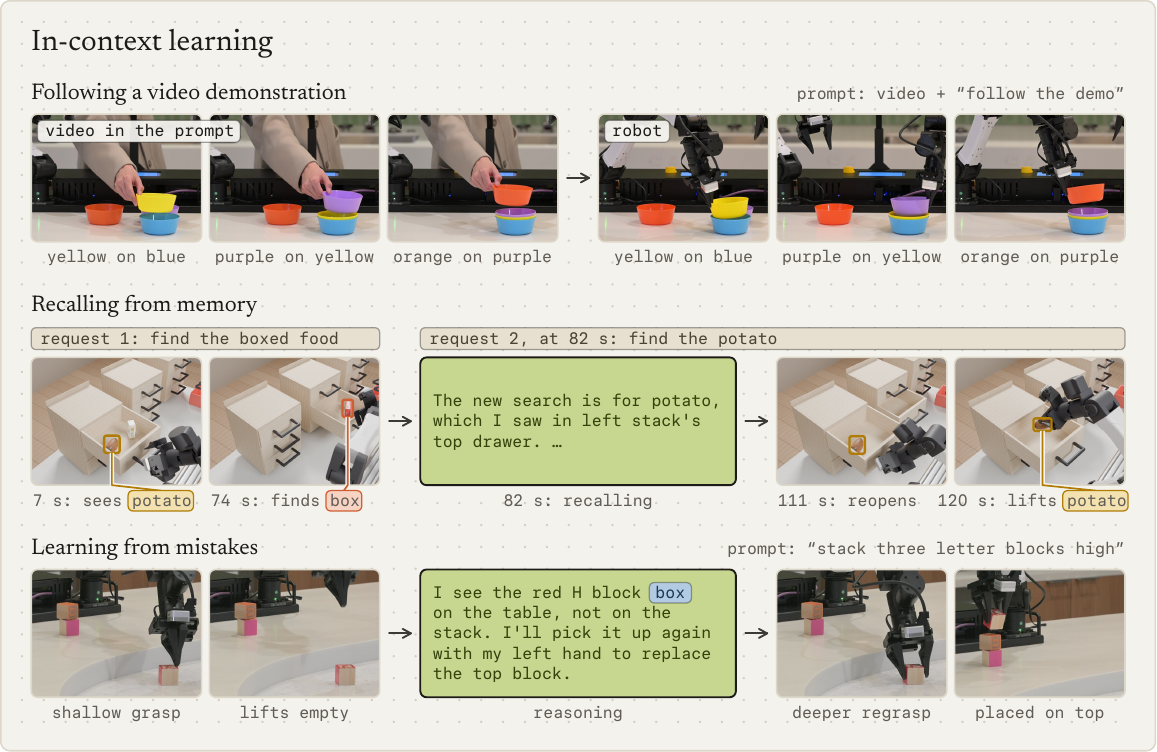}
    \caption{%
        \textbf{In-context learning} (recorded frames).
        \emph{Top:} the prompt holds a video of a person stacking three bowls (yellow on blue, purple on yellow, orange on purple) and the text ``follow the demo''; \ourmodel then stacks them in the same order.
        \emph{Middle} (simulation, rendered): asked to find the boxed food, \ourmodel opens a drawer and sees a potato, which it leaves, and later finds the boxed food in another drawer. At 82\,s a second request asks for the potato; \ourmodel recalls the drawer it saw the potato in, which has been closed for over a minute by then, reopens it and takes the potato.
        \emph{Bottom:} asked to stack three letter blocks, \ourmodel closes too shallow on the red block and lifts empty, notes in its reasoning that the block is still on the table, and grasps it again deeper to finish the stack.
    }
    \label{fig:icl}
\end{figure}

Before detailing the architecture and training recipe, we showcase four capabilities exhibited by the same generalist checkpoint of \ourmodel, with no task-specific fine-tuning and no external planner or tool-calling layer. Because an entire 5--10 minute episode lives in one interleaved token stream, \ourmodel performs \emph{in-context learning and episodic recall}---imitating video demonstrations, remembering objects seen minutes earlier, and recovering from its own failed grasps (\Cref{sec:cap:icl}). It \emph{reasons while acting in real time}, grounding objects in its camera views and using the \figdeadline{} control period to generate the next action chunk (\Cref{sec:cap:rea-time}). It supports \emph{steerable interaction}, following fine-grained execution requests, adapting mid-episode to human or VLM corrections, and enabling automated on-policy recovery through \emph{Agentic DAgger} (\Cref{sec:cap:action}). Finally, it executes \emph{real-world bimanual dexterity} and dynamics-level manipulation across varied lighting and environments (\Cref{sec:cap:joint}). Full unedited videos appear on the project website.

\subsection{In-Context Learning}
\label{sec:cap:icl}

\colorbold{Following video demonstrations.} Being a VLM at heart, \ourmodel accepts video prompts as naturally as text, allowing a user to specify a task by demonstration rather than words. Two training ingredients enable this without collecting paired human-to-robot demonstrations: synthetic video-ICL documents prepend a robot rollout's own overhead-camera video to the start of that document and supervise the turn-by-turn reasoning and actions that follow (\Cref{sec:data-synthetic}), while unpaired co-training on general video captioning and long-horizon egocentric video QA preserves broad video comprehension (\Cref{app:data:vision}). Together, these allow \ourmodel to follow unseen human video demonstrations zero-shot at test time (\Cref{fig:icl}, top).

\colorbold{Recalling from memory.} Recall is ordinary long-context use of a VLM. Because an entire episode lives in one stream, reasoning turns and their triggering observations remain exact in the full-attention KV cache while routine steps are evicted into the linear-attention state (\Cref{sec:arch:stream})---something Markovian or short-window RFMs cannot replicate. In \Cref{fig:icl} (middle), \ourmodel spots a potato while searching drawers for boxed food; asked for the potato more than a minute after closing that drawer, it recalls where it saw it, reopens the drawer, and retrieves it.

\colorbold{Learning from mistakes.} \ourmodel adapts to its own failed attempts within an episode. Because prior attempts remain in context, the model can notice a failure, switch to reasoning via its first-token mode decision (\Cref{sec:arch:act-or-think}), diagnose what went wrong, and revise its next attempt. In \Cref{fig:icl} (bottom), \ourmodel closes too shallow on the red block, lifts empty, notes in its reasoning that the block remains on the table, and grasps deeper to complete the stack. This behavior is trained on teleoperation episodes with marked mistake segments: mistaken actions stay in context with zero action loss, followed by a reflection turn explaining the recovery (\Cref{sec:data-annotation}).

\subsection{Reasoning While Acting in Real Time}
\label{sec:cap:rea-time}

\ourmodel reasons while it acts: thinking and motor control are not split across a separate planner and policy, but interleaved as turns of one token stream (\Cref{sec:arch:act-or-think}). Most control steps emit actions directly, and \ourmodel switches to text only when needed---at task start, at subtask boundaries, or to correct a placement. \Cref{fig:spell-agi} traces one ``spell AGI'' episode as this stream: \ourmodel plans and grounds all three letters, regrasps A to adjust row alignment, refines G against A, and verifies the finished word before stopping.

\begin{figure}[t]
    \centering
    \includegraphics[width=\textwidth]{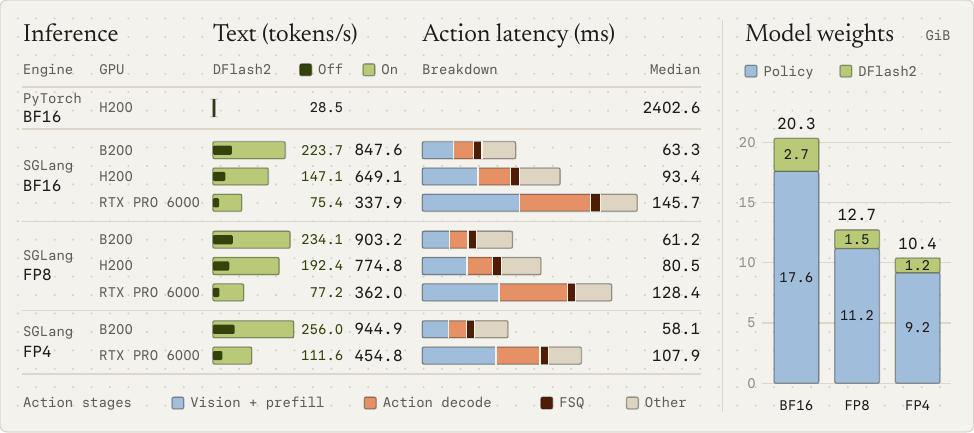}
    \caption{%
        \textbf{Text decoding, action latency, and model weights.}
        We time SGLang inference at batch size one during our simulation evaluations (\Cref{sec:eval:action,sec:eval:reasoning}). For text decoding, the full bars show throughput with DFlash2 and the dark insets show throughput without it. We divide the number of tokens generated after prefill by total decoding time. The action bars show the stages of the turn at the median latency from client request to action receipt. Other time includes image decompression, scheduling, and communication. The right panel shows the combined size of policy and drafter weights, including quantization scales and excluding the KV cache and runtime buffers.
    }
    \label{fig:latency}
\end{figure}

\colorbold{Reasoning with groundings.} \ourmodel grounds its reasoning directly in its current camera observations: whenever it refers to an object or target location, it writes a bounding box or point as inline JSON keyed to a named camera (\Cref{fig:spell-agi}). Grounding provides three benefits. First, it prevents ambiguity and hallucination in cluttered scenes containing multiple similar objects. Second, it makes errors attributable---if \ourmodel labels the A cube as ``G cube'', the resulting error is clearly perceptual rather than an instruction-following failure. Third, groundings make reasoning measurable and steerable: grounding accuracy can be scored directly against simulator geometry (with coordinate-grounded formatting remaining intact throughout outcome-only RL; \Cref{sec:train:posttrain}), and in \emph{Agentic DAgger} a VLM supervisor can edit groundings to redirect subsequent actions (\Cref{sec:data:dagger}).

\colorbold{Thinking without pausing.} Reasoning in robot foundation models is typically associated with stop-and-go execution, where the robot halts while a planner thinks. \ourmodel eliminates this stall. Its reasoning turns are concise and decoded with a separately trained DFlash2 speculative drafter (\Cref{sec:infra:inference}) at 775 tokens/s on an H200 (5.89 accepted tokens per verification step on average). Because a reasoning turn ends its step without emitting an action, the next action follows after the subsequent observation prefill; with all optimizations enabled (\Cref{fig:latency}), both the reasoning turn and the following action chunk complete within one \figdeadline{} control period, hiding thinking latency entirely.

\subsection{Steerable Interaction}
\label{sec:cap:action}

Because \ourmodel acts and communicates within one conversational token stream, a human user---or a stronger VLM acting as a high-level supervisor---can control execution through natural language, both by specifying fine-grained details up front and by interrupting mid-episode. This strong language-to-action conditioning makes \ourmodel directly responsive to human guidance and unlocks automated on-policy supervision through \emph{Agentic DAgger}.

\begin{figure}[t]
    \centering
    \includegraphics[width=\textwidth]{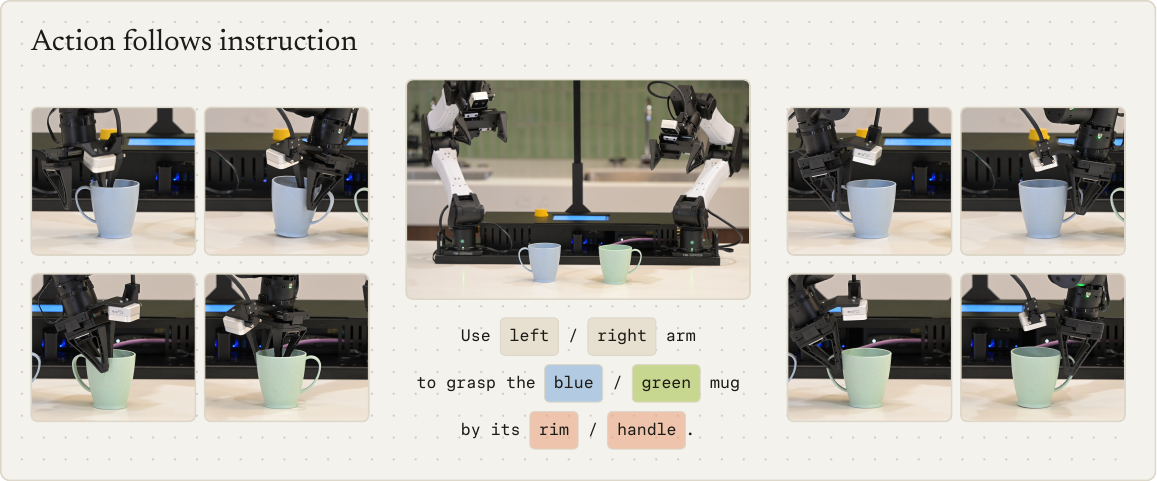}
    \caption{%
        \textbf{Action follows fine-grained user requests.}
        All eight combinations of mug color (blue vs.\ green), contact point (rim vs.\ handle), and arm (left vs.\ right gripper). \ourmodel follows each specified detail rather than defaulting to a single grasp habit.
    }
    \label{fig:conditioned-actions}
\end{figure}

\colorbold{Responding to user requests and interventions.} Trained on agentic trajectories annotated with explicit object, arm, and grasp semantics (\Cref{sec:data-annotation}), \ourmodel faithfully follows fine-grained user specifications rather than collapsing to the most frequent motion in a scene. Asking \ourmodel to pick up a blue or green mug with the left or right arm, by the rim or handle, succeeds across all eight combinations (\Cref{fig:conditioned-actions}), with the model explicitly naming the requested object, arm, and contact point in its reasoning. Because user turns can arrive at any step of a running episode, a user can equally converse with \ourmodel mid-flight---correcting a mistake, updating the goal, or asking a question about the scene---and the model responds in text and adjusts its actions in real time without resetting (\Cref{sec:data-annotation}).

\begin{figure}[t]
    \centering
    \includegraphics[width=\textwidth]{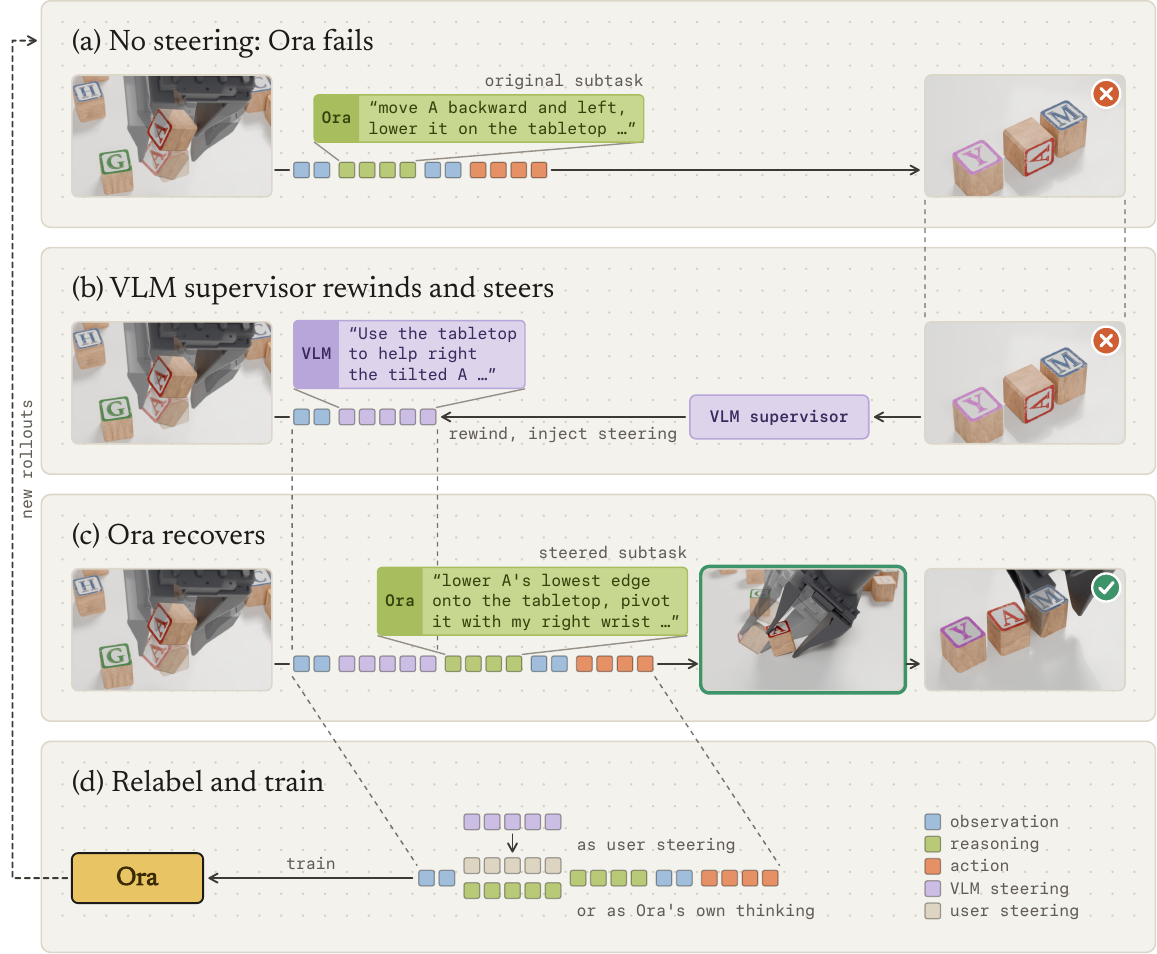}
    \caption{%
        \textbf{Agentic DAgger.} A simulated rollout of ``spell YAM''. \ourmodel's grasp rolls block A off its letter face (left in (a)--(c)). (a)~Mistake: Without steering, \ourmodel follows its original subtask, places A on its side and reports the task as done. (b)~Rewind and steer: The VLM supervisor sees this failure, rewinds to the saved state and injects a steering turn into \ourmodel's context. (c)~Recover: \ourmodel rethinks its subtask, rolls its wrist to pivot A face-up against the tabletop, and completes the task. (d)~Relabel and train: We train \ourmodel on the corrected episode with the steering turn relabeled: it is kept as a user steering turn, or paraphrased as \ourmodel's own thinking.
    }
    \label{fig:agentic-dagger-flow}
\end{figure}

\colorbold{Agentic DAgger: automated on-policy data flywheel.}
\begin{takeaway}
\textbf{For failures that can be corrected through language, steerability turns DAgger from a human-teleoperation bottleneck into a VLM-compute pipeline.} When a verbal cue suffices to recover, a stronger VLM supervisor guides \ourmodel in words and \ourmodel executes the on-policy recovery itself---reserving human teleoperation for dexterous failures that language alone cannot fix.
\end{takeaway}

Even with mistake-and-recovery annotations (\Cref{sec:data-annotation}), a 9B policy still encounters diverse failure modes during online rollouts. DAgger \citep{ross2011dagger} remedies this by collecting on-policy corrections in the states the policy reaches on its own, traditionally via costly human teleoperation. Whereas earlier RFMs often ignore language steering and default to the scene's most probable motion \citep{glossop2025cast}, \ourmodel conditions its actions strongly on language (\Cref{fig:conditioned-actions}), letting us automate DAgger in \emph{Agentic DAgger} (\Cref{fig:agentic-dagger-flow}).

During simulated rollouts, a VLM supervisor with access to the episode history and privileged simulator state (object poses and contacts) monitors every text turn and stall event (\Cref{app:data:dagger}). It lets \ourmodel attempt self-recovery first; only when the policy stalls or drifts off-goal does the supervisor rewind to the failure state and inject a verbal steering turn, after which \ourmodel generates every recovery action itself. Because nothing is scripted or teleoperated, every collected trajectory is on-policy. Before distillation back into training, each steering turn is either preserved as a user intervention (strengthening instruction following) or paraphrased into \ourmodel's own self-reflection (\Cref{fig:agentic-dagger-flow}d), a form of hindsight relabeling \citep{andrychowicz2017her} (\Cref{sec:data:dagger}).

\subsection{Real-World Dexterity}
\label{sec:cap:joint}
\ourmodel executes dexterous skills on real bimanual robots (\Cref{fig:main}, bottom left), coordinating both arms to twist bottles open and manipulating tools such as tongs. Its control extends beyond kinematics to dynamics: to uncap a pen, \ourmodel predicts virtual inverse-kinematics (IK) setpoints that the arm's PD controller converts into a controlled pulling force on the cap. 
Although trained exclusively on demonstrations from plain, enclosed teleoperation stations, it operates in the wild---under low light and direct sunlight, across varied table textures and backgrounds.

%% file: body/evaluation.tex

\section{Evaluation}
\label{sec:evaluation}

Our evaluation tests whether absorbing robot demonstrations natively inside a 9B vision-language model yields dexterous, real-time physical intelligence without eroding general multimodal reasoning. Throughout all experiments, we evaluate \textbf{a single generalist post-RL checkpoint of \ourmodel with no task-specific fine-tuning}. We first anchor \ourmodel's speed--capability trade-off on independent, zero-shot public real-world benchmarks (\Cref{sec:eval:public}), then analyze on-policy RL scaling and token efficiency on our 29-task ABC simulation suite alongside agentic reference regimes (\Cref{sec:eval:action}), probe coupled reasoning and control on 75 tabletop puzzles (\Cref{sec:eval:reasoning}), and check general multimodal retention against \figbackbonename{} across nine vision-language benchmarks (\Cref{sec:eval:vision}).

\subsection{Public Real-World Benchmarks: Speed--Capability Frontier}
\label{sec:eval:public}

To compare \ourmodel on an apples-to-apples, zero-shot basis against both frontier VLM agents and other robot foundation models, we report results from independent third-party evaluations conducted on physical bimanual YAM robots as of December 2026: \textbf{RoboCurve} (RoboDojo-RC Tier~1; \citealp{robocurve2026}), \textbf{XDOF Ember-0} \citep{xdof_ember0}, and \textbf{RoboColosseum} (Open Bimanual YAM track, without fine-tuning, where \ourmodel is the best-performing open-source RFM). On both RoboCurve and Ember-0, \ourmodel runs natively end-to-end with no task-specific fine-tuning, whereas frontier VLMs and coding agents act through each benchmark's standardized tool-calling or coding harness.

\begin{figure}[t]
    \centering
    \includegraphics[width=\textwidth]{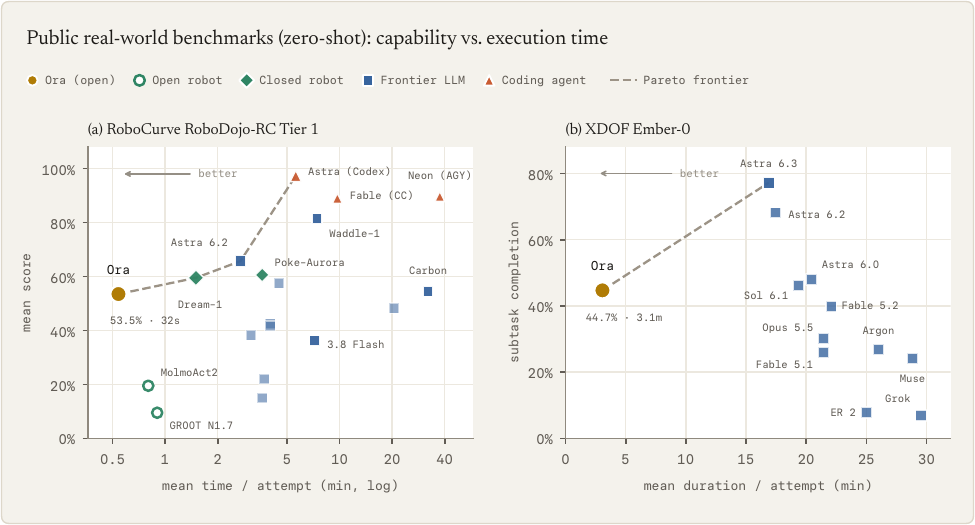}
    \caption{%
        \textbf{Public real-world benchmarks (zero-shot, Dec.\ 2026): capability against execution time.}
        Independent third-party evaluations on physical bimanual YAM robots with no task-specific fine-tuning for \ourmodel.
        (a)~\textbf{RoboCurve RoboDojo-RC Tier~1} \citep{robocurve2026} (6 real-world tasks $\times$ 20 attempts = 120 trials/model): mean milestone score (\%) versus mean time to final score per attempt (log scale). \ourmodel achieves 53.5\% in 0.54\,min (32\,s)---the fastest system tested and highest-scoring open-weights robot model---forming the time--score Pareto frontier alongside Dream-1 (59.5\%, 1.5\,min), GPT-6.2 Astra (65.7\%, 2.7\,min), and GPT-6.2 Astra Codex (97.3\%, 5.6\,min).
        (b)~\textbf{XDOF Ember-0} \citep{xdof_ember0} (16 real-world tasks $\times$ 30 attempts, up to 30\,min each): mean subtask completion (\%) versus mean attempt duration across all attempts (including failures and early stops). \ourmodel (44.7\%, 3.1\,min; 0.13\,s average prediction latency) and Astra~6.3 (77.2\%, 16.9\,min) are the only two nondominated points on the progress--time frontier.
    }
    \label{fig:eval-pareto}
\end{figure}

\colorbold{RoboCurve RoboDojo-RC Tier~1.}
Across 120 zero-shot real-world attempts spanning six manipulation tasks (20 trials each, 0--1 milestone rubric), \ourmodel reaches \textbf{53.5\%} mean score (96.3\% on \emph{Stack Bowls}, 93.8\% on \emph{Store In Safe}, 54.2\% on \emph{Sort Objects}, 27.0\% on \emph{Pack and Pour Fruit}, 25.8\% on \emph{Cap Pen}, and 24.3\% on \emph{Stand Up Bottles}) in \textbf{0.54\,min (32\,s)} on average (median 28\,s). As \Cref{fig:eval-pareto}a shows, \ourmodel is both the fastest of all 19 tested systems and the highest-scoring open-weights robot model, dominating earlier open-weights VLAs in both accuracy and speed (MolmoAct2: 19.5\% in 0.8\,min; GR00T~N1.7: 9.5\% in 0.9\,min). Frontier coding agents achieve higher ceiling accuracy when given multi-minute development and execution budgets (GPT-6.2 Astra Codex: 97.3\% in 5.6\,min; Gemini~4 Neon Antigravity: 89.7\% in 37.5\,min; Fable~5.2 Claude Code: 89.0\% in 9.7\,min), while direct frontier VLMs take 2.7--32.1\,min per attempt (36.2--65.7\%); \ourmodel matches mid-tier frontier VLMs such as Gemini~4 Carbon (54.5\% in 32.1\,min) and outperforms Opus~5.5 (38.2\% in 3.1\,min) and GPT-6 Astra (42.5\% in 4.0\,min) while running \textbf{6--60$\times$ faster}.

\colorbold{XDOF Ember-0.}
On XDOF's 16-task real-world capability benchmark (30 repetitions per task, up to 30\,min per attempt), \ourmodel reaches \textbf{44.7\%} mean subtask completion in \textbf{3.07\,min} per attempt---reaching \textbf{41.6\% within the first minute}, with \textbf{0.13\,s} average prediction latency compared with 9.4--97.3\,s for the 11 evaluated frontier models, and a 0.0\% give-up rate (vs.\ 17.8--76.7\%). As \Cref{fig:eval-pareto}b shows, \ourmodel and Astra~6.3 (77.2\% in 16.9\,min) are the only two nondominated systems on the progress--time frontier: \ourmodel matches the subtask progress of Sol~6.1 (46.2\% in 19.4\,min) and Astra~6.0 (48.0\% in 20.4\,min) while running \textbf{6$\times$ faster}, and outperforms Fable~5.2 (39.9\% in 22.1\,min), Opus~5.5 (30.2\% in 21.5\,min), and Gemini~4 Argon (26.8\% in 26.0\,min). At the same time, strict full-task completion on Ember-0 remains higher for slow, multi-retry frontier models (52.7\% for Astra~6.3 and 19.3--19.6\% for Sol~6.1 / Astra~6.0 vs.\ 10.8\% for \ourmodel), illustrating the remaining headroom on long-horizon real-world verification when time budgets are unconstrained.

\begin{takeaway}
\textbf{Across two independent zero-shot real-world benchmarks, \ourmodel defines the real-time corner of the speed--capability Pareto frontier.} Prior open-weights VLAs run fast ($<$1\,min) but drop to 10--20\% zero-shot, while frontier VLMs and coding agents reach higher ceilings only at 5--38\,min per attempt. \ourmodel bridges this gap---matching mid-tier frontier models in real-world progress at 0.13\,s action latency and 6--60$\times$ faster attempt times.
\end{takeaway}

\subsection{ABC Simulation: On-Policy RL Scaling and Reference Regimes}
\label{sec:eval:action}

\colorbold{Benchmark and agentic reference regimes.}
To study in-distribution RL scaling, token efficiency, and failure modes under controlled conditions, we evaluate on 29 tasks of the bimanual YAM environment in ABC simulation \citep{abc2026} across four capability axes: \emph{dexterity and dynamics} (10 tasks), \emph{grounding and spatial relations} (2), \emph{symbolic and long-horizon} (11), and \emph{counting and memory} (6), over 20 fixed seeds per task (580 trials; full inventory in \Cref{app:eval}). Our primary metric is binary task success (achieved and held through episode end), macro-averaged per category and across all 29 tasks. We report \ourmodel in BF16 for headline task success (72.6\%, 421/580) alongside native FP8 serving (69.0\%, 400/580), on which we profile episode completion time, input tokens, and matched behavioral traces (\Cref{sec:train:posttrain,app:eval}).

To contextualize \ourmodel against general-purpose agentic approaches on the same tasks---explicitly as \emph{reference numbers from a separate zero-shot protocol} rather than an apples-to-apples comparison, since ABC task families are in-distribution for \ourmodel's demonstrations and RL---we also report seven frontier models (GPT-6.2 Astra, GPT-6.2 Sol, GPT-6.1 Terra, Claude Fable~5.2, Claude Opus~5.5, Claude Sonnet~5.5, and Gemini~3.8 Flash, medium reasoning effort) under a \emph{Tier~2 (zero-shot, online)} setting, where the model controls the robot directly through tool calls with no prior practice. To keep Tier~2 a capable reference harness, each agent receives all three camera views \emph{paired with rendered metric depth maps}, proprioception and actuator forces, a Cartesian inverse-kinematics \texttt{move\_to} controller, and \emph{paused simulation} while deliberating; no system sees privileged object poses (\Cref{app:eval}).

\begin{table}[t]
    \centering
    \footnotesize
    \setlength{\tabcolsep}{3.0pt}
    \renewcommand{\colhead}[1]{{\color{omniMuted}\ttfamily\scriptsize #1}}
    \begin{NiceTabular}{lccccccc}
        \CodeBefore
        \rectanglecolor{omniOchreTint}{6-1}{6-8}
        \Body
        \toprule
        & \multicolumn{5}{c}{\colhead{Success (\%)}} & \multicolumn{2}{c}{\colhead{Efficiency}} \\
        \cmidrule(lr){2-6} \cmidrule(l){7-8}
        \colhead{System} & \colhead{Dexterity} & \colhead{Grounding} & \colhead{Symbolic} & \colhead{Count, mem.} & \colhead{All} & \colhead{Solved (m)} & \colhead{In tok. (M)} \\
        \midrule
        \multicolumn{8}{@{}l}{\textit{\ourmodel (in-distribution ABC task families; RGB only, live 30\,Hz control)}} \\
        \ourmodel (pre-RL, mid-trained) & 41.0 & 70.0 & 48.2 & 39.2 & 45.3 & -- & -- \\
        \ourmodel (post-RL, FP8)        & 52.0 & 90.0 & 73.6 & 81.7 & 69.0 & 0.43 & 0.24 \\
        \textbf{\ourmodel (post-RL, BF16)} & \textbf{56.5} & \textbf{87.5} & \textbf{78.6} & \textbf{83.3} & \textbf{72.6} & -- & -- \\
        \midrule
        \multicolumn{8}{@{}l}{\textit{Reference: Tier~2 zero-shot tool-calling agents (RGB-D + IK, paused physics; separate protocol)}} \\
        GPT-6.2 Astra            & 9.5  & 75.0 & 20.0 & 59.0 & 28.3 & 11.9 & 4.28 \\
        Claude Fable 5.2         & 8.5  & 43.7 & 0.9  & 55.0 & 17.7 & 7.8  & 3.26 \\
        Claude Opus 5.5          & 3.0  & 51.4 & 1.4  & 51.2 & 15.7 & 8.4  & 6.87 \\
        GPT-6.2 Sol              & 2.0  & 55.0 & 9.5  & 26.2 & 13.5 & 16.0 & 10.57 \\
        GPT-6.1 Terra            & 2.5  & 32.5 & 10.5 & 27.5 & 12.8 & 8.9  & 7.33 \\
        Gemini 3.8 Flash         & 3.0  & 45.0 & 0.0  & 38.3 & 12.1 & 11.0 & 6.83 \\
        Claude Sonnet 5.5        & 0.5  & 25.5 & 0.0  & 22.2 & 6.5  & 5.4  & 1.74 \\
        \bottomrule
    \end{NiceTabular}
    \caption{\textbf{Manipulation on 29 ABC simulation tasks (evaluated Dec.\ 2026).} Macro-averaged binary task success (\%) per category (\Cref{tab:eval-tasks}) and across all 29 tasks (20 seeds each), mean completion time on \emph{successful episodes only} (\emph{Solved (m)}), and mean cumulative input tokens per valid episode. \emph{Top:} single generalist \ourmodel checkpoints with no task-specific fine-tuning (580/580 trials); BF16 reaches 72.6\% (421/580), while FP8 (69.0\%, 400/580) is profiled for solved completion time (0.43\,min = 25.7\,s mean, 19.6\,s median under live 30\,Hz control; 1.31\,min mean across all early-stopped episodes) and deployed-resolution input tokens (0.24M; 0.41M at $3\times 600{\times}450$). \emph{Bottom (for reference, not apples-to-apples):} Tier~2 zero-shot tool-calling frontier models (Bedrock or OpenRouter, medium reasoning effort, RGB-D + IK, paused simulation, infra errors excluded). Per-task CIs, task progress, and full timing appear in \Cref{app:eval}.}
    \label{tab:eval-main}
\end{table}

\colorbold{RL gains and where tool-calling reference systems hit a wall.}
\Cref{tab:eval-main} shows both \ourmodel's in-distribution progression and the qualitative profile of the Tier~2 reference agents. On \ourmodel itself, 200 updates of on-policy Dr.~GRPO lift the single 9B RGB-only generalist checkpoint by +27.3\,pp in BF16, from 45.3\% pre-RL to \textbf{72.6\%} binary success (421/580 trials; 74.1\% ever-success; dexterity 56.5\%, grounding 87.5\%, symbolic 78.6\%, counting and memory 83.3\%), with native FP8 serving retaining 69.0\% (400/580). Across the Tier~2 reference runs (4,012 valid episodes), frontier VLM agents show real zero-shot competence on semantically clean pick-and-place: GPT-6.2 Astra reaches 75.0\% on grounding (85\% clutter picking) and 59.0\% on counting and memory (84\% prompted counting), while Claude Fable~5.2 reaches 100\% on single-object counting. Yet \emph{none} of the seven zero-shot tool-calling models solves a single trial on 8 of the 29 tasks (\Cref{tab:eval-per-task}), falling into three regimes: (i)~\emph{dynamic and contact-rich skills} (ball-tray balancing, conveyor picking, sweeping, mug hanging), where open-loop Cartesian moves cannot track dynamics or contact; (ii)~\emph{long-horizon precision} (sorting nuts/bolts and LEGO blocks, chess setup), where pose errors compound; and (iii)~\emph{articulated memory} (multi-drawer search). Execution monitoring is also brittle in the tool-calling loop: Astra calls \texttt{done} prematurely on 38.5\% of episodes (Gemini 69.0\%), Opus and Sonnet give up or stop early on 78--89\%, and Terra hits the step cap on 60.3\% (\Cref{tab:eval-efficiency}). Of those eight tasks unsolved across Tier~2, \ourmodel (BF16) solves five---LEGO sorting (80\%), nuts-and-bolts sorting (75\%), sweeping paper scraps (35\%), multi-drawer search (35\%), and mug hanging (20\%)---while three high-dynamics or multi-piece-precision tasks (conveyor picking, ball-tray balancing, and chess setup) remain at 0\% for this generalist checkpoint prior to any per-task fine-tuning, which can otherwise fit individual tasks.

\colorbold{Real-time execution and token efficiency.}
Full per-task completion times and token counts appear in \Cref{fig:eval-time-comparison,tab:eval-efficiency} (profiled on the FP8 checkpoint). Because \ourmodel runs live at 30\,Hz (\figctrlhz{} chunks) without pausing simulation, deployed wall-clock duration equals simulated episode time. Comparing completion time across \emph{successful episodes only} avoids skew from early give-ups or timeouts: \ourmodel finishes solved tasks in \textbf{25.7\,s} on average (0.43\,min; median 19.6\,s)---for example, 5.2\,s on single-object counting, 7.6\,s on pouring (vs.\ 19.7\,min mean episode time for Astra), 9.3\,s on in-hand transfer (vs.\ 17.5\,min), and 19.3\,s on spelling \emph{AGI} (vs.\ 21.5\,min)---\textbf{27.8$\times$ faster} than GPT-6.2 Astra (11.9\,min) and \textbf{12.6--37.3$\times$ faster} than all seven Tier~2 reference systems (5.4--16.0\,min). Across all 580 episodes under matched \texttt{env\_success} early termination, \ourmodel averages 1.31\,min (median 0.42\,min; 2.66\,min running every rollout to full horizon) versus 4.0--54.9\,min in Tier~2 (a 33.2$\times$ median per-task speedup over Astra). Over those early-stopped episodes (469 chunks on average), \ourmodel processes \textbf{0.24M} input tokens at its deployed camera resolution (0.41M at $3\times 600{\times}450$), compared with 1.74M--10.57M cumulative input tokens across 24--102 API calls in Tier~2 (18$\times$ fewer than Astra's 4.28M). We report wall-clock time and token counts rather than dollar cost, because self-hosted GPU inference for \ourmodel and hosted API pricing for partner models are not directly comparable on a like-for-like basis.

\colorbold{Scope and fairness.}
Whereas \Cref{sec:eval:public} compares \ourmodel zero-shot against external models (including frontier coding agents) on independent real-world benchmarks, the Tier~2 entries in \Cref{tab:eval-main} are included strictly as reference points for online tool-calling agents, \textbf{not as an apples-to-apples comparison} of general capability: ABC task families are in-distribution for \ourmodel's demonstrations and on-policy RL, whereas Tier~2 frontier models act zero-shot through a general tool-calling harness with no prior practice on these environments. Raw accuracy in \Cref{tab:eval-main} therefore reflects a deliberate difference in training regime. The cleanest contrast on ABC is \emph{real-time physical execution and token streaming}: \ourmodel closes a 30\,Hz loop over RGB in one KV-evicted token stream without pausing physics, whereas tool-calling agents pause simulation for minutes of API deliberation per trial. 
Tier~1 is designed to give coding agents task-specific development time with resets, while \Cref{sec:eval:reasoning} evaluates \ourmodel on broader reasoning puzzles.

\subsection{Additional Reasoning Tasks}
\label{sec:eval:reasoning}

Beyond ABC, we evaluate the same generalist checkpoint (BF16) on 75 tabletop tasks built in the same YAM simulator (20 fixed seeds each, 1,500 episodes; \Cref{app:reasoning-tasks}): 60 tasks across six reasoning families (spatial transformations, classification and ordering, arithmetic, measurement and allocation, composition and sequences, relational construction), nine puzzles adapted from RoboDojo \citep{robodojoTasks}, four turn-based board games, and two manipulation controls. Every answer must be expressed by selecting and arranging physical objects, directly testing whether reasoning and motor control remain coupled.

\begin{table}[t]
    \centering
    \footnotesize
    \setlength{\tabcolsep}{4.5pt}
    \renewcommand{\colhead}[1]{{\color{omniMuted}\ttfamily\scriptsize #1}}
    \begin{NiceTabular}{lccccc}
        \CodeBefore
        \rectanglecolor{omniOchreTint}{11-1}{11-6}
        \Body
        \toprule
        \colhead{Task family} & \colhead{Tasks} & \colhead{Pre-RL (\%)} & \colhead{\ourmodel\ (\%)} & \colhead{Ever (\%)} & \colhead{Tasks solved} \\
        \midrule
        A. Spatial transformations    & 10 & 2.0  & 16.0 & 16.0 & 6 / 10 \\
        B. Classification \& ordering & 10 & 3.0  & 36.5 & 38.0 & 8 / 10 \\
        C. Arithmetic                 & 10 & 7.0  & 29.5 & 35.5 & 6 / 10 \\
        D. Measurement \& allocation  & 10 & 32.5 & 48.5 & 50.0 & 6 / 10 \\
        E. Composition \& sequences   & 10 & 14.0 & 44.5 & 48.5 & 8 / 10 \\
        F. Relational construction    & 10 & 8.0  & 39.0 & 40.0 & 6 / 10 \\
        Manipulation controls         & 2  & 30.0 & 70.0 & 70.0 & 2 / 2  \\
        RoboDojo puzzles              & 9  & 6.7  & 48.3 & --   & 7 / 9  \\
        Board games                   & 4  & 0.0  & 0.0  & --   & 0 / 4  \\
        \midrule
        \textbf{All reasoning tasks}  & \textbf{75} & \textbf{10.5} & \textbf{36.2} & \textbf{--} & \textbf{49 / 75} \\
        \bottomrule
    \end{NiceTabular}
    \caption{\textbf{75 tabletop reasoning tasks (1,500 episodes, 20 seeds per task, BF16).} Binary task success (reached and held through episode end) comparing the pre-RL mid-trained checkpoint against post-RL \ourmodel, alongside ever-success where logged (the 62 custom reasoning and control tasks; not separately logged on RoboDojo puzzles and board games in the BF16 run) and the count of tasks solved in at least one seed (up from 29/75 pre-RL to 49/75).}
    \label{tab:eval-reasoning}
\end{table}

\Cref{tab:eval-reasoning} shows that RL post-training more than triples overall success on this suite, lifting binary task success from 10.5\% (157/1,500) to \textbf{36.2\%} (543/1,500) and expanding solved tasks from 29 to \textbf{49 of 75}. Gains span every non-game family---most sharply on RoboDojo puzzles (+41.7\,pp, to 48.3\%), classification and ordering (+33.5\,pp, to 36.5\%), relational construction (+31.0\,pp), composition and sequences (+30.5\,pp), and arithmetic (+22.5\,pp). By contrast, all four multi-turn board games remain at 0.0\%: playing an alternating adversary reliably requires multi-turn lookahead and turn-synchronization conventions that are underrepresented in the current RL mixture.

\subsection{Multimodal Understanding}
\label{sec:eval:vision}

To verify that native action training and RL avoid the capability erosion common in specialized VLAs, we evaluate both the pre-RL mid-trained checkpoint and post-RL \ourmodel alongside stock \figbackbonename{} on nine standard vision-language and embodied-spatial benchmarks (15,923 examples across 22 splits, evaluated identically in BF16 with thinking off).

\begin{table}[t]
    \centering
    \footnotesize
    \setlength{\tabcolsep}{4.5pt}
    \renewcommand{\colhead}[1]{{\color{omniMuted}\ttfamily\scriptsize #1}}
    \begin{NiceTabular}{lccccc}
        \CodeBefore
        \rectanglecolor{omniOchreTint}{11-1}{11-6}
        \Body
        \toprule
        \colhead{Benchmark} & \colhead{Base VLM} & \colhead{Pre-RL} & \colhead{\ourmodel} & \colhead{$\Delta$ Base} & \colhead{$\Delta$ RL} \\
        \midrule
        MMMU (val)          & 47.2 & 50.6 & \textbf{51.9} & +4.7    & +1.3 \\
        MMBench EN (static) & 84.9 & 77.4 & 81.5          & $-$3.4  & +4.1 \\
        RealWorldQA         & 75.7 & 69.2 & 69.7          & $-$6.0  & +0.5 \\
        OCRBench            & 88.6 & 79.6 & 79.0          & $-$9.6  & $-$0.6 \\
        CV-Bench            & 85.8 & 85.4 & 85.9          & 0.0     & +0.4 \\
        BLINK               & 65.4 & 62.5 & 62.0          & $-$3.4  & $-$0.5 \\
        EmbSpatial          & 77.0 & 70.6 & 74.1          & $-$2.9  & +3.5 \\
        ERQA                & 46.8 & 44.0 & 43.8          & $-$3.0  & $-$0.2 \\
        RoboSpatial         & 61.1 & 38.9 & 41.7          & $-$19.4 & +2.9 \\
        \midrule
        \textbf{9-benchmark average} & \textbf{70.3} & \textbf{64.2} & \textbf{65.5} & \textbf{$-$4.8} & \textbf{+1.3} \\
        \bottomrule
    \end{NiceTabular}
    \caption{\textbf{General multimodal and spatial understanding across 9 VLM benchmarks (15,923 examples, 22 splits, thinking off).} Comparing stock \figbackbonename{} (\emph{Base VLM}), pre-RL mid-trained \ourmodel (\emph{Pre-RL}), and post-RL \ourmodel under identical vLLM BF16 decoding. $\Delta$ Base = \ourmodel $-$ Base VLM; $\Delta$ RL = \ourmodel $-$ Pre-RL (computed before rounding).}
    \label{tab:eval-vlm}
\end{table}

As \Cref{tab:eval-vlm} shows, \ourmodel retains \textbf{65.5\%} macro-averaged accuracy versus 70.3\% for stock \figbackbonename{} ($-$4.8\,pp), and \emph{improves} over its pre-RL mid-trained checkpoint by \textbf{+1.3\,pp} (64.2\% $\to$ 65.5\%, gaining on 6 of 9 benchmarks, including +4.1\,pp on MMBench EN, +3.5\,pp on EmbSpatial, and +2.9\,pp on RoboSpatial) with the vision encoder frozen during RL. Relative to stock \figbackbonename{}, \ourmodel outperforms its base model on MMMU (+4.7\,pp, 51.9\% vs.\ 47.2\%), matches it on CV-Bench (85.9\% vs.\ 85.8\%), and stays within 2.9--3.4\,pp on EmbSpatial, ERQA, BLINK, and MMBench, with remaining gaps concentrated on OCRBench ($-$9.6\,pp) and RoboSpatial ($-$19.4\,pp).

%% file: body/architecture.tex

\section{Model Architecture}
\label{sec:architecture}

\begin{figure}[tp]
    \centering
    \includegraphics[width=\textwidth]{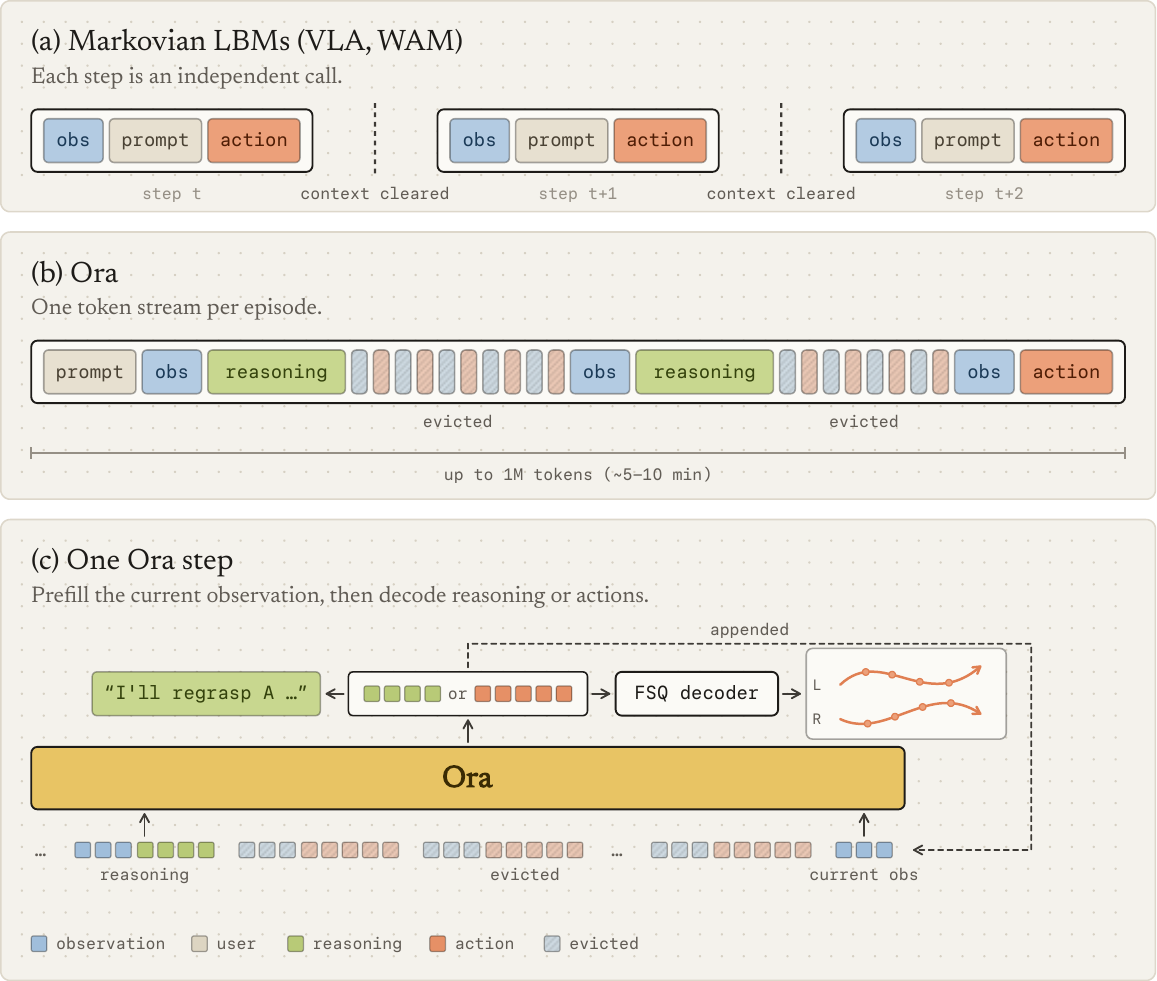}
    \caption{%
        \textbf{\ourmodel keeps the whole episode in one interleaved token stream.}
        \textbf{(a)}~Markovian RFMs (VLAs and WAMs) make an independent call at every step.
        \textbf{(b)}~\ourmodel keeps an episode's reasoning and actions in one context of up to \figcontext. Reasoning is sparse, and the KV entries of routine steps are evicted (hatched) while their information persists in the Gated DeltaNet state (\Cref{sec:arch:stream}).
        \textbf{(c)}~Each step prefills the current observation and decodes reasoning text or \figchunk{} action tokens, which a frozen FSQ decoder (\Cref{sec:arch:action}) maps to \figchunk{} actions at \figactionhz{}.
    }
    \label{fig:architecture}
\end{figure}

\ourmodel is a stock vision-language model with three additions: 4,096 action tokens (plus two control tokens) in its vocabulary, a frozen \figcodecsize-parameter decoder that turns five of them into five robot actions, and an attention mask that forgets the details of past control steps. Everything else is inherited from \figbackbonename{} \citep{qwen3.5}, so \ourmodel trains and serves on standard LLM infrastructure. An episode is one multi-turn conversation (\Cref{fig:architecture}b): every \figctrlhz{} step, a user turn brings the latest images and state, and the model answers with five action tokens or with reasoning text (\Cref{fig:architecture}c).

For VLM readers, everything but the action interface (\Cref{sec:arch:action}) is the base model; for speech readers, the action tokenizer plays a role analogous to a neural audio codec \citep{soundstream} in a streaming speech model \citep{moshi}, organized as alternating user--assistant turns; for VLA readers, there is no action expert, no flow-matching head and no separate planner. \Cref{app:arch} gives the details this section omits.

\subsection{The \ourfamily Formulation}
\label{sec:arch:formulation}

A typical VLA learns $\pi_\theta(A_t \mid o_t, \ell)$, mapping the current observation $o_t$ and a fixed instruction $\ell$ to an action chunk $A_t$ in an independent call (\Cref{fig:architecture}a), so anything outside a short window, such as what the user said minutes ago, must be passed back in by an external system.

\ourmodel instead models the whole episode as one token sequence. Control step $k$ takes place at robot frame $t_k=t_0+5k$ (frames at \figactionhz{}, steps at \figctrlhz{}; in training, the offset $t_0$ is random per episode) and contributes a user turn $x_k$ and an assistant turn $y_k$:
\begin{align}
    x_k &= \big(I_k^{1},\dots,I_k^{C},\ s_k,\ u_k\big), &
    y_k &\in \big\{\, (\alpha_{k,1},\dots,\alpha_{k,5})\ \text{action tokens},\ \ r_k\ \text{reasoning / response text}\,\big\},
\end{align}
where $I_k^c$ are the images from $C$ cameras, $s_k$ is the proprioceptive state, and $u_k$ is optional user content (an instruction, a correction, an image or a video). The model is a single autoregressive distribution over the stream $h_k = (x_0,y_0,\dots,x_{k-1},y_{k-1},x_k)$,
\begin{equation}
    p_\theta(y_k \mid h_k) = \prod_{j} p_\theta\big(y_{k,j} \,\big|\, h_k,\, y_{k,<j}\big),
\end{equation}
trained with next-token cross-entropy on assistant tokens (\Cref{sec:train:objective}). An action turn decodes to a chunk $A_k$ of five future actions (\Cref{sec:arch:action}). Two properties make this practical at \figctrlhz{}: an action turn is short and of fixed length, and the expensive full-attention context does not grow with every step (\Cref{sec:arch:stream}).

\subsection{Acting and Thinking Are One Decision}
\label{sec:arch:act-or-think}

\begin{takeaway}
\textbf{Whether to act or to think is itself a next-token prediction.} At every step, the \emph{first token} of the assistant turn decides whether \ourmodel emits an action chunk, reasons in text, or ends the episode. No scheduler, classifier, trigger or second model makes this choice.
\end{takeaway}

At step $k$, the first assistant token $y_{k,1}$ is drawn from the same softmax as every other token, restricted to three kinds of entries: the 4,096 action tokens $\mathcal{A}$, the \texttt{<think>} token that opens a reasoning turn, and \texttt{<|robot\_task\_done|>}. The mode of the step is read off this one token,
\begin{equation}
    p_\theta(\textsf{act} \mid h_k) = \sum_{v\in\mathcal{A}} p_\theta(y_{k,1}=v \mid h_k), \qquad
    p_\theta(\textsf{think} \mid h_k) = p_\theta(y_{k,1}=\texttt{<think>} \mid h_k),
    \label{eq:act-or-think}
\end{equation}
and $p_\theta(\textsf{done}\mid h_k)$ likewise. An action token is also the first of the chunk's five codes; \texttt{<think>} opens a reasoning turn, optionally followed by a visible response.

Hierarchical robot systems run a slow ``System~2'' planner and a fast ``System~1'' policy as separate models or decoding passes, at fixed rates or on external triggers \citep{pi05,gr00t2}. In \ourmodel, \emph{when} to plan is learned with the same cross-entropy as every other token: where a training episode reasons, the target for $y_{k,1}$ is \texttt{<think>}, and elsewhere it is the first code of the demonstrated chunk. Our data reasons at the first step of every episode, at subtask boundaries and after user interventions (\Cref{sec:data}). Acting costs no extra tokens, a failed grasp or a user correction can switch the next step to thinking without an interrupt mechanism, and reinforcement learning can shape the decision like any other token (\Cref{sec:train:posttrain}).

\subsection{Backbone and Observations}
\label{sec:arch:backbone}
\label{sec:arch:observations}

\colorbold{Hybrid attention.} The language model of \figbackbonename{} has \figlayers{} layers in \figblocks{} blocks of three Gated DeltaNet (GDN) layers \citep{gdn} and one full-attention layer. GDN is linear attention with a fixed-size matrix state per head (\Cref{app:arch:backbone}), so only 8 of the 32 layers keep a KV cache (about 32\,KiB per token). Full attention gives exact recall of instructions and reasoning; the GDN state carries a lossy summary of everything, including the steps that full attention no longer sees. Positions use multimodal RoPE \citep{qwen2vl}. As in the contiguous RoPE of StreamingVLM \citep{streamingvlm}, but identically in training and inference, each new step starts its positions after the persistent prefix, so million-token episodes stay within the native 262k positional range.

\colorbold{Observations.} Images go through the base model's vision encoder at native aspect ratio, with a token ceiling per camera (about 270--540 tokens for the scene camera and 80--300 per wrist camera, depending on the source). Each image is introduced by a textual camera name instead of a fixed slot, with names and order randomized in training. The 20-D proprioceptive state is binned into 256 levels and written as three-digit text (about 83 tokens). User text, images and videos are handled as in the base VLM (\Cref{app:arch:observations}).

\begin{figure}[t]
    \centering
    \includegraphics[width=\textwidth]{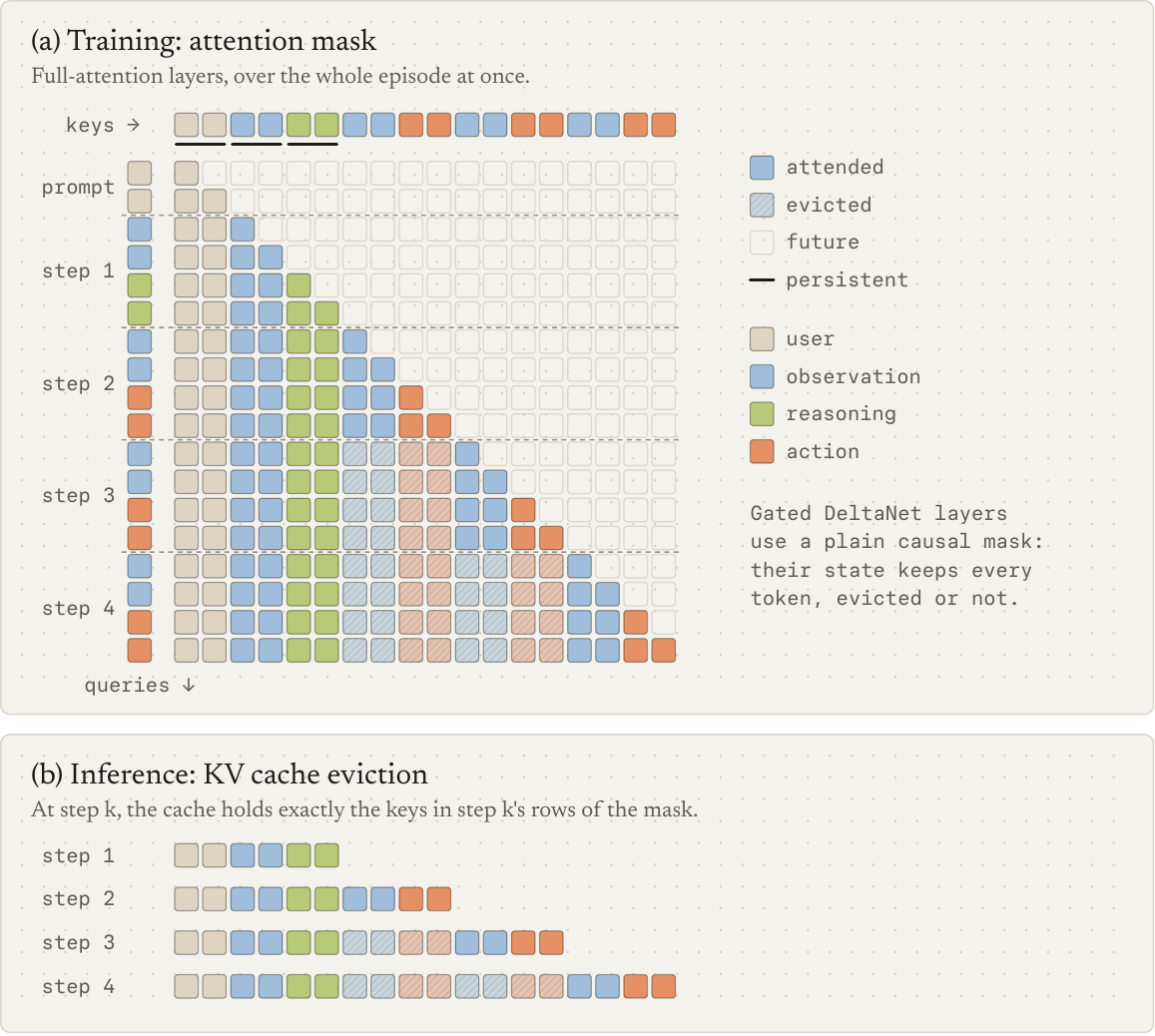}
    \caption{%
        \textbf{The training-time attention mask and the inference-time KV cache are the same object.}
        A toy episode: the user prompt, a first step that reasons (as every first step does), then routine steps (2 tokens per turn).
        \textbf{(a)}~In the full-attention layers, a token attends to its own step and to persistent turns (underlined); earlier transient turns are masked (hatched).
        \textbf{(b)}~The KV cache when step $k$ is decoded, on the same columns, holds exactly the keys in step $k$'s rows of the mask: eviction at inference is masking in training. Gated DeltaNet layers are never masked.
    }
    \label{fig:eviction}
\end{figure}

\subsection{Action Interface}
\label{sec:arch:action}
\label{sec:arch:tokenizer}

\colorbold{Action space.} Our bimanual robot setups use two 6-DoF YAM arms and parallel-jaw grippers, recorded at \figactionhz{}. \ourmodel commands end-effector poses. One action row $a\in\R^{20}$ holds, for each arm, a translation offset, a rotation offset in the 6D representation $\rho$ of \citet{zhou2019rot6d}, and an absolute gripper command $g\in[0,1]$:
\begin{equation}
    a = \big[\,\underbrace{\Delta p^{\mathrm{L}}}_{3},\ \underbrace{\rho(\Delta R^{\mathrm{L}})}_{6},\ \underbrace{g^{\mathrm{L}}}_{1},\ \underbrace{\Delta p^{\mathrm{R}}}_{3},\ \underbrace{\rho(\Delta R^{\mathrm{R}})}_{6},\ \underbrace{g^{\mathrm{R}}}_{1}\,\big].
    \label{eq:action-row}
\end{equation}
Both offsets are taken in the world frame from the arm's measured pose $(p_t,R_t)$ at the observation time $t$, for every commanded target $(p^\star_\tau, R^\star_\tau)$ of the chunk:
\begin{equation}
    \Delta p_\tau = p^\star_\tau - p_t, \qquad \Delta R_\tau = R^\star_\tau R_t^{\top}.
    \label{eq:anchor}
\end{equation}
Every row is anchored on the same measured pose, so errors do not accumulate within a chunk, and each new chunk starts again from a fresh measurement. The model predicts the five rows $[t{+}5,\ t{+}10)$: the chunk decoded from observation $t$ is executed when the previous one ends, so chunks run back to back, inference has one full \figdeadline{} period, and no blending, temporal ensembling \citep{act} or inpainting \citep{rtc} is needed.

\colorbold{Action tokenizer.} A small autoencoder, trained once and then frozen, turns each chunk of five rows into five discrete tokens. A transformer encoder reads the whole chunk, both arms at once, and outputs five latent vectors; finite scalar quantization (FSQ, \citealt{fsq}) rounds each of them to one of \figcodebook{} codes; a transformer decoder maps the five codes back to the chunk. Encoder and decoder have \figcodecsize{} parameters each (\Cref{app:arch:codec}).

\colorbold{Precision where it matters.} Five 12-bit tokens carry 60 bits for a chunk of 100 numbers, so the codec has to decide where to be precise. We want it to be most precise on small, fine motions. Most chunks are small, and an error of a few millimeters is a large fraction of a fine motion but a small fraction of a large transport motion, which the policy also corrects from the next observation. We therefore shape the codec's input so that its resolution is finest for small offsets. First, each motion dimension $j$ is scaled symmetrically around its rest value $o_j$ ($0$ for translations, the identity for rotations), so that zero motion maps exactly to $0$ and small motions lie around it:
\begin{equation}
    y_j = \mathrm{clip}\big((x_j-o_j)/s_j,\ -c,\ c\big), \qquad s_j = \max\big(|q_{01,j}-o_j|,\ |q_{99,j}-o_j|\big), \qquad c=4,
    \label{eq:qreg}
\end{equation}
where $q_{01},q_{99}$ are the 1st and 99th percentiles; the usual z-score or quantile min-max scaling (e.g.\ \citealt{pi05,fast}) would place rest at an arbitrary value. Second, as in speech codecs \citep{g711}, each normalized motion coordinate is warped with the $\mu$-law
\begin{equation}
    F_\mu(y) = \operatorname{sign}(y)\, c\, \frac{\ln\!\big(1+\mu|y|/c\big)}{\ln(1+\mu)}, \qquad \mu=30,
    \label{eq:mulaw}
\end{equation}
which stretches values near zero and compresses large ones, so that a uniform reconstruction error in the warped space is small for small motions and larger for large ones (\Cref{app:arch:action}). Grippers stay in $[0,1]$ and are not warped. A consequence is that an arm holding still is reproduced almost exactly. This matters in closed loop: because each chunk is re-anchored on the current pose, a small but consistent error on a resting arm is applied again at every step, and with the first five-token codec we deployed it made the idle arm drift. Together with an L1 reconstruction loss and more training data, these choices reduce that drift by $4.5\times$, at the cost of precision on the largest motions (\Cref{app:arch:codec-design}).

\colorbold{Interface to the language model.} The \figcodebook{} codes are added to the vocabulary as new tokens, and an action turn is always exactly five of them, sampled with the vocabulary restricted to action tokens. Image and state tokens are prefilled in one parallel pass, but output tokens are decoded one at a time, so a short, fixed action turn keeps the sequential cost of a control step at five decoding passes. Tokenizing each dimension separately would take 100 tokens per chunk \citep{brohan2023rt2,kim2024openvla}, and FAST \citep{fast}, which compresses each chunk with a discrete cosine transform followed by byte-pair encoding, produces a number of tokens that varies with the motion in the chunk.

\subsection{One Stream with Eviction}
\label{sec:arch:stream}

\begin{takeaway}
\textbf{Training-time masking and inference-time KV eviction compute the exact same function.} Persistent turns (instructions, reasoning, and their trigger observations) stay exact in full attention, while routine action steps are evicted from the KV cache yet retained in the Gated DeltaNet state---supporting 5--10 minute episodes with zero train--inference mismatch.
\end{takeaway}

Most steps at \figctrlhz{} are routine observation--action pairs, and keeping exact keys and values for all of them would make full attention grow linearly with the episode. We mark every turn as \emph{persistent} or \emph{transient}. The system prompt, user instructions and interventions, and reasoning turns (which occur at task start, subtask boundaries, and recoveries) together with the observations they respond to are persistent. The observation and action of a routine step are transient: they see each other during their step and are evicted from the full-attention KV cache when the next step begins, in the spirit of streaming VLMs \citep{streamingvlm}. The GDN layers are never masked, so an evicted step is compressed into their state rather than forgotten.

In training, this is one attention mask on the full-attention layers (\Cref{fig:eviction}a): for query $q$ and key $\kappa$ in the same episode,
\begin{equation}
    M(q,\kappa) = \big[\kappa \le q\big] \wedge \Big( \big[\mathrm{step}(\kappa)=\mathrm{step}(q)\big] \vee \big[\kappa\ \text{persistent}\big] \Big),
\end{equation}
evaluated for a whole episode in a single FlexAttention pass. At inference, a transient step's KV entries are dropped when the next user turn arrives while the GDN state carries forward (\Cref{fig:eviction}b), so a model trained on whole episodes of up to 1.4M tokens deploys in the exact regime it was trained in.

\colorbold{One control step.} At frame $t$, \ourmodel prefills the new user turn, decides with its first token (\Cref{sec:arch:act-or-think}), and either decodes four more action tokens, which the frozen decoder turns into targets for frames $[t{+}5,\,t{+}10)$, or writes a reasoning turn with speculative decoding by a separately trained DFlash2 drafter \citep{dflash2} (\Cref{sec:infra:inference}). Median action latency, including prefill, falls within the \figdeadline{} period on all three GPUs we profiled (\Cref{fig:latency}). \Cref{tab:model_configs} lists the full configuration.

%% file: body/data.tex

\section{Data}
\label{sec:data}

\ourmodel trains on three families of data: vision-language (VLM) data, robot reasoning data and synthetic data. We tokenize images, video, state and actions, and convert every data source to a standard multimodal interleaved document format, so that the model trains with a simple next-token prediction loss (\Cref{sec:train:objective}). \textit{The VLM data} (\Cref{sec:data:vision}) retains the general perception and reasoning abilities of the language model. \textit{The robot reasoning data} (\Cref{sec:data:robot}) interleaves the task request, visual observations, plans, reasoning and actions in one long document, which teaches the model to solve long-horizon robotics problems from real-world experience. \textit{The synthetic data} (\Cref{sec:data-synthetic}) complements the real-world data: it cold-starts the robot on dexterous and reasoning-heavy tasks, strengthens counterfactual reasoning and steerability, and supports advanced abilities such as in-context learning.

\subsection{VLM Data}
\label{sec:data:vision}

We train the model on public vision-language data to retain the vision-language capabilities of the base model for general QA and simple reasoning. The data covers visual instruction following, spatial grounding, dense video captioning, text and visual reasoning, language reasoning and mathematics, and temporal localization in egocentric video. We defer the co-training mixture breakdown to \Cref{app:data:vision}.

\subsection{Robot Reasoning Data}
\label{sec:data:robot}

Apart from VLM data, we construct reasoning traces upon robotic manipulation episodes (\Cref{fig:data-mixture}). Each episode becomes one document that interleaves the task request, camera observations, reasoning, actions, user steering and model responses. Since the model parses continuous robot actions as text, VLM and robot reasoning data share one format. Below, we introduce how we preprocess the data, annotate the chain-of-thoughts, and insert user interaction into robot reasoning documents.

\paragraph{Preprocessing.}
\label{sec:data-filtering}

\begin{figure}[!htbp]
  \centering
  \includegraphics[width=\linewidth]{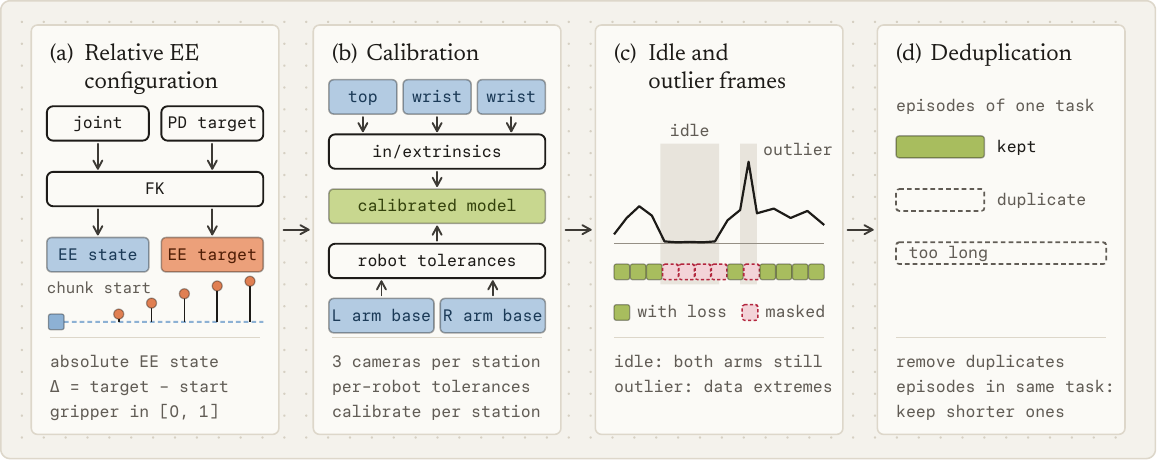}
  \caption{\textbf{Preprocessing.} Raw joint-space teleoperation is converted to a relative end-effector configuration, calibrated, masked for idle and outlier frames, and deduplicated.}
  \label{fig:preprocessing}
\end{figure}

\Cref{fig:preprocessing} shows the four steps that turn raw teleoperation into training episodes. (a)~We convert the joint commands and the measured joint positions into end-effector poses with forward kinematics, normalize the gripper width, and define each action as the target pose minus the measured pose at the start of its chunk. (b)~We calibrate the cameras of every station and the hardware tolerances of every robot, to support data annotation. (c)~We mask idle frames and outlier frames: they stay in the episode as context but carry no loss. (d)~For our major dataset, we remove duplicate episodes and keep, for each task, the shortest episodes that together reach 95\% of its spatial coverage. \Cref{app:preprocessing} gives the details.

\paragraph{Annotation.}
\label{sec:data-annotation}

\begin{figure}[H]
  \centering
  \includegraphics[width=\linewidth]{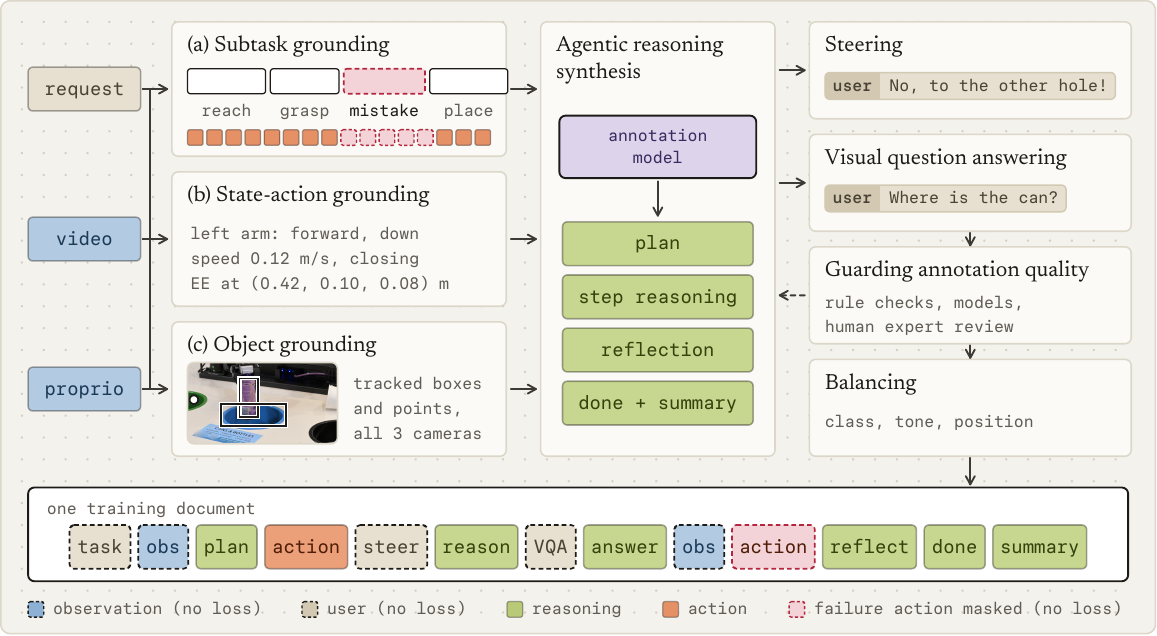}
  \caption{\textbf{Annotation.} Subtask, state-action and object grounding feed the annotation agent, which writes the reasoning. Steering and VQA turns are inserted, quality checks refine the harness, and balancing sets the final mix. Bottom: the structure of one training document. Colors follow \Cref{fig:architecture}; a dashed outline marks a masked span, which stays in the context but carries no loss.}
  \label{fig:annotation}
\end{figure}

\Cref{fig:annotation} shows the annotation pipeline. The annotation is driven by internal models based on three categories of grounding information: (a)~subtasks, where we annotate every failure segment of the real robot data and mask its actions from the loss; (b)~state-action text with the movement direction, speed and gripper state of each arm, inspired by \citet{zha2026lap}; and (c)~object tracks, as boxes and points, from tracking and detection models \citep{sam3,sam2,molmo}. An agentic reasoning step writes the plan and the step-by-step reasoning, and after every failure segment it adds a reflection and correction reasoning. Each episode ends with a task-done token, which our deployment harness uses to reset the arms, followed by a short summary. We then insert steering and question turns, check the quality with rules, models, and human experts, and balance the final mix.

For real-world demonstrations, humans and models label subtasks, and neural trackers locate objects. In ABC, we restore recorded simulator states to render object masks for bounding boxes and extract object motion and gripper contacts. Agents use these signals to label subtasks and mistakes. Each task's evaluator determines episode success from the simulator states.

\begin{figure}[!htbp]
  \centering
  \includegraphics[width=\linewidth]{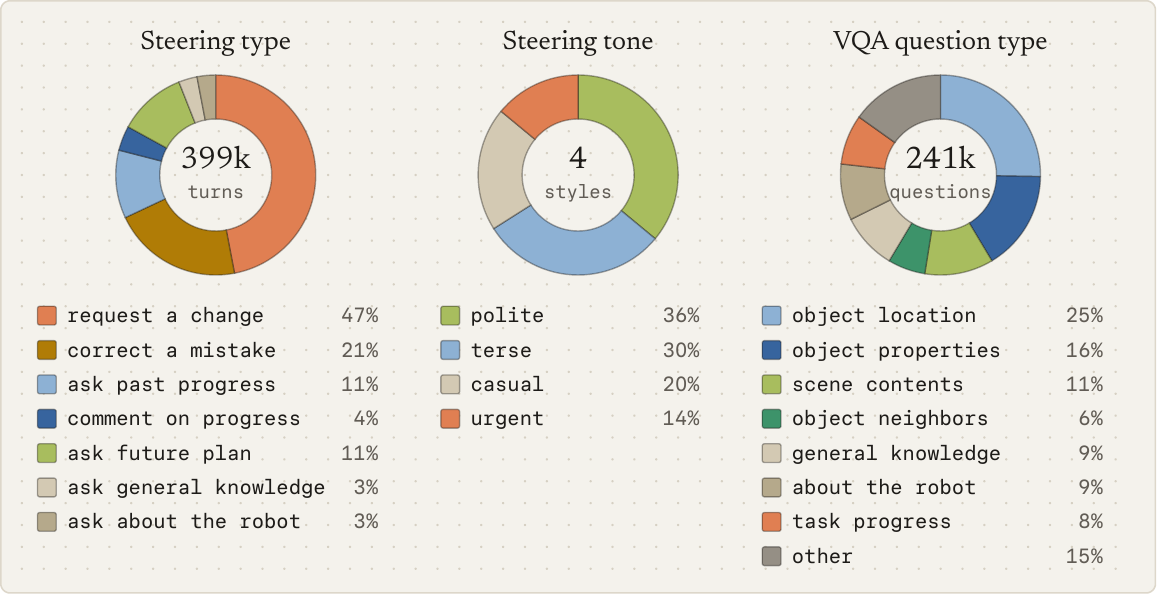}
  \caption{\textbf{Steering and visual question answering.} Left: content and tone of the 399k steering turns. Right: type of the 241k VQA questions: where an object is, its properties (color, material, open or closed), what the scene contains, what lies left or right of an object, general knowledge, questions about the robot, and task progress. Other covers what the robot holds, what it did earlier, why it takes its current step, and where objects could go.}
  \label{fig:steering-vqa}
\end{figure}

\paragraph{User Interaction.}
Apart from the model's reasoning monologue (chain-of-thought), we also insert user interaction into the documents (\Cref{fig:steering-vqa}). Steering turns mostly request a change to the task. The others correct a mistake, ask about past progress or the future plan, comment on progress, or ask general or robot-related questions, and each has a polite, terse, casual or urgent tone. Visual questions ask where an object is, what its properties are, what the scene contains or what lies next to an object, as well as about task progress, general knowledge and the robot itself; most answers include a box or a point.

\subsection{Synthetic Data}
\label{sec:data-synthetic}


Teleoperation data doesn't have all the behaviors we want to learn. Instead of acquiring data that natively has these behaviors, we can efficiently generate these behaviors synthetically instead by repurposing existing data, distilling from the model's own generated rollouts, and fully synthetic scripted rollouts.

\colorbold{Video In-context learning.} \ourmodel represents text, images and actions in a single autoregressive sequence (\Cref{sec:arch:formulation}) and thus natively supports videos in context and steering through videos. This is useful because it can be easier to specify behaviors through video rather than text. For example, we can provide a video of a demonstration of a task and simply have the policy follow the demonstration: video in-context learning. However, teleoperated data doesn't come in this paired video and rollout format. We synthetically generate this by replacing the opening task instruction with the rollout's own overhead-camera video and a short request to perform the demonstrated task. We make this replacement in 54{,}009 training documents (49{,}082 real teleoperation and 4{,}927 simulated). Notably, this introduces a train-inference mismatch: during training, the images match the prepended video, but at inference time this isn't necessarily the case. However, we find the model is still able to do video in-context learning in both simulation and real and even from human demonstrations. We attribute this to the model's general video understanding capability.

\begin{figure}[!htbp]
    \centering
    \includegraphics[width=\linewidth]{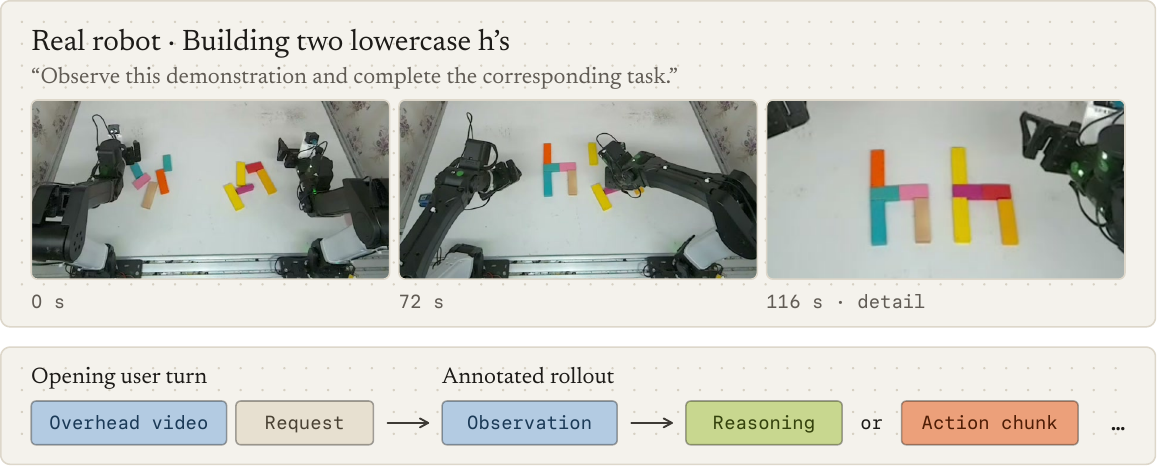}
    \caption{%
        \textbf{Constructing a video in-context learning example from a real-robot rollout.}
        The opening user turn pairs the quoted request with an overhead video of the robot arranging colored blocks into two lowercase h's. The strip shows three frames, with the final arrangement enlarged. The same rollout supplies the observations and the supervised reasoning and actions that follow.
    }
    \label{fig:video-icl}
\end{figure}

\phantomsection\label{sec:data:dagger}
\colorbold{Agentic DAgger} We collect trajectories with \emph{Agentic DAgger} by rolling out \ourmodel in simulation with the VLM supervisor in the loop. The supervisor is provided with privileged simulator state such as object poses and contacts, as well as parts of the rollout history so far, including observations and text turns. The supervisor reviews each plan and checks for mistakes during execution (\Cref{app:data:dagger}). Using the available context as well as tool calls to request more information, the supervisor then determines whether there was actually a mistake or not. If it finds a mistake, the supervisor lets a plausible self-recovery attempt play out. During the rollout, the supervisor can send a steering message as a user turn, replace an existing assistant turn, or append an entirely new assistant turn. If the guided attempt fails, the simulator and policy context can be restored to the point of intervention for a retry with a revised correction. For example, for chess setup, the supervisor can locate the groundtruth placement goal for each piece \ourmodel interacts with and verify it through the board geometry from the simulation state. The supervisor can then use this evidence to append a correction as a user turn or to replace a mistaken reasoning turn with a corrected plan. The supervisor only takes corrective actions using text turns, and \ourmodel samples every recovery action chunk in these rollouts, conditioning on supervisor changes.

\begin{figure}[!htbp]
    \centering
    \includegraphics[width=\linewidth]{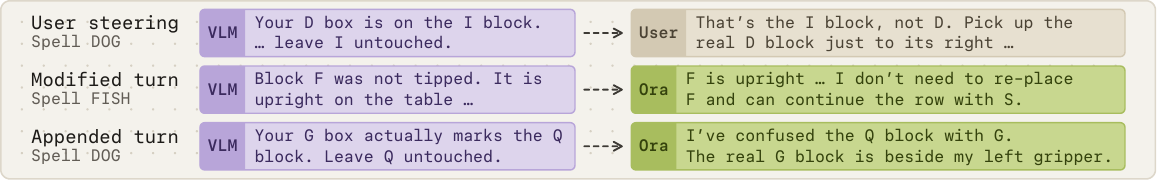}
    \caption{\textbf{Agentic DAgger relabeling.} Each row pairs a supervisor correction (left) with the resulting user or assistant turn in the training document (right). Examples are abridged and omit visual groundings.}
    \label{fig:dagger-relabeling}
\end{figure}

The corrected rollouts are collected into the training documents where they share the same format as the teleoperated training documents. We relabel 6{,}667 user corrections offline. We keep 2{,}068 as \emph{user steering}. We \emph{modify} 675 existing reasoning turns. We \emph{append} 3{,}924 self-reflection turns (\Cref{fig:dagger-relabeling}). Ultimately, these are then added to the mid-training mixture where they are supervised like normal training documents. Our corpus contains 5{,}176 rollouts across nine ABC tasks in spelling, relative placement and chess (\Cref{app:data:dagger}).

\subsection{Data Mixture}
\label{sec:data-mixture}

\begin{figure}[!htbp]
  \centering
  \includegraphics[width=\linewidth]{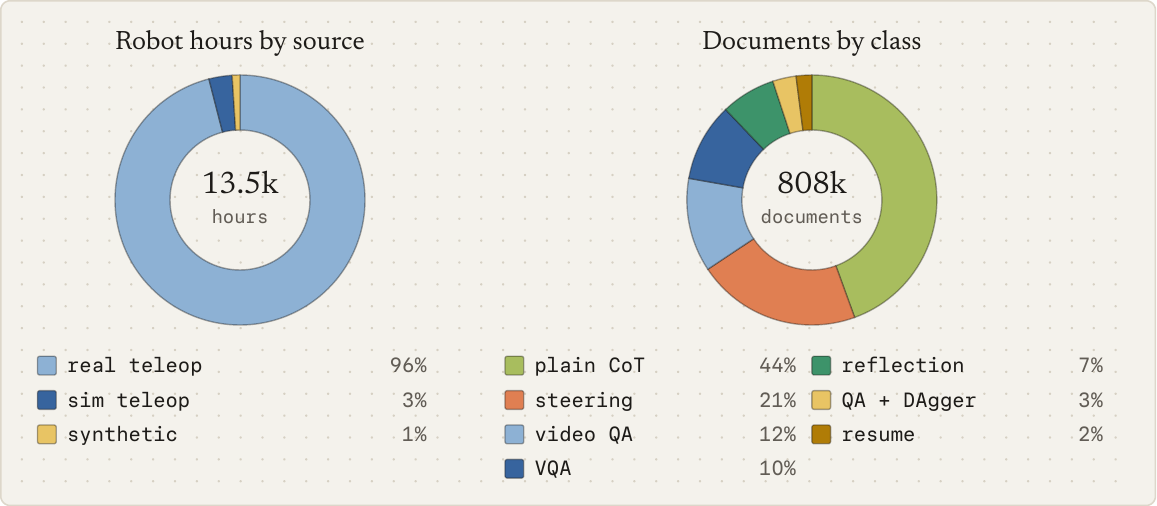}
  \caption{\textbf{Training data mixture.} Left: robot hours by source. Right: robot training documents by class.}
  \label{fig:data-mixture}
\end{figure}

The final mixture spans 13.5k hours of robot episodes in 808k training documents (\Cref{fig:data-mixture}). About 96\% of the robot hours are real bimanual teleoperation across nearly two thousand tasks. Simulated teleoperation adds about 3\%, with tasks that are rare in the real data such as games, counting and memory. Synthetic data adds about 1\%. We also reuse robot videos for 100k video question-answering documents without actions.

We balance the mixture at three levels. First, we fix the share of each document class: plain episodes, steering, questions, mistakes with reflection, and episodes that start in the middle. Second, we set quotas for the types, tones and positions of the steering turns and questions. Third, we select episodes per task by coverage (\Cref{sec:data-filtering}). Finally, we shuffle the documents so that every data-loader worker sees the same class mix. Robot sources are then sampled with per-source weights, and vision-language documents with fixed family weights (\Cref{app:data:sampling}).

%% file: body/training.tex

\section{Training Recipe}
\label{sec:training}

\ourmodel is trained in two stages (\Cref{tab:train-stages}). \emph{Mid-training} starts from \figbackbonename{} and trains the whole model with next-token prediction on complete robot episodes, packed together with vision-language co-training data into sequences of 1.5M tokens. \emph{RL post-training} then optimizes the same model on tasks in simulation, with rollouts that run the deployed inference path, including KV eviction, and a policy-gradient objective over every sampled token, reasoning and actions alike. The objective and the masking scheme of \Cref{sec:train:objective} are shared by all supervised training.

\begin{table}[t]
    \centering
    \small
    \begin{tabular}{@{}lll@{}}
        \toprule
                          & \colhead{Mid-training}                                & \colhead{RL post-training} \\
        \midrule
        Initialization    & \figbackbonename{}                                    & mid-trained model \\
        Data              & robot episodes + vision-language co-training          & ABC + 75 reasoning sim tasks, on-policy \\
        Objective         & next-token cross-entropy (\Cref{sec:train:objective}) & Dr.~GRPO, terminal task reward \\
        Sequence          & 1.5M tokens, whole episodes up to 1.43M               & one episode per sample \\
        Trained           & all parameters, incl.\ vision encoder                 & all but the vision encoder \\
        Scale             & 100k steps, $\approx$6M tokens/step                   & 200 Dr.~GRPO updates \\
        Compute           & 256 H200                                              & 240 H200 \\
        \bottomrule
    \end{tabular}
    \caption{\textbf{Training stages of \ourmodel.} The action codec (\Cref{sec:arch:action}) is trained separately beforehand and is frozen in both stages.}
    \label{tab:train-stages}
\end{table}

\subsection{Training Objective}
\label{sec:train:objective}

\colorbold{Objective.} Training uses next-token cross-entropy on assistant tokens only: reasoning and response text, action tokens, and end-of-turn tokens, with equal weight. User turns, images and state are context, not targets. Action turns that the data marks as hesitant or erroneous (for example, a teleoperator pausing before a correction) stay in context but are excluded from the loss. The model therefore conditions on its mistakes without learning to imitate them. Action and text tokens share one softmax over the joint vocabulary, so there is no loss balancing between an action head and a language head. The data mixture is described in \Cref{sec:data}.

\colorbold{Action-history masking.} A model that sees its own past actions can learn the shortcut of copying them, since consecutive chunks are strongly correlated, and then fails to react to what it sees, a failure known from behavior cloning with observation histories \citep{bansal2018chauffeurnet,wen2020copycat}. During training, we replace about 10\% of each episode's action turns, in spans of 2--6 consecutive steps, with \texttt{<|action\_mask|>} placeholders, five per step, and compute no loss on them. The actions after a masked span must then be inferred from observations and from the state of the task rather than extrapolated from the last chunk. Masking is never applied at inference.

\subsection{Mid-training}
\label{sec:train:midtrain}

\colorbold{Initialization and trained parameters.} Mid-training starts from the released \figbackbonename{} weights. The embedding and output rows of the 4,098 new tokens (\Cref{sec:arch:action}) are drawn from $\mathcal{N}(0, 0.02^2)$. All parameters are trained, including the vision encoder. The action codec is not part of the network: it is applied to the data before training and stays frozen.

\colorbold{Whole episodes in one sequence.} Every training sequence holds 1,499,136 tokens. Robot episodes are never truncated: each episode is one document, from its user prompt to its final step, and an episode that does not fit is skipped rather than cut. Sequences are filled in two tiers. Robot episodes are placed first, into up to 1.43M tokens of the sequence: the loader keeps two sequences open and puts each episode into the fuller one that still has room. The remaining space is then filled with vision-language co-training documents, so that every sequence mixes long robot episodes with ordinary VLM data. Packing uses 99.8\% of the available tokens. Within an episode, the model observes every fifth robot frame (\Cref{sec:arch:action}), with the phase of this sub-sampling drawn at random per episode and changed every time the source is revisited.

\colorbold{Optimization.} We use AdamW with $\beta=(0.9, 0.95)$, $\epsilon=10^{-8}$, weight decay 0.01 (none on biases, norms, embeddings and the gating parameters of the GDN layers), gradient clipping at 1.0, and a constant learning rate of $2\times10^{-5}$ after a linear warmup (1,000 steps in the final phase). Alongside the primary next-token cross-entropy loss, we retain \figbackbonename{}'s single-depth multi-token prediction (MTP) head with auxiliary loss weight $0.1$. Computation is in bf16 with fp32 master weights and gradient reduction. Each optimizer step processes four packed sequences, about 6M tokens, without gradient accumulation. \Cref{sec:infra:training} describes the parallelism that fits a 1.5M-token sequence on 64 GPUs.

\colorbold{Phases.} Mid-training ran in six consecutive phases, each initialized from the previous phase's final weights, as new robot data became available. Some phases continue the optimizer state of the previous one; the others start a fresh optimizer with a new warmup. Across phases, the optimizer settings stay the same, while the robot data mixture grows and is re-weighted and the robot share of each sequence grows from 1.35M to 1.43M tokens. In total, mid-training ran 100k optimizer steps, or about 0.6T tokens of sequence capacity.

\colorbold{Mixture weights.} Robot sources are sampled with per-source weights that up-weight small, targeted sources and down-weight the largest teleoperation corpora. Co-training documents are drawn from fixed per-family weights. Sources are listed in \Cref{sec:data}.

\colorbold{Augmentation.} Robot episodes are augmented as follows:
\begin{itemize}[leftmargin=*,itemsep=1pt]
    \item \emph{Cameras.} Per episode, camera order is shuffled and camera names are re-sampled from a list of naming conventions; at 2\% of steps one camera is dropped (\Cref{app:arch:observations}).
    \item \emph{Images.} Per-source random crops within a safe region and random downsizing, followed by photometric jitter (brightness 0.15, contrast 0.2, saturation 0.2).
    \item \emph{State.} The proprioceptive state is removed from half of the episodes, and perturbed in the rest (5\,mm, 1$^\circ$, 0.025 on the gripper).
    \item \emph{Synthetic stalls.} In 1\% of the stretches where the robot barely moves for at least six frames, we insert a synthetic stall of 1--6 steps, with no loss on the inserted steps, to train resuming after a pause.
    \item \emph{Action-history masking} (\Cref{sec:train:objective}).
\end{itemize}

\subsection{RL Post-training}
\label{sec:train:posttrain}

\begin{takeaway}
\textbf{Because actions are discrete tokens in the same stream as text, \ourmodel runs standard frontier-LLM reinforcement learning out of the box.} Dr.~GRPO runs unchanged on Miles and SGLang with a single terminal task reward, jointly optimizing reasoning, reasoning--action switching, and motor control under one next-token policy gradient---without diffusion-RL workarounds or bespoke robotics RL infrastructure.
\end{takeaway}

\colorbold{Rollouts.} RL runs on tasks of the ABC simulation benchmark \citep{abc2026} and our 75 tabletop reasoning tasks (\Cref{sec:eval:reasoning}), with bimanual YAM arms simulated in MuJoCo. Each rollout is one episode played exactly as at deployment (\Cref{sec:arch:stream}): one long multi-turn session in the SGLang inference engine, with the same KV eviction of transient steps, the same first-token decision between acting and reasoning, and the same constrained decoding of action turns. Each episode runs in its own simulator process, and eight simulators share one inference engine. During RL, the vision encoder is frozen.

\colorbold{Reward.} Each episode receives one terminal reward, the score of the task's own verifier, normalized to $[0,1]$. The verifiers give partial credit, for example for each object placed correctly. There is no reward on the text: the reasoning is not scored for its format, its groundings or its correctness. Binary task success is logged separately and is not used as the reward.

\colorbold{Objective.} We use Dr.~GRPO \citep{drgrpo}, a variant of GRPO \citep{grpo}. For each update, every selected task contributes a group of 16 episodes that share one simulated scene and one policy version. The advantage of an episode is its reward minus the group mean, without normalizing by the group's standard deviation. Every sampled token of the episode receives that advantage: the first-token decision, reasoning and response text, action tokens, and the end-of-episode token. Tokens that are forced by the protocol, and all observation tokens, receive none. The importance ratio uses the inference engine's own log-probabilities of the sampled tokens as the behavior policy and is clipped at $1\pm0.2$. There is no KL penalty and no reference model; instead, an update is accepted only if its estimated KL divergence from the behavior policy stays below 0.01, and rollouts are generated by a policy at most one update old. We use Adam with a constant learning rate of $2\times10^{-6}$ and no weight decay.

\colorbold{Exact action likelihoods.} Every action token has an exact log-probability, computed in the same forward pass as the text, so Dr.~GRPO applies to actions exactly as it does to text, on the same inference and training stack. Diffusion and flow-matching policies have no tractable action likelihood; RL for them treats the denoising chain as a decision process \citep{dppo} or injects noise into the sampler to obtain one \citep{flowgrpo,reinflow,pirl}.

\colorbold{One objective for reasoning and actions.} Because reasoning text and action tokens share the episode's advantage, the policy gradient updates the first-token decision of when to reason (\Cref{sec:arch:act-or-think}), the reasoning itself, and the actions together: a sampled plan in a high-reward episode is reinforced along with the actions that carried it out. The reasoning therefore improves only through the outcomes it leads to.

\colorbold{Tasks and scale.} The RL run trains jointly across the 29 ABC tasks and the 75 tabletop reasoning tasks (104 tasks total, with horizons up to 128--384\,s depending on task complexity) starting from the mid-trained checkpoint for 200 Dr.~GRPO updates on 240 H200 GPUs (160 learner and 80 inference GPUs, 15--20\,min per update; \Cref{sec:infra:training}); we evaluate this post-RL checkpoint throughout \Cref{sec:evaluation}.

\colorbold{Results.} Across all 104 simulation tasks (2,080 episodes, 20 fixed seeds per task), 200 updates of on-policy Dr.~GRPO more than double binary task success (reached and held through episode end) in BF16 from \textbf{20.2\%} (420/2,080) pre-RL to \textbf{46.3\%} (964/2,080) post-RL: on the 29 ABC tasks, success rises by +27.3\,pp from \textbf{45.3\%} to \textbf{72.6\%} (421/580; 168 RL-only wins vs.\ 10 regressions; dexterity 41.0\% $\to$ 56.5\%, grounding 70.0\% $\to$ 87.5\%, symbolic 48.2\% $\to$ 78.6\%, counting and memory 39.2\% $\to$ 83.3\%), and reaches \textbf{69.0\%} (400/580; 149 RL-only wins vs.\ 12 regressions) under native FP8 serving; on the 75 tabletop reasoning tasks, success more than triples from \textbf{10.5\%} to \textbf{36.2\%} (543/1,500, +25.7\,pp, expanding solved tasks from 29 to 49 of 75; \Cref{tab:eval-reasoning}). Freezing the vision encoder during RL preserves general vision-language accuracy across nine multimodal benchmarks (65.5\% vs.\ 70.3\% for stock \figbackbonename{}) and recovers \textbf{+1.3\,pp} over the pre-RL mid-trained checkpoint (64.2\% $\to$ 65.5\%, improving on 6 of 9 benchmarks; \Cref{tab:eval-vlm}).

\colorbold{How RL reshapes reasoning and execution.} Comparing all 580 matched ABC scenes before and after RL on the profiled FP8 evaluation runs (69.0\%, 400/580) shows how outcome-only updates reorganize both reasoning--action switching and motor execution without any language reward:
\begin{itemize}[leftmargin=*,itemsep=2pt,topsep=3pt]
    \item \emph{Adaptive reasoning--action switching and anti-looping.} Over matched pre-goal spans (ending at the earlier of first success or rollout end across both policies), planning turns per 100 action chunks increase by \textbf{+53\%} overall (2.89 $\to$ 4.40) and by \textbf{+78\%} on the 149 newly won episodes (3.71 $\to$ 6.58), while 90th-percentile turn length shortens (65 $\to$ 55 words) and back-to-back identical plan repeats drop \textbf{16.6$\times$} (298 $\to$ 18; exact in-episode repeats 13.0\% $\to$ 8.2\%). For example, on \emph{Spell BAIR} (seed~14), the pre-RL policy repeated the same pickup plan 32 times across 65 turns and failed, whereas post-RL emitted 10 distinct plans with zero repeats and succeeded in 33.4\,s. Once the simulator goal holds, text turns drop by \textbf{$-$84\%} (2.00 $\to$ 0.32 per 100 chunks).
    \item \emph{Faster, steadier physical execution.} Across the 251 episodes solved by both checkpoints, RL reaches first simulator success sooner in \textbf{245 (97.6\%)}, reducing median time to success from 25.1\,s to \textbf{18.6\,s} (mean 30.4\,s $\to$ 18.3\,s), while cutting achieved-then-lost regressions by more than 3$\times$ (17.3\% $\to$ 5.4\% of ever-successful episodes).
    \item \emph{Limits of terminal-only reward.} Inspecting the same rollouts shows two behaviors that pure outcome reward does not optimize on its own. First, explicit \texttt{<|robot\_task\_done|>} terminations fall from \textbf{62.4\%} of episodes to \textbf{3.8\%} (88.1\% $\to$ 0.9\% on ever-successful trials): because pre-RL triggered false-positive stops on 34.5\% of its terminations and the verifier gives no time bonus, RL learns that holding still until timeout is safer than risking an early stop. Second, while coordinate-grounded turn formatting stays intact (88.4\% $\to$ 88.9\% of turns), outcome-only RL does not monotonically tighten bounding-box IoU once coarse localization suffices for physical success. Adding a small efficiency bonus for early stopping and targeted grounding verifiers where tight localization matters are straightforward fixes.
\end{itemize}

\subsection{Hyperparameters}
\label{sec:train:hparams}

Across all training stages, \ourmodel relies on simple, standard optimization recipes without multi-head loss balancing. \emph{Mid-training} updates all backbone, vision-encoder, and auxiliary MTP ($\lambda_{\text{MTP}} = 0.1$) parameters with AdamW ($\text{lr} = 2\times 10^{-5}$ constant after 1,000-step warmup, $\beta=(0.9, 0.95)$, weight decay $0.01$ excluding 1-D parameters, GDN gates, and embeddings, gradient clip $1.0$) over four 1.5M-token packed sequences per step ($\approx 6.0\text{M}$ tokens; 1.43M-token Tier-1 robot budget with two-row best-fit packing and CP64/HSDP8 on 256 H200 GPUs), paired with 10\% action-history span masking, 1\% synthetic stalls, camera presentation/crop/photometric jitter, and 50\% state dropout. \emph{RL post-training} freezes the vision encoder and optimizes the language model with Dr.~GRPO (group size 16, symmetric PPO clip $1 \pm 0.2$, no reference KL or entropy penalty, hard update-KL acceptance gate $< 0.01$, max policy lag 1) using Adam ($\text{lr} = 2\times 10^{-6}$ constant, $\beta=(0.9, 0.999)$, zero weight decay) for 200 updates on 240 H200 GPUs. The \emph{FSQ action codec} (4+4 Transformer, 4,096 codes, $\mu=30$) is trained beforehand on 40M real teleoperation chunks with L1 loss (batch size 8,192, 250k steps) and frozen, and the \emph{DFlash2 speculative drafter} (15 drafted tokens/step, 16k draft vocabulary) is trained separately by soft-target distillation ($\text{lr} = 5\times 10^{-5}$ cosine, 60k steps). Complete hyperparameter tables for every stage appear in \Cref{app:hparams}.

%% file: body/infrastructure.tex

\section{Infrastructure}
\label{sec:infrastructure}

\subsection{Training Infrastructure}
\label{sec:infra:training}

In mid-training, we use 256 H200 GPUs. Weights and optimizer states are sharded using Hybrid Sharded Data Parallel (HSDP) on groups of 8 GPUs (1 node). We also employ context parallel (CP), where 64 GPUs hold 1 packed sequence of 1.5M tokens. Per-iteration time is 12-16 \unit{\second}. Activation checkpointing (AC) is applied to every attention, Gated DeltaNet and vision block.

In RL, we use 240 H200 GPUs, organized as two concurrent 120-GPU jobs of 80 learner and 40 inference GPUs each (160 learners and 80 inference GPUs total). We use Miles \citep{miles} as our main RL infrastructure. Inference is done via SGLang. Per-iteration time is 15-20 \unit{\minute}.

\subsection{Inference and Serving}
\label{sec:infra:inference}

We use SGLang for parallel rollouts during RL and a custom TensorRT-compiled model for batch-1 inference on physical robots. To profile SGLang at batch size one, we run one simulation station per GPU. We enable DFlash2 only for text turns and match the drafter precision to the policy. Both configurations use dedicated CUDA graphs for action decoding (\Cref{fig:latency}).

Quantization reduces the combined weight footprint of the policy and drafter from 20.3\,GiB in BF16 to 12.7\,GiB in FP8 and 10.4\,GiB in native NVFP4, a 49\% reduction from BF16. On the RTX PRO 6000, switching from BF16 to NVFP4 reduces median action latency from 145.7 to 107.9\,ms and increases text decoding throughput from 338 to 455 tokens/s.

%% file: body/conclusion.tex

\section{Conclusion}
\label{sec:conclusion}

We introduced \ourmodel, a 9B-parameter \ourfamilylong (\ourfamily) that absorbs robot demonstrations directly inside a vision-language model rather than attaching a separate robotics architecture to it. Built on \figbackbonename{} with no separate action expert, diffusion head, or tool-calling layer, \ourmodel encodes five-step motor chunks as five discrete FSQ tokens in the language model's own vocabulary, decides with its first output token at every \figctrlhz{} step whether to reason in camera-grounded text or emit \figactionhz{} bimanual actions, and pairs hybrid Gated DeltaNet / full attention with exact-match training-time masking and inference-time KV eviction to sustain 1M-token (5--10 minute) episodes. Because actions share the same token stream and vocabulary as text, mid-training on 13.5k hours of grounded embodied reasoning data, VLM-supervised \emph{Agentic DAgger}, on-policy Dr.~GRPO reinforcement learning, and quantized speculative serving all run directly on standard LLM infrastructure (Megatron, Miles, and SGLang).

Across both physical and simulated evaluations, a single generalist checkpoint of \ourmodel with no task-specific fine-tuning demonstrates that long-context VLM reasoning and real-time motor control reinforce one another. Within one continuous session, \ourmodel follows unseen human video demonstrations in context, recalls objects seen minutes earlier, diagnoses and recovers from its own failed grasps, adapts immediately to mid-episode human or VLM steering, and executes dynamics-level bimanual manipulation. On independent third-party zero-shot physical benchmarks evaluated on bimanual YAM robots as of December 2026, \ourmodel defines the real-time corner of the speed--capability Pareto frontier: it achieves 53.5\% mean milestone score in 32\,s on average on RoboCurve RoboDojo-RC Tier~1 (the fastest of 19 tested systems and highest-scoring open-weights robot model), reaches 44.7\% mean subtask completion in 3.1\,min at 0.13\,s average prediction latency on XDOF Ember-0 (matching mid-tier frontier models in that harness roughly 6$\times$ faster), and ranks as the top open-source RFM without fine-tuning on RoboColosseum (Open Bimanual YAM track). In simulation, 200 updates of outcome-only Dr.~GRPO lift task success on the 29-task ABC suite from 45.3\% to 72.6\% in BF16 (69.0\% in native FP8, completing solved trials in 25.7\,s on average and processing 0.24M input tokens under live \figactionhz{} control) and more than triple success on 75 tabletop reasoning tasks from 10.5\% to 36.2\% (49 of 75 solved). Freezing the vision encoder during RL preserves 65.5\% average accuracy across nine general multimodal benchmarks (versus 70.3\% for \figbackbonename{}, recovering +1.3\,pp over the pre-RL checkpoint). With NVFP4 weights and DFlash2 speculative decoding in SGLang, policy and drafter weights fit in 10.4\,GiB and deliver action chunks in a median of 58.1\,ms on one B200---well within the \figdeadline{} control period.

\colorbold{Limitations.}
Our results also highlight clear boundaries of the current checkpoint and recipe. First, long-horizon verification and high-dynamics precision remain challenging: on XDOF Ember-0, strict full-task completion is still higher for slower, multi-retry frontier models when time budgets are unconstrained (10.8\% for \ourmodel versus 52.7\% for Astra~6.3); on ABC simulation, three high-dynamics or multi-piece-precision tasks (conveyor picking, ball-tray balancing, and chess setup) remain at 0\% for the generalist checkpoint without task-specific fine-tuning; and all four multi-turn adversarial board games in the 75-task reasoning suite remain at 0.0\%. Second, pure terminal outcome rewards during RL leave specific behavioral gaps---reducing explicit \texttt{<|robot\_task\_done|>} terminations from 62.4\% to 3.8\% on ABC because holding still avoids false-positive penalties, and failing to monotonically tighten bounding-box localization once coarse grounding suffices---while mid-training still incurs targeted VLM regressions on fine-grained OCR and spatial benchmarks (OCRBench $-$9.6\,pp, RoboSpatial $-$19.4\,pp). Third, \ourmodel interacts in alternating half-duplex turns rather than full-duplex streaming.

\colorbold{Future directions.}
Three directions follow naturally from the \ourfamily formulation. First, because the compact five-token FSQ action interface decouples per-step token budgets from actuator dimensionality, the same architecture can scale beyond bimanual parallel-jaw arms to multi-fingered dexterous hands and whole-body humanoids \citep{sonic,leverb,vqace}. Second, pairing outcome-based RL with lightweight efficiency bonuses for timely termination, targeted grounding verifiers, and broader \emph{Agentic DAgger} rollouts offers a scalable path to closing long-horizon verification and multi-turn planning gaps without bottlenecking on human teleoperation. Third, because \ourmodel maintains architectural parity with hybrid-attention VLMs, advances in base multimodal backbones, longer contexts, full-duplex interaction, and System~2--System~1 coordination with stronger supervisors drop directly into the same stack. By releasing \ourmodel's weights, training recipes, inference code, and interactive playground, we hope to provide a practical open foundation for real-time, long-context robot intelligence built directly on standard LLM infrastructure.

%% file: body/related.tex

\section{Related Work}
\label{sec:related}

\paragraph{\colorbold{Robot foundation models.}}
Generalist robot policies evolved from early multi-task control transformers that tokenized observations and low-level actions directly, such as RT-1 \citep{brohan2022rt1}, into vision-language-action (VLA) models initialized from pretrained VLMs, including RT-2 \citep{brohan2023rt2} and OpenVLA \citep{kim2024openvla}. To capture smooth, multimodal continuous trajectories at higher control frequencies, subsequent VLA families introduced separate continuous action experts trained with diffusion or flow matching---exemplified by the $\pi$ series ($\pi_0$, $\pi_{0.5}$, and $\pi_{0.7}$; \citealp{black2024pi0,pi05,pi07}) and the GR00T series (GR00T N1 and GR00T N2; \citealp{gr00t1,gr00t2}), often paired with hierarchical ``System~2 / System~1'' splits between semantic planning and motor execution. In parallel, world-action models (WAMs) such as DreamZero \citep{dreamzero2026} build on video diffusion backbones to jointly predict future visual dynamics and robot actions for stronger zero-shot physical transfer. A complementary line of work revisits discrete action tokenization to restore autoregressive compatibility with language models, including frequency-space tokenization (FAST; \citealp{fast}), Galaxea G0.5 \citep{galaxea_g05}, ordered and neural action codecs (OAT and NAC; \citealp{oat2026,nac2026}), and analyses showing that discrete action representations can match continuous controllers \citep{yi2026discrete}. While prior VLAs and WAMs typically operate over short Markovian observation windows or attach specialized action/video heads that complicate standard LLM serving and on-policy RL \citep{dppo,flowgrpo,reinflow,pirl}, \ourmodel keeps exact architectural parity with a hybrid-attention VLM: five FSQ latent tokens per step live directly in the text vocabulary over a single 1M-token interleaved stream.

\paragraph{\colorbold{Agentic robotics.}}
A distinct paradigm treats pretrained language and vision-language models as high-level agents that control robots through code or tool interfaces rather than native motor tokens. Early frameworks translated natural language into executable Python policies, situated task plans, or 3D affordance value maps---including Code as Policies \citep{liang2023cap}, ProgPrompt \citep{singh2023progprompt}, and VoxPoser \citep{huang2023voxposer}. Recent work elevates this pattern to full agentic workflows: CaP-X \citep{capx} and MAESTRO \citep{shi2025maestro} pair frontier coding agents with modular robotics toolchains and closed-loop visual feedback for zero-shot manipulation, while robot-use agents (RUAs) train VLMs specifically to operate robots over text and tool harnesses---either by distilling frontier manipulation harnesses into compact models as in Guava \citep{liu2026guava}, unifying open-model harnesses as in OpenRUA \citep{openrua} and \citet{yuan2026robotuse}, or applying online simulation RL to reasoning models as in PEAR \citep{tang2026native} and PEAR-Go \citep{chen2026peargo}. Agentic systems inherit broad semantic generalization from frontier VLMs without teleoperation data, but their reliance on scripted motion primitives, Cartesian IK calls, and multi-second tool-calling loops limits high-frequency contact-rich control. \ourmodel bridges these two traditions: it retains multi-turn reasoning, steering, and RL post-training in the same token stream, yet outputs end-to-end latent actions directly at 30\,Hz---an interface that naturally scales in expressiveness to dexterous, contact-rich manipulation, whole-body humanoids, and multi-fingered hands \citep{sonic,leverb,vqace}.

\paragraph{\colorbold{Interaction models and computer-use agents.}}
Closing continuous perception, reasoning, and action loops over long visual histories is also central to computer-use agents (CUAs) and real-time interaction models. Benchmark environments such as OSWorld \citep{xie2024osworld} catalyzed a shift from brittle prompt wrappers around proprietary APIs toward native end-to-end GUI agents trained with unified action spaces, long-horizon reflective reasoning, and multi-turn RL, including UI-TARS \citep{qin2025uitars} and OpenCUA \citep{wang2025opencua}. More recently, the focus has moved from turn-based automation to low-latency, continuously steerable interaction: streaming speech and video-language models such as Moshi \citep{moshi} and StreamingVLM \citep{streamingvlm} bound context cost over live sensory streams, Thinking Machines Lab articulated interactive models as a general paradigm for real-time human--AI collaboration \citep{tml_interaction2026}, and OpenAI's Skydive demonstrated real-time autoregressive computer use \citep{skydive2026}. \ourmodel extends this real-time interaction-model paradigm into physical embodiment, combining hybrid Gated DeltaNet / full attention, exact-match training-time masking and inference-time KV eviction, and native discrete motor tokens to interleave grounded reasoning and 30\,Hz control in one continuous session.

%% file: body/appendix.tex

\input{body/appendix_architecture}
\input{body/appendix_data}
\input{body/appendix_preprocessing}
\input{body/appendix_reasoning_tasks}


\input{body/appendix_hparams}

\input{body/appendix_eval}


%% file: body/appendix_architecture.tex

\section{Architecture Details}
\label{app:arch}

This appendix collects details of \ourmodel's architecture that \Cref{sec:architecture} summarizes. \Cref{tab:model_configs} at the end lists the full configuration.

\subsection{Backbone and Positional Encoding}
\label{app:arch:backbone}

\colorbold{Hybrid linear and full attention.} The language model of \figbackbonename{} (hidden size 4096, MLP width 12,288) has \figlayers{} layers arranged in \figblocks{} identical blocks of three Gated DeltaNet (GDN) layers \citep{gdn} followed by one full softmax-attention layer. The full-attention layers use grouped-query attention with 16 query heads and 4 KV heads of dimension 256, and a sigmoid output gate. Each GDN layer is a linear-attention layer whose memory is a matrix-valued state per head, $S_t\in\R^{d_v\times d_k}$, updated by the gated delta rule,
\begin{equation}
    S_t = \alpha_t\, S_{t-1}\big(I - \beta_t\, k_t k_t^{\top}\big) + \beta_t\, v_t k_t^{\top},
    \qquad o_t = S_t\, q_t,
    \label{eq:gdn}
\end{equation}
where $\alpha_t\in(0,1)$ is a learned, data-dependent decay (forgetting) and $\beta_t\in(0,1)$ a write strength. The term $(I-\beta_t k_t k_t^\top)$ first erases what the state currently stores under key $k_t$ before writing $v_t$, so the state behaves like an associative memory that is overwritten rather than an ever-growing sum. GDN layers have 16 query/key heads and 32 value heads of dimension 128, preceded by a short causal convolution (kernel 4). The state size does not depend on how many tokens have been processed.

For a robot that runs for minutes, the hybrid layout is the key systems property. Only 8 of the 32 layers keep a KV cache, about 32\,KiB per token in bf16 ($8$ layers $\times\,4$ heads $\times\,256 \times 2$ for keys and values $\times\,2$ bytes). The other 24 layers carry the full history in a constant-size state. Full attention provides exact recall of what matters, such as instructions and reasoning. The GDN state provides a lossy, ``fuzzy'' summary of everything, including the thousands of past control steps that full attention no longer sees.

\colorbold{Positional encoding.} The backbone uses multimodal rotary embeddings (MRoPE, \citealt{qwen2vl}), in the interleaved variant of Qwen3-VL and Qwen3.5, with three position axes, time, height and width (interleaved frequency sections of 11, 11 and 10 pairs, applied to 64 of the 256 head dimensions, base $10^7$). Text tokens, including action and state tokens, advance all three axes together. The tokens of an image share one temporal position and are laid out by their row and column in the patch grid. Afterwards, the position counter advances by the larger grid side, not by the number of image tokens. Under eviction, positions are additionally re-indexed: every new control step starts at the end of the persistent (non-evicted) prefix, so transient steps reuse the same position window instead of consuming new positions (\Cref{sec:arch:stream}). This follows the contiguous (3D) RoPE of StreamingVLM \citep{streamingvlm}, which re-indexes positions after KV eviction so that they stay within the trained range. StreamingVLM applies the re-indexing only at inference; \ourmodel uses the same re-indexed positions in training, so both see identical position ids. Position indices therefore grow with the amount of preserved content, not with episode duration. This keeps episodes of a million tokens within the backbone's native positional range of 262k.

\subsection{Observation Encoding}
\label{app:arch:observations}

\colorbold{Images.} Camera frames go through the base model's vision encoder, a 27-layer ViT (width 1152) with $16\times16$ patches. Each group of $2\times2$ neighboring patches is merged into one language-model token, so one token covers $32\times32$ pixels. Images are processed at their native aspect ratio, with a variable number of tokens. Each camera has a token ceiling, and frames above it are resized to fit: depending on the source, about 270--540 tokens for the scene camera and 80--300 for each wrist camera, and up to 1,200 for scenes where detail matters. The ceilings are a direct trade-off between visual detail and how many minutes of interaction fit in context. The vision encoder is trained jointly with the language model.

\colorbold{Cameras are named, not slotted.} VLAs usually assign each camera to a fixed input slot. \ourmodel's user turn instead introduces every image with a textual name, e.g.\ \texttt{left\_wrist: <image>}. During training, the camera order is shuffled and the names are re-sampled per episode from a list of naming conventions (e.g.\ \texttt{left\_wrist}, \texttt{wrist\_left cam} or \texttt{gripper\_left\_rgb}), and at 2\% of steps one camera is dropped. The model thus has to identify views from their names and contents. This works for any number of cameras and lets the same interface describe images that are not robot observations at all, such as a photo of the goal attached to an instruction.

\colorbold{Proprioceptive state as text.} The 20-D state $s_k$ (\Cref{sec:arch:action}) is normalized (\Cref{app:arch:action}), discretized into 256 uniform bins on $[-1,1]$, and written as zero-padded three-digit integers, \texttt{State: 131 087 \ldots\ 255;}. State tokens are ordinary digit tokens of the text vocabulary, which costs about 83 tokens per step. Zero padding makes this count independent of the values, so every step of an episode has the same prefill shape. State is not a privileged input: during training it is perturbed (5\,mm, 1$^\circ$, 0.025 gripper noise) and removed entirely from half of the episodes, so that the policy cannot rely on it at the expense of vision.

\colorbold{Video and text.} Instructions, questions and corrections are plain text in a user turn. Videos, for instance a human demonstration of the task, are sampled at an adaptive frame rate (0.5--10\,fps) under a token budget and encoded as consecutive pairs of frames, each preceded by its timestamp as text (\texttt{<2.5 seconds>}). Apart from streaming (below), this is unchanged from the base VLM, and the same pathways process the vision-language co-training data.

\colorbold{Streaming videos.} The eviction rule of \Cref{sec:arch:stream} also streams videos: each temporal patch of a video in a user turn is treated as a transient segment whose visual details are compressed into the GDN state, while the final patch, the accompanying prompt text, and the model's opening reasoning turn persist in full attention.

\subsection{Action Representation and Normalization}
\label{app:arch:action}

\colorbold{Delay.} We write $d$ for the number of robot frames between the observation and the first row of its chunk, so a chunk covers rows $[t{+}d,\ t{+}d{+}5)$. The policy always uses $d=5$ (\Cref{sec:arch:action}), while the codec is trained on all $d\in\{0,\dots,5\}$, so that a different delay does not require a new codec.

\colorbold{Rotation representation.} Rotation offsets use the continuous 6D representation of \citet{zhou2019rot6d}, $\rho(R) = [R_{:,1};\,R_{:,2}]$, i.e.\ the first two columns of the rotation matrix. Rot6D avoids the discontinuities of Euler angles and axis-angle near $\pi$, and any regressed 6-vector maps back to a valid rotation through Gram--Schmidt orthogonalization. Grippers are absolute commands $g\in[0,1]$, with $0$ open.

\colorbold{Normalization statistics.} With $c=4$ in \cref{eq:qreg}, the identity action maps exactly to $y=0$, the bulk of the data falls in $[-1,1]$, and the clip keeps rare large motions (up to four times the scale $s_j$) instead of saturating them at the percentile. On our data the translation scales are $s\approx7$--$11$\,cm per axis and the rotation scales correspond to roughly $0.12$--$0.34$ per Rot6D entry. Grippers keep their physical $[0,1]$ range. The statistics are computed once on the tokenizer's training chunks (pooled over all delays $d$) and are frozen with the codec.

\colorbold{State.} Proprioceptive state is absolute, so it has no natural origin. We map each dimension to $[-1,1]$ with quantile min-max scaling, using a conservative envelope (per dimension, the lowest per-source $q_{01}$ and the highest per-source $q_{99}$ over all data sources). This more than halves the fraction of frames with a clipped state dimension compared with pooled percentiles (12\% instead of 24\%) and reduces how often a source-specific workspace saturates the state range.

\begin{figure}[!tbp]
    \centering
    \includegraphics[width=\textwidth]{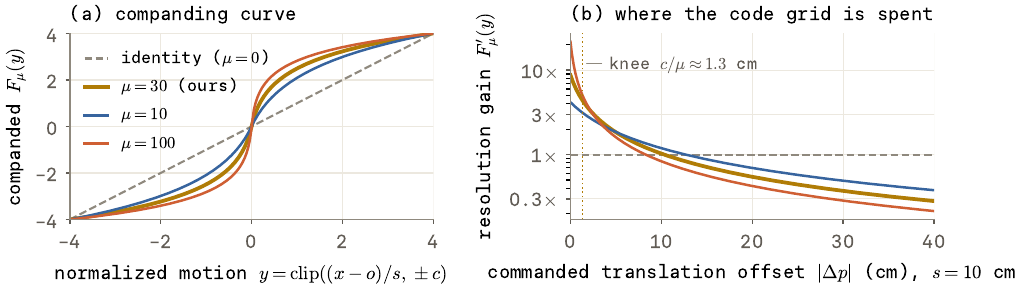}
    \caption{%
        \textbf{Mu-law companding moves the codec's precision toward small motions.}
        \textbf{(a)}~$F_\mu$ (\cref{eq:mulaw}) on the normalized motion range $[-c,c]$, $c=4$. Zero and the clip limits are fixed points.
        \textbf{(b)}~The slope $F_\mu'$ is the factor by which a uniform error in the companded space shrinks (${>}1$) or grows (${<}1$) in physical space, here plotted against a translation offset for a representative scale $s=10$\,cm. With $\mu=30$, offsets below about $1.3$\,cm get up to $8.7\times$ finer resolution, and the largest motions about $3.5\times$ coarser.
    }
    \label{fig:mulaw}
\end{figure}

\colorbold{Mu-law slope.} The slope of the companding function of \cref{eq:mulaw},
\begin{equation}
    F_\mu'(y) = \frac{\mu}{\ln(1+\mu)}\cdot\frac{1}{1+\mu|y|/c},
\end{equation}
is $\mu/\ln(1+\mu)\approx8.7$ at the origin and $\mu/\big((1+\mu)\ln(1+\mu)\big)\approx0.28$ at the clip, a $(1+\mu)=31\times$ ratio. Any fixed reconstruction error $\epsilon$ in the warped space therefore becomes an error of about $\epsilon/8.7$ in normalized units near zero and $\epsilon/0.28$ at the extremes (\Cref{fig:mulaw}). The knee of the curve, where $\mu|y|/c=1$, sits at $|y|=c/\mu\approx0.13$, which is about $1.3$\,cm of translation for a scale of $s=10$\,cm. Gripper channels are not warped, because a gripper is usually fully open or fully closed rather than concentrated near a value.

\subsection{Action Codec}
\label{app:arch:codec}

\colorbold{Encoder.} The encoder is a 4-layer, 512-wide pre-norm transformer (8 heads). The $H=5$ rows of the companded chunk are linearly embedded, receive learned temporal position embeddings, and are concatenated with $K=5$ learned latent queries. After full (non-causal) self-attention, the outputs at the query positions are the chunk's latents. Every latent can therefore attend to the whole chunk and both arms: a token is a learned descriptor of the bimanual motion, not the action of one timestep or one arm.

\colorbold{Finite scalar quantization.} Each latent is projected to $D=4$ scalars and quantized with FSQ \citep{fsq}, which replaces a learned VQ codebook \citep{vqvae} with a fixed grid and therefore has no codebook collapse, commitment loss, or codebook updates. With $L=8$ levels per scalar,
\begin{equation}
    \tilde z_i = \tfrac{L-1}{2}\tanh(z_i),\qquad
    \hat z_i = \mathrm{round}\big(\tilde z_i + \tfrac12\big) - \tfrac12 \in \{-3.5,-2.5,\dots,3.5\},
\end{equation}
where the half-integer shift makes an even number of levels symmetric about zero, and gradients pass the rounding with the straight-through estimator \citep{ste}. The four digits $n_i=\hat z_i+3.5\in\{0,\dots,7\}$ are packed into one categorical index
\begin{equation}
    k = 512\,n_1 + 64\,n_2 + 8\,n_3 + n_4 \ \in\ \{0,\dots,8^4-1=4095\},
\end{equation}
and unpacking is the reverse mixed-radix decomposition. One chunk is therefore $5\times\log_2 4096 = 60$ bits. All five token positions share the same 4,096-entry codebook.

\colorbold{Decoder and output bounds.} The decoder mirrors the encoder: the five dequantized latents (projected back to the codec width of 512, plus learned position embeddings) are concatenated with $H=5$ learned frame queries, and a 4-layer transformer reads one action row out of each frame query. The decoder outputs are bounded to the valid range by construction, $c\tanh(\cdot/c)$ for motion channels and a sigmoid for grippers, before $F_\mu^{-1}$ and the inverse of \cref{eq:qreg} are applied. Decoding all five rows takes a single forward pass of a \figcodecsize-parameter network, and the encoder has the same size. Only the decoder is needed at deployment. Because the decoder output is a chunk of offsets from one measured anchor (\cref{eq:anchor}) and does not depend on previously decoded chunks, there is no autoregressive error accumulation inside the codec.

\colorbold{Training the codec.} The codec is trained once, before the policy, on 40M action chunks from our bimanual teleoperation data, with the delay $d$ (\Cref{app:arch:action}) sampled uniformly in $\{0,\dots,5\}$. The objective is an L1 reconstruction loss in the normalized, companded space, with global batch size 8,192 for 250k steps. We then freeze it: the codec weights, its normalization statistics, and the meaning of every token are fixed for the lifetime of a policy lineage.

\subsection{Codec Design Choices}
\label{app:arch:codec-design}

\colorbold{What the codec has to get right.} Five tokens of 12 bits give the codec a budget of 60 bits for 100 continuous numbers, so it cannot be precise everywhere. We want its precision on small, fine motions: an error of a few millimeters is a large fraction of a fine motion, while on a large transport motion the same error is relatively small and the policy corrects it from the next observation, which is anchored on a fresh measurement (\cref{eq:anchor}). Two failure modes make this concrete. The first is a \emph{consistent} bias on the most common small chunk, an arm holding still. It is re-applied at every step, six times per second, so it integrates into drift, and at a millimeter or less per step it is too small to be seen in the images. The second is the effect of a \emph{single wrong token}. The policy samples its tokens, so it will occasionally be one quantization level off, and the codec decides how far that moves the robot. We therefore evaluate codecs by small-motion error, idle-arm bias, single-token sensitivity and closed-loop drift, and treat average reconstruction error as secondary.

We came to this view through a failure. With the first five-token FSQ codec we deployed (0.4M simulated chunks, MSE, no companding), a deployed policy's idle arm slowly wandered off while the other arm worked. The codec reconstructed a resting arm with a consistent bias of about 1.6\,mm per chunk, and replaying its round-tripped chunks in simulation, with no policy involved, reproduces the drift at 4.7\,mm/s (first row of \Cref{tab:codec-ablation}). The changes below, measured on the same metrics, show what each design choice buys and what it costs.

\colorbold{Data: no trade-off.} Training the same codec on 40M chunks of real teleoperation data instead of 0.4M simulated chunks improves every metric except the gripper, which is essentially unchanged: idle bias falls $5\times$ (1.58 to 0.31\,mm), the single-token effect halves, and drift falls $3\times$. Codecs of this size do not overfit 40M chunks, and the real data helps even on the simulated (ABC) validation set.

\colorbold{Loss: L1 removes the bias.} Most chunks lie near rest, with a long tail of fast motions. Our explanation is the following. With MSE, the decoded output for a code is pulled toward the mean of all chunks sharing it, which includes the tail. L1 pulls it toward the median, which sits on the rest mode. In a controlled comparison on 0.4M chunks, switching from MSE to L1 alone cuts idle bias by $3\times$ (1.58 to 0.50\,mm) and \emph{lowers} average error (5.8 to 5.5\,mm). It does not, however, protect an idle arm from a fast-moving partner: the idle arm's error still grows by 3.3\,mm when the other arm moves fast, compared with 3.5\,mm for MSE.

\colorbold{Companding: small motions against large ones.} This is the central trade-off, and $\mu$ sets where it lands. Both arms share the same 20 latent scalars, so without companding a fast arm's large residuals take most of the resolution and the idle arm is reconstructed coarsely. Mu-law spends resolution on small offsets instead (\Cref{fig:mulaw}). Going from the 40M MSE codec to L1 with $\mu=30$, error on small motions (under 1\,cm) falls from 1.78 to 1.31\,mm, idle bias from 0.31 to 0.12\,mm, the single-token effect from 1.32 to 0.67\,mm, and cross-arm leakage from 2.9 to 1.1\,mm. The leakage reduction comes from companding, not from the loss: on 0.4M chunks, companding alone cuts leakage from 3.5 to 1.4\,mm. In exchange, error on the largest 10\% of motions (over 8\,cm) rises from 9.5 to 13.7\,mm. We accept this because the largest motions are transport, which vision corrects at the next step, whereas sub-millimeter bias is never corrected. Raising $\mu$ to 60 leaves idle-arm bias unchanged (0.13\,mm) and only modestly lowers leakage and the single-token effect, while large-motion error rises to 16.5\,mm and closed-loop drift increases. $\mu=30$ is the better trade-off.

\colorbold{The gripper pays for companding.} Companding stretches the motion channels, so in the loss the uncompanded gripper channels lose relative weight, and gripper MAE roughly doubles (0.025 to 0.047 of the full stroke). The 40M comparison also changes the loss, but the controlled comparison on 0.4M chunks isolates companding: L1 alone barely changes gripper error (0.022 to 0.024), while companding raises it to 0.033--0.044. Companding the grippers as well makes it worse (0.073). This is the main known weakness of the current codec. A per-channel loss weight is the natural fix, which we leave to future work.

\colorbold{Vocabulary size: fidelity against robustness.} Adding one more bit per token ($V=8192$, levels $(8,8,8,16)$, 65 bits per chunk) gives the best average reconstruction of any FSQ codec we trained, and the best large-motion reconstruction among the companded ones. But neighboring codes on the 16-level axis are farther apart in action space, so a single wrong token moves a resting arm by 2.0\,mm instead of 0.67\,mm, and closed-loop drift is higher (1.27 vs.\ 1.04\,mm/s). A policy samples its tokens, so we prefer the code that degrades gracefully. The smaller vocabulary is also an easier 4,096-way classification problem for the backbone.

\colorbold{Joint or per-arm codes: capacity against isolation.} Making each token a product of a left-arm and a right-arm code (same $V$) isolates the arms by construction. Leakage disappears (0.13\,mm), and a wrong token on the busy arm cannot move the idle one. But each arm now has half of the bits, so large-motion error rises to 21.3\,mm, gripper error to 0.067, and closed-loop drift is no better (1.71\,mm/s). With companding, the joint code's leakage is already about 1\,mm, so we keep the joint code.

\begin{figure}[!tbp]
    \centering
    \includegraphics[width=\textwidth]{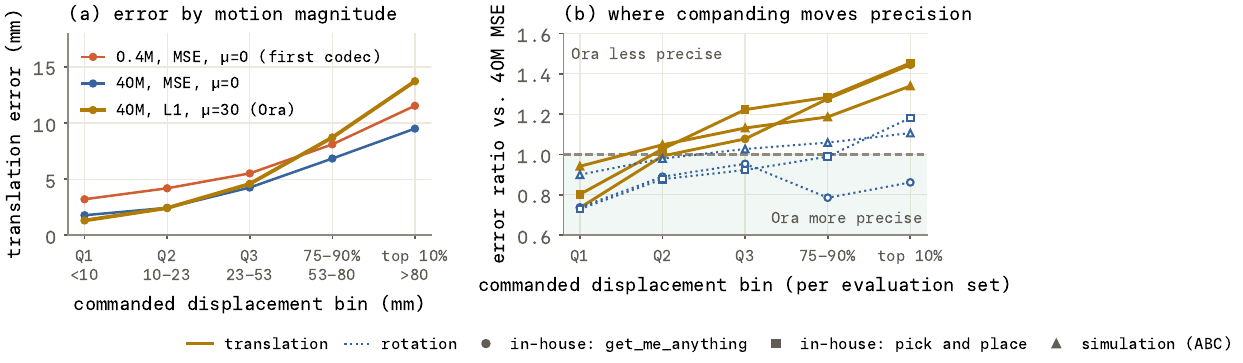}
    \caption{%
        \textbf{Companding trades precision on large motions for precision on small ones.}
        Median round-trip error of the final step of a chunk, with chunks binned by commanded displacement (quartiles plus the top 10\%; no policy involved).
        \textbf{(a)}~Translation error on our main in-house evaluation set. More data (blue vs.\ red) lowers error at every magnitude. L1 with $\mu=30$ (ochre) lowers it further for the smallest motions and raises it for the largest.
        \textbf{(b)}~Error of \ourmodel's codec relative to the 40M MSE codec, per bin, on three evaluation sets. Translation (solid) is more precise in the bottom quartile on every set and up to 45\% less precise in the top 10\%. Rotation (dotted), binned by the same translation magnitude, is more precise in 11 of the 15 bins.
    }
    \label{fig:codec-magnitude}
\end{figure}

\colorbold{Outcome.} The codec we use (\Cref{tab:codec-ablation}, tinted row) is not the most accurate on average: the 40M MSE codec beats it on the largest motions and on the gripper, and the $V=8192$ codec beats it on average, small-motion, large-motion and gripper error. It has the lowest closed-loop drift of all FSQ codecs (1.04\,mm/s), with idle bias near 0.1\,mm and a single-token effect under 1\,mm. Its drift is statistically indistinguishable (paired Wilcoxon test over the 14 episodes, $p=0.43$) from that of a per-arm residual-VQ codec with 14 tokens (138 bits) per chunk in that codec's own deployed setting (no delay, re-anchored at every frame), which we used before and which reconstructs far more precisely (0.6\,mm average translation error), at $2.8\times$ fewer tokens to decode per step. The magnitude-dependent part of this trade-off is shown in \Cref{fig:codec-magnitude}.

\begin{table}[t]
    \centering
    \small
    \setlength{\tabcolsep}{3.5pt}
    \renewcommand{\colhead}[1]{{\color{omniMuted}\ttfamily\scriptsize #1}}
    \begin{NiceTabular}{lccccccc}
        \CodeBefore
        \rectanglecolor{omniOchreTint}{6-1}{6-8}
        \Body
        \toprule
        & \multicolumn{2}{c}{\colhead{Moving arm}} & \multicolumn{3}{c}{\colhead{Idle arm}} & \colhead{Gripper} & \colhead{Closed loop} \\
        \cmidrule(lr){2-3}\cmidrule(lr){4-6}\cmidrule(lr){7-7}\cmidrule(lr){8-8}
        \colhead{Codec} & \colhead{${<}1$\,cm} & \colhead{${>}8$\,cm} & \colhead{bias} & \colhead{1-token} & \colhead{leakage} & \colhead{MAE} & \colhead{drift} \\
        & \colhead{(mm)} & \colhead{(mm)} & \colhead{(mm)} & \colhead{(mm)} & \colhead{(mm)} & & \colhead{(mm/s)} \\
        \midrule
        0.4M, MSE, $\mu=0$ (first deployed) & 3.21 & 11.5 & 1.58 & 2.59 & 3.46 & $\bm{0.022}$ & 4.65 \\
        40M, MSE, $\mu=0$                  & 1.78 & $\bm{9.5}$ & 0.31 & 1.32 & 2.94 & 0.025 & 1.54 \\
        40M, L1, $\mu=30$ (\ourmodel)      & 1.31 & 13.7 & 0.12 & 0.67 & 1.05 & 0.047 & $\bm{1.04}$ \\
        \midrule
        \quad $\mu=60$                     & 1.24 & 16.5 & 0.13 & 0.48 & 0.83 & 0.049 & 1.35 \\
        \quad $V=8192$ (65 bits)           & $\bm{1.11}$ & 11.4 & 0.14 & 2.04 & 1.07 & 0.042 & 1.27 \\
        \quad per-arm codes                & 1.30 & 21.3 & $\bm{0.11}$ & $\bm{0.00}^{\dagger}$ & $\bm{0.13}$ & 0.067 & 1.71 \\
        \quad gripper companded too        & 1.24 & 13.6 & 0.23 & 0.46 & 0.90 & 0.073 & 1.97 \\
        \bottomrule
    \end{NiceTabular}
    \caption{%
        \textbf{Codec design choices trade small-motion fidelity, robustness and isolation against large-motion and gripper fidelity.}
        Codecs use 5 tokens per 5-step chunk (60 bits) unless noted. The first three rows change the training data, then the loss and companding together. The indented rows each change one thing relative to \ourmodel's codec. All numbers are round trips of ground-truth chunks (encode, then decode); no policy is involved.
        \emph{Moving arm}: median translation error of the final step, for chunks whose commanded displacement is under 1\,cm (bottom quartile) and over 8\,cm (top 10\%).
        \emph{Idle arm}: on chunks where one arm holds still for at least 3\,s while the other moves. \emph{bias} is the norm of the mean error, the part that integrates under re-anchoring. \emph{1-token} is the median motion of the resting arm when one FSQ digit of one token is off by one level. \emph{leakage} is the increase in idle-arm error when the other arm moves fast (top vs.\ bottom quartile of its speed).
        \emph{Gripper}: MAE on the $[0,1]$ gripper command.
        \emph{Closed loop}: median idle-arm drift when round-tripped chunks are replayed in simulation with re-anchoring at every step and $d=5$ (14 episodes; the raw demonstrations drift 0.02\,mm/s).
        $^{\dagger}$Most single-digit errors fall on the other arm's code, so the median is zero.
        Moving- and idle-arm metrics are on our in-house bimanual evaluation set, and gripper MAE on held-out teleoperation chunks with $d\sim\mathcal{U}\{0..5\}$.
    }
    \label{tab:codec-ablation}
\end{table}

\subsection{Turn Format and Vocabulary}
\label{app:arch:turns}

\colorbold{Turn format.} \ourmodel uses the base model's chat template. An action turn and a reasoning turn are serialized as
\begin{center}
\begin{minipage}{0.94\linewidth}
\footnotesize\ttfamily\raggedright
\colhead{action turn}\\
<|im\_start|>assistant\textbackslash n<|action\_812|>\allowbreak <|action\_3077|>\allowbreak <|action\_95|>\allowbreak <|action\_4001|>\allowbreak <|action\_1290|>\allowbreak <|im\_end|>\\[3pt]
\colhead{reasoning turn}\\
<|im\_start|>assistant\textbackslash n<think>\textbackslash n\textnormal{\textit{reasoning}}\textbackslash n</think>\textbackslash n\textbackslash n\textnormal{\textit{response}}<|im\_end|>
\end{minipage}
\end{center}
A reasoning turn contains a thinking block and optionally a visible response, for example an answer to the user or a statement of the next subtask. The only additions to the vocabulary are the 4,096 action tokens and two control tokens: \texttt{<|robot\_task\_done|>}, which ends an episode, and \texttt{<|action\_mask|>}, used only in training (\Cref{sec:train:objective}). Their embeddings and output rows are initialized from $\mathcal{N}(0,0.02^2)$. As described in \Cref{sec:arch:act-or-think}, the first token of each turn selects an action turn, a reasoning turn, or the end of the episode.

\subsection{Model Configuration}
\label{app:arch:configs}

\Cref{tab:model_configs} lists the full configuration of \ourmodel.

\begin{table}[t]
    \centering
    \small
    \begin{tabular}{@{}l@{\hspace{2.5em}}l@{}}
        \toprule
        \multicolumn{2}{@{}l}{\colhead{Backbone (from \figbackbonename{})}} \\
        \midrule
        Parameters                  & 9.2B (incl.\ vision encoder) \\
        Layers                      & \figlayers{} = \figblocks{} $\times$ (3 Gated DeltaNet + 1 full attention) \\
        Hidden / MLP width          & 4096 / 12,288 \\
        Full attention              & 16 query heads, 4 KV heads (GQA), head dim 256, output gate \\
        Gated DeltaNet              & 16 query/key heads, 32 value heads, head dim 128, conv kernel 4 \\
        Positional encoding         & interleaved MRoPE (t, h, w), re-indexed under eviction \\
        Vision encoder              & 27-layer ViT, width 1152, patch 16, $2\times2$ merge (32\,px per token) \\
        Vocabulary                  & base text vocabulary + 4,096 action + 2 control tokens \\
        Training context            & whole episodes up to 1.4M tokens, packed to 1.5M \\
        \midrule
        \multicolumn{2}{@{}l}{\colhead{Action interface}} \\
        \midrule
        Action space                & 20-D bimanual EEF: $2\times$[$\Delta p$ (3), Rot6D $\Delta R$ (6), gripper (1)], world frame \\
        Anchor / delay              & measured pose at observation $t$; rows $[t{+}5,\,t{+}10)$ \\
        Rates                       & model step \figctrlhz{}, robot control \figactionhz{}, \figchunk{} actions per step \\
        Normalization               & zero-preserving quantile scaling, clip $\pm4$; mu-law $\mu=30$ (motion only) \\
        Codec                       & transformer enc./dec., 4+4 layers, width 512, 8 heads; \figcodecsize{} each \\
        Quantizer                   & FSQ, 1 group, levels $(8,8,8,8)$ = \figcodebook{} codes; \figchunk{} tokens / chunk (60 bits) \\
        State                       & 20-D absolute EEF; quantile-normalized, 256 bins, $\sim$83 text tokens \\
        \bottomrule
    \end{tabular}
    \caption{\textbf{Configuration of \ourmodel.}}
    \label{tab:model_configs}
\end{table}

%% file: body/appendix_data.tex

\section{Data Details}
\label{app:data}

This appendix collects details of the training data that \Cref{sec:data} summarizes.

\subsection{Sampling}
\label{app:data:sampling}

Robot documents are drawn from their sources with per-source sampling weights, which up-weight small, targeted sources and down-weight the largest ones. Vision-language documents are drawn by family weight (\Cref{app:data:vision}) and, within a family, by per-subset weights.

\subsection{Simulation Data}
\label{app:data:sim}

ABC simulation episodes are re-rendered from the recorded simulator states at $600\times450$ instead of the released videos, about 20\% of them with a path tracer. We add per-frame instruction timelines and reasoning annotations (\Cref{sec:data-annotation}). We also build 12 additional tasks in the same simulator with ABC's object assets, with 5{,}994 training episodes produced by scripted code-as-policy programs (\Cref{sec:data-synthetic}).

\subsection{Generated Data}
\label{app:data:generated}

\colorbold{Opening plans.} Part of the opening plans answer requests that depend on reading text in the scene. They are generated on images from the real teleoperation data, with several requests per image. The annotation agent receives the image and the grounded objects in it, writes a request, and writes the opening plan that answers it, with a box for every object the plan refers to. The plans pass the same checks as the episode annotations.

\colorbold{Robot-video question answering.} Instruction inference documents show the full video of an episode; the model reasons about what the robot did and picks which of several instructions it was carrying out. The other documents ask about the events in the video, such as what the robot did, in which order, and how the scene changed. Questions and answers are written from the grounded signals of the episode, so they refer only to what actually happened.

\colorbold{In-episode questions.} The question is inserted partway through a full episode and is answered with reasoning and a point in the image. Only the answers are supervised.

\colorbold{In-context learning.} An in-context learning document places the overhead video of the same episode in front of an annotated episode. The demonstration keeps only its video, without reasoning, actions or states, and only the episode that follows it is supervised.

\subsection{Agentic DAgger}
\label{app:data:dagger}

The current DAgger data covers nine ABC simulation tasks, including relative placement, spelling and chess. We run the base model on-policy in these tasks and correct it where it fails, for example when it stops before the task is done, hallucinates progress, or does not recover from a failure in time. All 5{,}176 documents contain a recovery. Of these, 1{,}867 retain an explicit user correction. In some episodes we also add a scripted, physically checked return of the arm.

\colorbold{Supervisor.} The supervisor is called on events: on every text turn, when the policy stalls for about 50 control steps, and when the gripper loses contact with the object during a grasp. Each call receives the recent turns, the opening plan of the episode and simulator state, and an evidence tool returns camera frames, robot state and simulator state, such as object poses and contacts, around a requested time or turn. Besides a steering user turn, the supervisor can correct an episode by editing one of \ourmodel's text turns or by appending a new text turn.

\subsection{Vision-Language Co-training}
\label{app:data:vision}

\begin{figure}[h]
    \centering
    \includegraphics[width=\linewidth]{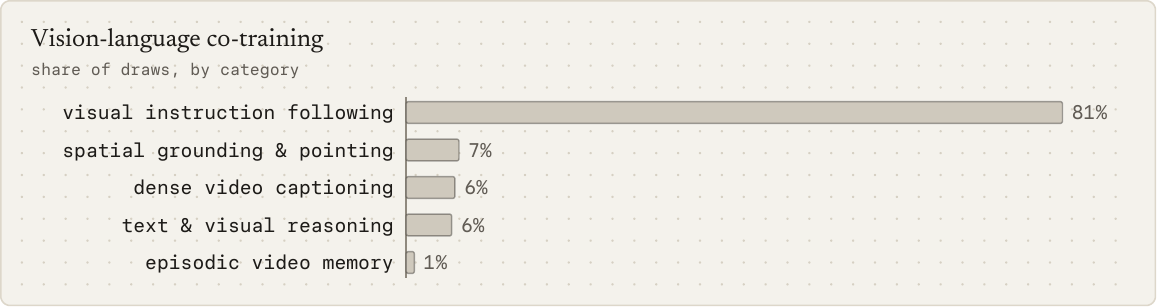}
    \caption{\textbf{Vision-language co-training categories}, by share of draws.}
    \label{fig:cotraining}
\end{figure}

Co-training documents are drawn from open multimodal corpora grouped into five capability categories, with fixed category draw weights (\Cref{fig:cotraining}):
\begin{itemize}[leftmargin=*,itemsep=1pt]
    \item \emph{Visual instruction following}: general image--text instruction data covering documents, charts, diagrams, OCR, math and general visual question answering, deduplicated across sources.
    \item \emph{Spatial grounding and pointing}: object localization, bounding-box and keypoint grounding, referring expressions and spatial relations.
    \item \emph{Dense video captioning}: dense temporal captions of 30-second video clips.
    \item \emph{Text and visual reasoning}: science, math, instruction and visual reasoning traces re-exported into \ourmodel's native thinking format.
    \item \emph{Episodic video memory}: temporal localization questions over long egocentric videos.
\end{itemize}
Video documents are sampled at an adaptive frame rate under a token budget (\Cref{app:arch:observations}); because a video document is much longer than an image or text document, the video categories take a larger share of co-training tokens than of draws.

%% file: body/appendix_preprocessing.tex

\section{Data Preprocessing}
\label{app:preprocessing}

This chapter gives details of the preprocessing steps of \Cref{sec:data-filtering}.

\subsection{Relative End-Effector Configuration}
\label{app:data:ee}

To maximize cross-embodiment transferability, \ourmodel uses relative end-effector poses as the action representation and absolute end-effector poses as the proprioception. We derive both from the joint control data with forward kinematics.

Starting from joint control data, we first convert the joint PD targets and the measured joint positions into absolute end-effector poses with forward kinematics. We then subtract the measured absolute end-effector pose at the start of each action chunk from the PD-target poses to derive the relative actions of the chunk. We also normalize the gripper width to $[0,1]$. To match the five-step look-ahead of the model (\Cref{eq:anchor}), the label of the observation at frame $t$ is the chunk for frames $[t{+}5,\,t{+}10)$, which the robot executes once the previous chunk ends. To verify the conversion, we run an inverse-kinematics replay of every episode and discard any episode whose replay error exceeds a threshold.

\subsection{Idle and Outlier Frames}
\label{app:data:cleaning}

We detect idle frames with a rule-based filter: a frame is idle when both arms at the same time produce very small actions in gripper width, translation and rotation. We mask idle runs of at least 20 frames, but keep shorter pauses inside a motion; idle periods before the start and after the end of an episode come from human annotations. We also mask outlier frames with implausible motion, such as tracking glitches and sudden jerks. Masked frames stay in the episode as context, but their action turns carry no loss (\Cref{sec:train:objective}).

%% file: body/appendix_reasoning_tasks.tex

\section{Reasoning and Manipulation Tasks}
\label{app:reasoning-tasks}

We implement 75 tabletop tasks in the bimanual YAM environment of ABC \citep{abc2026}: 60 tasks in six reasoning families, nine puzzles, four board games, and two manipulation controls (\Cref{tab:reasoning-catalog}). The robot expresses its solution by selecting and arranging physical objects.

\begin{figure}[htbp]
    \centering
    \includegraphics[width=\textwidth]{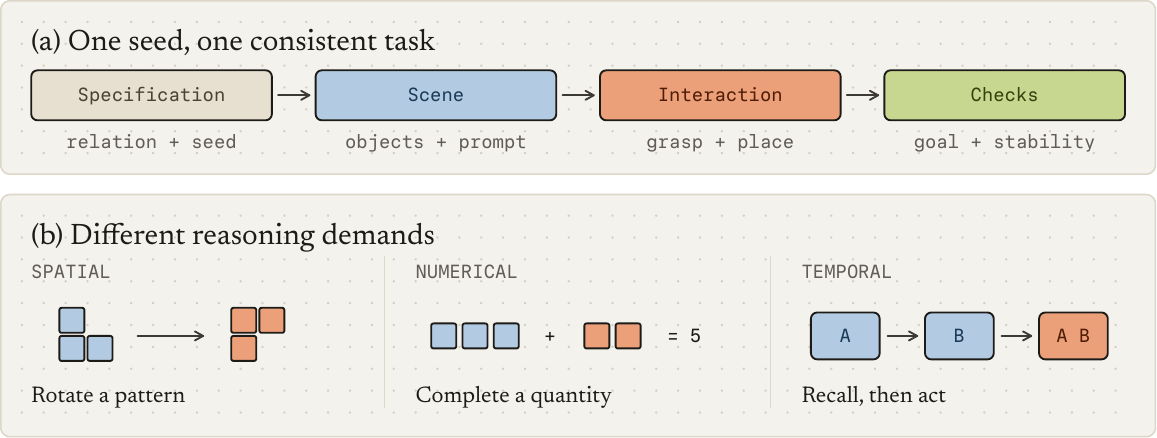}
    \caption{\textbf{Task construction.} A sampled specification determines the scene, instruction, and success conditions. The examples illustrate pattern rotation, counting, and sequence recall.}
    \label{fig:reasoning-construction}
\end{figure}

\subsection{Scene Generation}
\label{app:reasoning-construction}

Each task combines a procedural MuJoCo scene, an instruction, and a success predicate (\Cref{fig:reasoning-construction}). The scene defines the objects, collision geometry, and marked target regions. Seeded variants change object poses, colors, dimensions, counts, or goal relations. The sampled instance determines both the problem presented to the robot and the target used for evaluation. For example, a rotation instance specifies the clue pattern and rotation angle, while a sorting instance specifies the object attributes and their destination regions.

The six core families cover spatial transformations, classification and ordering, arithmetic, measurement and allocation, composition and sequences, and relational construction. Tasks vary which objects are needed and how they must be arranged: some require selecting a subset from distractors, others require using the full inventory or preserving an existing structure.

The nine puzzles adapt task concepts from RoboDojo \citep{robodojoTasks} using our MuJoCo scenes and manipulation interface. Equation completion presents a missing operand or operator and eight candidate tiles. Sequence recall presents five color cues in turn, then asks the robot to place matching blocks in the observed order. Hidden-color recall asks it to cover three colored blocks with lids and uncover them in a specified color order. The board games add alternating turns.

\subsection{Task Completion and Collection}
\label{app:reasoning-validation}

Success predicates check the requested object identities, counts, and spatial relations together with physical placement. A tower must be supported and released; a count must be exact; a sorting region must contain the assigned objects. Placement tolerances and stability conditions are specified per task.

Sequential tasks also track completed stages or placement events. Changing the sorting rule requires completing the first arrangement before the second. Reusing a set of pieces requires building one shape before rearranging it into another. Sequence recall is scored by the order of released placements.

To collect demonstrations, a coding agent selects an object and its destination. A controller uses simulator state to solve inverse kinematics and check a pick-and-place route, then executes the motion through physical gripper contact. It checks grasp retention, release, and placement during execution.

\clearpage
\input{tables/reasoning_task_catalog}

%% file: tables/reasoning_task_catalog.tex
\begingroup
\small
\setlength{\tabcolsep}{5pt}
\renewcommand{\arraystretch}{1.12}
\begin{longtable}{@{}p{0.25\textwidth}p{\dimexpr0.75\textwidth-10pt\relax}@{}}
\caption{\textbf{Task catalog.} All 75 implemented tasks, grouped by task family.}\label{tab:reasoning-catalog}\\
\toprule
Task & Goal \\
\midrule
\endfirsthead
\multicolumn{2}{@{}l}{\textit{Task catalog (continued)}}\\
\toprule
Task & Goal \\
\midrule
\endhead
\midrule
\multicolumn{2}{r@{}}{\textit{Continued on next page}}\\
\endfoot
\bottomrule
\endlastfoot
\addlinespace[4pt]
\multicolumn{2}{@{}l}{\textbf{A. Geometry and spatial transformations (10)}}\\*
Equal towers & Use the specified blocks to build two stable towers of equal height. \\
Clear passage & Build a supported opening with the requested width and height. \\
Three steps & Construct three columns with increasing heights and specified color roles. \\
Cantilever & Support a beam with the requested overhang and release it. \\
Height map & Build the requested stack height at each marked cell, including empty cells. \\
Rectangle & Tile the target outline with all pieces, without gaps or overlaps. \\
Mirror image & Reflect the color-matched pattern across the indicated axis. \\
Rotate a pattern & Rotate the color-matched pattern around its indicated center. \\
Copy with offset & Translate the pattern by the specified displacement. \\
Half turn & Place the color-matched point reflection through the indicated center. \\
\addlinespace[4pt]
\multicolumn{2}{@{}l}{\textbf{B. Classification and ordering (10)}}\\*
Sort by shape & Place each shape class in its assigned region. \\
Change the rule & Complete the first sorting rule, then rearrange under the second. \\
Four sets & Classify objects using combined color and shape predicates. \\
Select by exclusion & Move only qualifying objects; leave excluded objects in the supply. \\
Correct a sort & Repair the initial misclassification of objects among regions. \\
Order by height & Rank eligible prisms by height, leaving distractors outside the row. \\
Insert in a row & Insert the missing bar and shift neighbors to restore length order. \\
Position clues & Arrange objects to satisfy the stated adjacency and ordering clues. \\
Spacing clues & Satisfy endpoint clues and exact numbers of objects between items. \\
Color, then length & Group objects by color and order lengths within each group. \\
\addlinespace[4pt]
\multicolumn{2}{@{}l}{\textbf{C. Counting and arithmetic (10)}}\\*
Requested quantity & Place exactly the requested number of objects in the target. \\
Complete a ten-frame & Fill the missing cells, preserving prefilled cells and excluding spares. \\
Make pairs & Form the maximum number of pairs and separate any leftover object. \\
Difference in counts & Match objects across colors and identify the surplus. \\
Multicolor order & Fulfill the exact requested count of each color. \\
Equal groups & Partition the objects into the requested equal-sized groups. \\
Balance totals & Balance the two totals using the values assigned to colors. \\
Multiplication array & Arrange objects in the specified number of rows and columns. \\
Division with remainder & Form equal groups and place leftover objects in the remainder region. \\
Target length & Select bars whose end-to-end lengths match the target. \\
\addlinespace[4pt]
\multicolumn{2}{@{}l}{\textbf{D. Measurement and constrained allocation (10)}}\\*
Work backward & Infer the starting quantity by reversing the stated operations. \\
Measure a line & Cover the indicated length with aligned unit bars. \\
Same area & Build one layout and rearrange its pieces into the second equal-area layout. \\
Change the unit & Represent the length with long units, then add the required short-unit representation. \\
Compare lengths & Align both bars, then move the requested longer or shorter bar while keeping the other aligned. \\
Make a value & Select denominations that sum to the exact target value. \\
Fewest blocks & Reach the exact target value with the minimum number of blocks. \\
Shop on a budget & Select the required categories while staying within the budget. \\
Allocate teams & Deliver the specified per-color quantities to each team. \\
Knapsack & Maximize total value subject to the weight limit. \\
\addlinespace[4pt]
\multicolumn{2}{@{}l}{\textbf{E. Composition and sequences (10)}}\\*
Layer by layer & Build the target layers with the specified colors and heights. \\
Share pieces & Partition the available pieces to cover both outlines. \\
Fill a gap & Choose the fitting candidate and keep distractors outside the target. \\
Reuse the pieces & Complete one outline, then rearrange the same pieces into another. \\
Repair symmetry & Restore symmetry by moving exactly one cube. \\
Alternating sequence & Extend the demonstrated alternating pattern. \\
Growing sequence & Extend the sequence according to its changing counts. \\
Color and height & Continue independent cycles of color and stack height. \\
Fix a sequence & Replace the erroneous item while preserving the correct items. \\
Interleaved sequences & Continue the separate patterns at odd and even positions. \\
\addlinespace[4pt]
\multicolumn{2}{@{}l}{\textbf{F. Relational construction (10)}}\\*
Castle path & Support two beams on fixed towers and bridge their joint with a plate. \\
Limited-piece bridge & Build the supported span from the required pieces, excluding distractors. \\
Replan supports & Assign spanning pieces to the unequal gaps between fixed supports. \\
Support order & Place and release the supports before constructing the bridge. \\
Mirrored layouts & Construct the color-matched reflection between two grids. \\
Two towers & Build separate towers with the requested color order. \\
Build from description & Arrange the structure to satisfy the stated spatial relations. \\
Identify a match & Select the unique object satisfying the clues; leave others undisturbed. \\
Relative placement & Place objects at the requested offsets from reference objects. \\
Conditional construction & Use the visible condition to choose the requested construction branch. \\
\addlinespace[4pt]
\multicolumn{2}{@{}l}{\textbf{Manipulation controls (2)}}\\*
Move one cube & Move only the requested colored cube to its target. \\
Stack mixed shapes & Build a stable tower with all pieces and the roof uppermost. \\
\addlinespace[4pt]
\multicolumn{2}{@{}l}{\textbf{Visual and language puzzles (9)}}\\*
Complete an equation & Place the missing operand or operator from eight candidate tiles. \\
Maximize a number & Arrange four digit tiles to form the largest number. \\
Count and confirm & Fill zone A and confirm, then fill zone B and confirm in order. \\
Recall hidden colors & Cover three colors in pad order, then reveal them in the requested color order. \\
Remember a sequence & Observe transient color cues and place objects in that temporal order. \\
Match a set & Match three tiles to the query symbol; keep distractors in supply. \\
Named slots & Place each named color in its assigned slot; placement order is unrestricted. \\
Category sorting & Sort six pictured objects into fruit, tools, and tableware regions. \\
Ordered transfers & Execute the named color-to-pad transfers in the requested order. \\
\addlinespace[4pt]
\multicolumn{2}{@{}l}{\textbf{Board games (4)}}\\*
Flat tic-tac-toe & Physically play X on a flat board against the environment-controlled O player. \\
Wooden tic-tac-toe & Play X by seating blocks in the recessed cells of a wooden tray. \\
Four in a row & Place discs in a vertical board to connect four against the opponent. \\
Connect three & Build a three-piece line against the opponent on the smaller game board. \\
\end{longtable}
\endgroup

%% file: body/appendix_hparams.tex

\section{Training Hyperparameters}
\label{app:hparams}

This appendix lists the full training hyperparameters for \ourmodel across all training stages: whole-episode mid-training (\Cref{app:hparams:midtrain}), on-policy Dr.~GRPO reinforcement learning (\Cref{app:hparams:rl}), and the separately trained auxiliary models---the frozen FSQ action codec and the DFlash2 speculative text drafter (\Cref{app:hparams:aux}). Model architecture dimensions are listed separately in \Cref{tab:model_configs}.

\subsection{Mid-training Hyperparameters}
\label{app:hparams:midtrain}

Mid-training adapts \figbackbonename{} over complete robot episodes packed together with public vision-language co-training data into 1.5M-token sequences (\Cref{sec:train:midtrain}). \Cref{tab:hparams-midtrain} lists the optimization, objective, packing, and distributed-training hyperparameters of the final mid-training recipe, and \Cref{tab:hparams-midtrain-aug} details the data augmentations, multimodal token budgets, and source-weighting policy.

\begin{table}[H]
    \centering
    \footnotesize
    \begin{tabular}{@{}p{0.27\textwidth}>{\raggedright\arraybackslash}p{\dimexpr0.73\textwidth-2\tabcolsep\relax}@{}}
        \toprule
        \multicolumn{2}{@{}l}{\colhead{Optimization and objective}} \\
        \midrule
        Initialization                      & \figbackbonename{} weights; 4,098 added vocab rows (4,096 action + 2 control) drawn from $\mathcal{N}(0, 0.02^2)$ \\
        Trained parameters                  & All backbone, vision encoder, and MTP parameters; frozen FSQ action codec \\
        Primary loss                        & Next-token cross-entropy on assistant tokens (reasoning, response, actions, end-of-turn); uniform per-token weight across the global batch (no per-document or per-category reweighting) \\
        Auxiliary objective                 & Retained single-depth Multi-Token Prediction (MTP) head, auxiliary cross-entropy weight $\lambda_{\text{MTP}} = 0.1$ \\
        Optimizer                           & Fused AdamW, $\beta_1 = 0.9$, $\beta_2 = 0.95$, $\epsilon = 10^{-8}$ \\
        Learning rate                       & $2 \times 10^{-5}$, constant after linear warmup \\
        Warmup                              & 1,000 optimizer steps (final phase; 2,000 steps in initial phase) \\
        Weight decay                        & $0.01$; excluded ($0.0$) on all 1-D parameters (biases, RMSNorm weights, GDN gate parameters $A_{\log}$ and $\Delta t_{\text{bias}}$) and token embeddings (untied output head is decayed) \\
        Gradient clipping                   & Global $L_2$ norm $1.0$ \\
        Precision                           & BF16 compute (incl.\ GDN inputs) with FP32 master weights and gradient reduction \\
        Checkpoint cadence                  & Every 2,000 optimizer steps (retaining latest 3 checkpoints) \\
        \midrule
        \multicolumn{2}{@{}l}{\colhead{Sequence packing and parallelism}} \\
        \midrule
        Cluster and throughput              & 256 H200 GPUs (32 nodes $\times$ 8 GPUs); 12--16\,s per optimizer step \\
        Parallelism                         & Context parallelism $\text{CP} = 64$ (NCCL tensor transport), intra-node HSDP/FSDP2 shard size $8$, $4$ data-parallel sequence replicas \\
        Activation checkpointing            & Full (every full-attention layer, every GDN layer, and every vision block) \\
        Compilation                         & \texttt{torch.compile} with FSDP2 (\texttt{compile\_fsdp}) \\
        Global batch size                   & 4 packed sequences/step (1 micro-batch per DP replica, no gradient accumulation), up to $5{,}996{,}544 \approx 6.0\text{M}$ tokens/step \\
        Packed sequence budget              & $1{,}499{,}136$ tokens ($\approx 1.5\text{M}$); padded to CP-aligned length buckets $\{745{,}472,\ 1{,}122{,}304,\ 1{,}499{,}136\}$ (50\%, 75\%, 100\%) \\
        Two-tier packing                    & Tier~1 (robot episodes \& robot QA): up to $1{,}430{,}000$ tokens (95.4\% of sequence), best-fit across $2$ open rows, exact admission cap $1{,}430{,}000$ tokens (no truncation); Tier~2 (VLM co-training) fills remainder ($\approx 99.8\%$ token utilization) \\
        Attention mask                      & Training-time eviction mask matching deployment KV eviction (full-attention layers only; GDN layers unmasked; FlashAttention-2 varlen) \\
        \bottomrule
    \end{tabular}
    \caption{\textbf{Mid-training optimization, packing, and parallelism hyperparameters.} Values correspond to the final whole-episode mid-training recipe from which RL post-training is initialized.}
    \label{tab:hparams-midtrain}
\end{table}

\begin{table}[H]
    \centering
    \footnotesize
    \begin{tabular}{@{}p{0.27\textwidth}>{\raggedright\arraybackslash}p{\dimexpr0.73\textwidth-2\tabcolsep\relax}@{}}
        \toprule
        \multicolumn{2}{@{}l}{\colhead{Control cadence and action/state masking}} \\
        \midrule
        Control cadence                     & Observation stride $5$ (30\,Hz $\to$ 6\,Hz), action horizon $H = 5$, delay offset $d = 5$ (predicts $[t{+}5, t{+}10)$ anchored to measured pose at $t$) \\
        Phase randomization                 & Random per-episode sub-sampling phase offset (disabled for Agentic DAgger to align with authored intervention boundaries) \\
        Action-history masking              & 10\% of acted steps per episode masked in contiguous spans of 2--6 acted steps with 5 \texttt{<|action\_mask|>} tokens (zero loss); disabled at inference \\
        Synthetic stalls                    & 1\% insertion probability on qualifying near-stationary runs ($\ge 6$ consecutive native frames with max translation $\le 20$\,mm, rotation $\le 5^\circ$, gripper range $\le 0.05$); inserts 1--6 acted stall steps with zero loss on inserted steps \\
        Idle / outlier masking              & Idle and outlier-jerk action spans kept in context with action loss masked \\
        \midrule
        \multicolumn{2}{@{}l}{\colhead{Multimodal augmentation and token budgets}} \\
        \midrule
        Camera presentation                 & Episode-level random camera order and uniform name re-sampling over canonical + 24 alias sets; 2\% per-step single-camera dropout \\
        Camera geometry                     & Per-source safe-zone random crop ($p = 0.8$ base, $p = 0.2$ wrists; $0.5$ right wrist for barcode scanning) and random linear downsizing $\ge 0.9\times$ ($p = 0.2$ base, $p = 0.1$ wrists); disabled on sources without safe-zone masks \\
        Photometric jitter                  & Brightness $\pm 0.15$, contrast $\pm 0.20$, saturation $\pm 0.20$; no image rotation \\
        Proprioceptive state                & 20-D absolute EEF, per-source $q_{01}/q_{99}$ envelope normalization, 256 uniform bins, zero-padded 3-digit text ($\approx 83$ tokens/step); 50\% episode dropout; Gaussian noise ($\sigma_{\text{pos}} = 5$\,mm, $\sigma_{\text{rot}} = 1.0^\circ$, $\sigma_{\text{grip}} = 0.025$) on retained episodes \\
        Vision processor bounds             & $16 \times 16$ patches, $2 \times 2$ spatial merge (32\,px/token); $65{,}536$ min pixels, $2{,}097{,}152$ max pixels \\
        Per-camera token caps               & Base / wrist ceilings by source: primary real teleoperation (459 / 96), in-house teleoperation (300 / 108), real dexterity (300 / 128), newer real \& ABC real (300 / 300), ABC sim \& DAgger (266 / 266), high-detail simulated tasks \& shell game (1,200 / 300), synthetic opening plans (540 / 80), wooden-tray tic-tac-toe (266 / 80) \\
        Video decoding budgets              & Robot-video QA \& ICL demos: 131,072 tokens/clip at adaptive 0.5--10.0\,fps (fixed 10\,fps for shell game); public VLM videos: 16,384 tokens/clip at adaptive 0.5--10.0\,fps \\
        \midrule
        \multicolumn{2}{@{}l}{\colhead{Data mixture weighting}} \\
        \midrule
        Tier~1 (robot, 29 feeds)            & Document-count proportional draws scaled by per-source multipliers: $0.5\times$ (in-house instruction-following corpora), $0.7\times$ (primary teleoperation corpus, robot-video QA), $1.0\times$ (ABC sim, dexterity, OCR/auxiliary teleop feeds), $3.0\times$ (newer real teleop, ABC real, additional sim tasks, synthetic opening plans, Agentic DAgger, scripted games) \\
        Tier~2 (VLM co-training)            & Fixed category draw shares: visual instruction following 80.9\% (deduplicated across open multimodal instruction corpora), spatial grounding and pointing 6.5\%, dense video captioning 6.0\%, text and visual reasoning (native thinking format) 5.6\%, episodic video memory 1.0\% \\
        \bottomrule
    \end{tabular}
    \caption{\textbf{Mid-training augmentation, multimodal tokenization, and mixture-weighting hyperparameters.}}
    \label{tab:hparams-midtrain-aug}
\end{table}

\subsection{RL Post-training Hyperparameters}
\label{app:hparams:rl}

RL post-training optimizes the mid-trained checkpoint on-policy across 104 simulation tasks (29 ABC tasks and 75 tabletop reasoning tasks) using Dr.~GRPO \citep{drgrpo} via Miles \citep{miles} and SGLang (\Cref{sec:train:posttrain}). \Cref{tab:hparams-rl} summarizes all RL optimization, rollout, acceptance-gate, and evaluation decoding hyperparameters.

\begin{table}[H]
    \centering
    \footnotesize
    \begin{tabular}{@{}p{0.27\textwidth}>{\raggedright\arraybackslash}p{\dimexpr0.73\textwidth-2\tabcolsep\relax}@{}}
        \toprule
        \multicolumn{2}{@{}l}{\colhead{Algorithm and objective}} \\
        \midrule
        Algorithm                           & Dr.~GRPO (mean-centered group advantages without standard-deviation normalization) \\
        Tasks and updates                   & 104 simulation tasks (29 ABC + 75 tabletop reasoning); 200 Dr.~GRPO updates \\
        Group size                          & 16 sibling episodes per scene group sharing initial scene and policy version \\
        Reward                              & Terminal task verifier score normalized to $[0, 1]$ (partial credit); zero reward on text or formatting \\
        Episode loss normalizer             & Fixed constant denominator $4{,}096$ per episode (applied over all sampled policy tokens: routing, reasoning/response text, action codes, and \texttt{<|robot\_task\_done|>}; zero weight on forced protocol and observation tokens) \\
        Importance ratio \& clip            & SGLang behavior log-probabilities; symmetric PPO clipping $\epsilon = 0.2$ (ratio clipped to $[0.8, 1.2]$) \\
        Reference KL \& entropy             & KL penalty coefficient $0.0$ (no reference model); entropy coefficient $0.0$; length penalty $0.0$ \\
        Update-KL acceptance gate           & Hard exclusive ceiling $\widehat{\mathrm{KL}} < 0.01$ between pre- and post-update learner policies (evaluated on behavior-visited histories before saving or publishing) \\
        Max policy lag                      & 1 update; disk-delta weight publication after every accepted update \\
        \midrule
        \multicolumn{2}{@{}l}{\colhead{Optimization, precision, and infrastructure}} \\
        \midrule
        Trained parameters                  & Language backbone and output head; vision encoder and projector frozen \\
        Optimizer                           & Adam, $\beta_1 = 0.9$, $\beta_2 = 0.999$, weight decay $0.0$, dropout $0.0$ \\
        Learning rate                       & $2 \times 10^{-6}$, constant schedule \\
        Precision \& offloading             & BF16 compute with FP32 GDN recurrent state, FP32 attention softmax, and FP32 gradient accumulation/all-reduce; CPU offload for Adam states, FP32 master weights, and activation-checkpoint inputs \\
        Parallelism \& batching             & Headwise GDN context parallelism; full uniform activation recomputation (1 layer granularity); micro-batch size 1 complete episode; 8 simulator processes per inference engine \\
        Cluster and throughput              & 240 H200 GPUs (160 learner, 80 inference; two concurrent 120-GPU jobs of 80 learner + 40 inference GPUs); 15--20\,min per update \\
        Rollout horizons                    & 128\,s (768 chunks at 6\,Hz) for standard tasks; up to 384\,s (2,304 chunks) for the four longest-horizon tasks \\
        Evaluation decoding                 & 131,072-token resident context with KV eviction; text temperature $0.0$ (top-$k = 10$); adaptive action temperature $0.05$ (top-$k = 25$) \\
        \bottomrule
    \end{tabular}
    \caption{\textbf{RL post-training (Dr.~GRPO) and evaluation decoding hyperparameters.}}
    \label{tab:hparams-rl}
\end{table}

\subsection{Action Codec and Speculative Drafter Hyperparameters}
\label{app:hparams:aux}

Two lightweight models are trained outside the main policy loop: the frozen FSQ action codec (\Cref{app:arch:codec}) used throughout mid-training, RL, and deployment, and the DFlash2 speculative text drafter (\Cref{sec:infra:inference}) used to accelerate reasoning turns at inference. Their hyperparameters are summarized in \Cref{tab:hparams-aux}.

\begin{table}[H]
    \centering
    \footnotesize
    \begin{tabular}{@{}p{0.27\textwidth}>{\raggedright\arraybackslash}p{\dimexpr0.73\textwidth-2\tabcolsep\relax}@{}}
        \toprule
        \multicolumn{2}{@{}l}{\colhead{FSQ action codec (frozen during policy training)}} \\
        \midrule
        Architecture                        & 4-layer pre-norm Transformer encoder + 4-layer decoder, width 512, 8 heads (\figcodecsize{} parameters each) \\
        Quantizer                           & Finite Scalar Quantization (FSQ), 1 group, 4 scalars $\times$ 8 levels $(8,8,8,8) \to 4{,}096$ codes; $K = 5$ latent tokens per $H = 5$ action chunk (60 bits/chunk); token dropout $0.0$ \\
        Normalization \& companding         & 20-D world-frame relative EEF (Rot6D + absolute grippers); zero-preserving quantile scaling clipped at $c = \pm 4$; $\mu$-law companding $\mu = 30$ on motion channels only (grippers uncompanded in $[0, 1]$) \\
        Output bounds                       & $c \tanh(\cdot / c)$ for motion channels; sigmoid for grippers \\
        Training data \& delay              & 40M real bimanual teleoperation chunks; delay randomized $d \sim \mathcal{U}\{0, \dots, 5\}$ (deployed at $d = 5$) \\
        Objective \& schedule               & L1 reconstruction loss in normalized, companded space; global batch size $8{,}192$; 250k steps \\
        \midrule
        \multicolumn{2}{@{}l}{\colhead{DFlash2 speculative text drafter (text turns at inference)}} \\
        \midrule
        Architecture                        & DFlash2 block drafter (block size 16: 15 drafted tokens per verify step), 2-tap dynamic block convolutions (group size 16), low-rank path selector (rank 256, top-$k = 16$), 4,096-row sliding context over target kept stream \\
        Draft vocabulary                    & 16,384 token IDs (covers 99.997\% of held-out generated tokens); target verification remains lossless over the full vocabulary \\
        Initialization                      & Warm-started from real+sim DFlash stage (46k steps) with identity-initialized DFlash2 convolution and selector modules \\
        Objective                           & Soft-target distillation against target top-10 log-probabilities ($T = 1.0$) + selector CE weight $1.0$; exponential slot weight $\exp(-(k-1)/\gamma)$ with $\gamma = 7.0$ \\
        Optimizer \& schedule               & AdamW, $\text{lr} = 5 \times 10^{-5}$ with cosine decay to $0$ after 200-step warmup, $\beta = (0.9, 0.95)$, weight decay $0.0$, gradient clip $1.0$; BF16 compute with FP32 master weights \\
        Batching \& scale                   & 6 DDP ranks, 1,024 anchor blocks/rank/step (per-kind weights 1:4:2 for reasoning / opening / operator turns), 60k steps (selected checkpoint at step 59k) \\
        \bottomrule
    \end{tabular}
    \caption{\textbf{Training hyperparameters for auxiliary models:} the frozen FSQ action codec and the DFlash2 speculative text drafter.}
    \label{tab:hparams-aux}
\end{table}

\clearpage

%% file: body/appendix_eval.tex

\section{Evaluation Details}
\label{app:eval}

This appendix provides the full ABC simulation task inventory, evaluation and deployment settings for post-RL \ourmodel, the complete Tier~2 frontier-agent reference harness specification, efficiency and time-comparison diagnostics, and per-task results with Wilson 95\% confidence intervals and native task-progress scores.

\subsection{ABC Simulation Tasks and Protocols}
\label{app:eval:protocol}

\begin{table}[htbp]
    \centering
    \small
    \begin{tabular}{@{}p{0.26\textwidth}p{\dimexpr0.74\textwidth-2\tabcolsep\relax}@{}}
        \toprule
        \colhead{Category} & \colhead{Tasks} \\
        \midrule
        Dexterity and dynamics (10) & Put bottles in bin, throw bottles in bin, turn mug upright, load plates into dish rack, sweep paper scraps, hang mug on rack, in-hand transfer, conveyor pick, ball-tray balancing, pouring \\
        Grounding and spatial relations (2) & Grab a specific object from clutter, put one object relative to another \\
        Symbolic and long-horizon (11) & Spell words (CAT, DOG, FISH, XDOF, ABC, YAM, AGI, BAIR), sort nuts and bolts, sort LEGO blocks, set up chess pieces \\
        Counting and memory (6) & Put the prompted number of objects into an opaque box (prompted, one, two, three, four), multi-drawer search \\
        \bottomrule
    \end{tabular}
    \caption{\textbf{ABC simulation tasks, by category.} All 29 tasks run in the bimanual YAM environment of ABC \citep{abc2026} across 20 fixed evaluation seeds (seeds 0--19).}
    \label{tab:eval-tasks}
\end{table}

\colorbold{\ourmodel evaluation and deployment protocol.}
All reported post-RL \ourmodel numbers come from a single generalist checkpoint (after 200 Dr.~GRPO updates) evaluated across all 29 ABC tasks and 20 fixed seeds (580/580 trials, zero infrastructure failures) with RGB-only observations (no depth), a 131k-token resident context, text temperature $0.0$ (top-$k$ 10), and adaptive action temperature $0.05$ (top-$k$ 25). We evaluate this checkpoint in both \textbf{BF16} (72.6\% binary success, 421/580; 74.1\% ever-success) and \textbf{SGLang native FP8 (\texttt{w8a8})} (69.0\% binary success, 400/580; 72.9\% ever-success), using the FP8 run to profile completion time, input tokens, native task progress, and matched behavioral traces (\Cref{sec:train:posttrain}). The rollout horizon is 768 action chunks (128\,s simulated time at \figctrlhz{}) for 25 tasks and 2,304 chunks (384\,s) for the four longest-horizon tasks (sorting nuts and bolts, sorting LEGO blocks, chess setup, and multi-drawer search). Binary task success requires the task's verifier condition to be both achieved and held through episode end (\texttt{ever\_success} and \texttt{final\_success}). For throughput across large-scale 580-trial simulation sweeps, SGLang evaluation steps parallel simulator workers synchronously with batched inference; under single-robot deployment with SGLang or TensorRT and DFlash2 (\Cref{sec:infrastructure}), \ourmodel meets the \figdeadline{} per-step control budget and runs live at 30\,Hz without pausing physics, so deployed wall-clock duration equals simulated episode time. To compare against Tier~2 without skew from early give-ups or timeouts, \Cref{tab:eval-main,fig:eval-time-comparison} report mean completion time on \emph{successful episodes only} (25.7\,s = 0.43\,min mean, 19.6\,s median for \ourmodel FP8); \Cref{tab:eval-efficiency,tab:eval-per-task-progress} additionally report all-episode durations under matched \texttt{env\_success} early termination (1.31\,min mean, 0.42\,min median; 2.66\,min without early stopping). Input token totals (0.24M/episode under early stop) correspond to \ourmodel's deployed camera resolution ($600\times450$ top camera and $320\times240$ wrists, $\approx 509$ tokens/step); at the $3\times 600{\times}450$ batch-evaluation resolution ($\approx 881$ tokens/step), the corresponding total is 0.41M/episode.

\colorbold{Tier~2 agentic reference harness.}
Each Tier~2 frontier reference system (GPT-6.2 Astra, GPT-6.2 Sol, GPT-6.1 Terra, Claude Fable~5.2, Claude Opus~5.5, Claude Sonnet~5.5, and Gemini~3.8 Flash) is evaluated at medium reasoning effort through an OpenAI-compatible chat endpoint (Amazon Bedrock Converse, maximum output 128k tokens; Gemini~3.8 Flash through OpenRouter Chat Completions, maximum output 65{,}536 tokens). Every model turn emits exactly one tool call: \texttt{move\_to} (Cartesian target position, orientation in the arm's base frame, and gripper opening for either arm), \texttt{done}, or \texttt{give\_up}. Each \texttt{move\_to} command is interpolated over at most 10\,s and tracked by the simulator's inverse-kinematics controller at a 34\,ms control period.

Before every tool call, the agent receives the task instruction, joint positions, end-effector poses, actuator forces, remaining step/call budget, and $224\times168$ RGB images from all three cameras, \emph{each paired with a rendered metric depth map}. Images from the two most recent observations remain in context. The system prompt documents the robot kinematics, camera geometry, and workspace bounds measured on the simulated rig, along with operating conventions. No model receives privileged object poses or internal simulator state, and no memory carries across trials. The simulator pauses while waiting for each model response.

An episode terminates when the simulator's native evaluator reports success (\texttt{env\_success}) or failure (\texttt{env\_failed}), when the model invokes \texttt{done} or \texttt{give\_up}, after 160 model calls, after 3{,}600 control steps (122.4\,s of simulated time, applied uniformly across all 29 tasks), or after three consecutive replies containing no tool call (\texttt{no\_tool\_call}). Trials lost to infrastructure errors (2--12 of 580 planned trials per model; \Cref{tab:eval-efficiency}) are excluded from valid-trial metrics.

\colorbold{Methodological notes.}
\begin{itemize}[leftmargin=*,itemsep=2pt,topsep=3pt]
    \item \emph{Macro versus micro averaging.} \Cref{tab:eval-main} reports unweighted macro averages across the tasks in each category and across all 29 tasks. Because 2--12 trials per model are excluded for infrastructure errors in Tier~2, macro and micro (\texttt{success / valid}) averages differ by at most 0.3 percentage points; for \ourmodel (580/580 trials, zero errors), macro and micro averages are identical (72.6\% BF16; 69.0\% FP8). Both are reported in \Cref{tab:eval-efficiency}.
    \item \emph{Long-horizon time cap.} Tier~2 caps all 29 tasks at 3{,}600 control steps (122.4\,s simulated time), whereas \ourmodel allows 384\,s on the four longest-horizon tasks (sorting nuts/bolts, sorting LEGO blocks, chess setup, and multi-drawer search). Even within 122.4\,s of simulated time, GPT-6.2 Astra already consumes 34--53 minutes of wall-clock time on the sorting and chess tasks while achieving 0\% success (0.00--0.30 native score), and \ourmodel reaches first success in 108--151\,s on the solved trials.
    \item \emph{Initial-state score on spelling tasks.} ABC's native task-progress verifier initializes at $0.600$ on the five 3-letter spelling tasks and $0.571$ on the three 4-letter spelling tasks before the robot moves. Consequently, a model that immediately calls \texttt{give\_up} on turn 1--2 (e.g., Claude Sonnet~5.5, which exits spelling episodes in 8--19\,s with 1--2 calls) still records $0.57$--$0.62$ native progress while completing 0\% of words. The main text therefore reports binary task success as the primary metric, and retains native task-progress scores in \Cref{tab:eval-per-task-progress} for completeness.
    \item \emph{Token accounting and evaluation date.} Tier~2 runs were executed at medium reasoning effort on December 10--11, 2026 via Amazon Bedrock Converse, and on December 14, 2026 via OpenRouter for Gemini~3.8 Flash; post-RL \ourmodel was evaluated on December 14--15, 2026. Recorded prompt tokens in \Cref{tab:eval-efficiency} sum cumulative multi-turn input context across every call in an episode (including repeated conversation history and provider cache accounting) and therefore do not represent uncached billing totals. Because Bedrock reported no dollar cost, and because self-hosted GPU hardware cost for \ourmodel is not directly comparable to hosted API pricing for partner systems, we report wall-clock time and token counts rather than dollar cost in \Cref{tab:eval-main} and \Cref{tab:eval-efficiency}.
\end{itemize}

\subsection{Time Efficiency and Failure-Mode Diagnostics}
\label{app:eval:efficiency}

\begin{figure}[htbp]
    \centering
    \includegraphics[width=\textwidth]{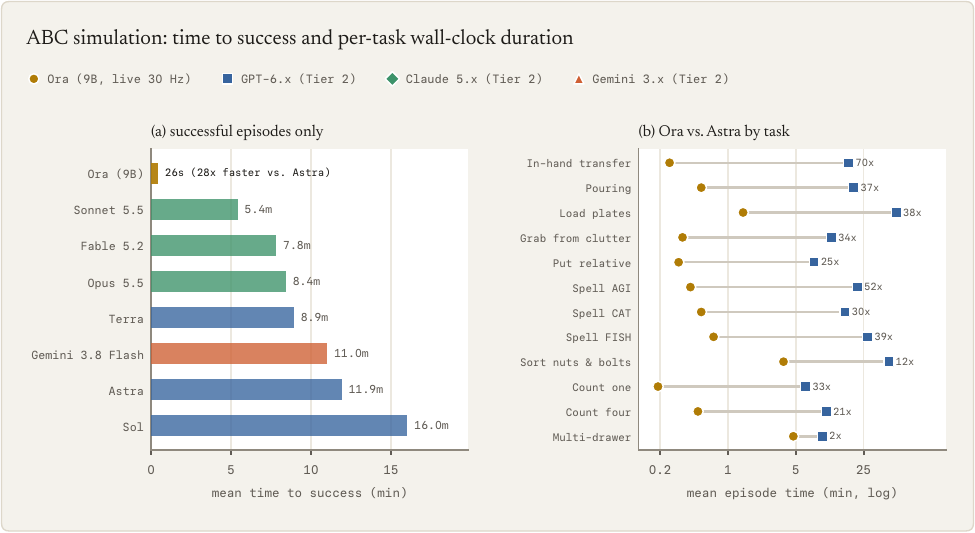}
    \caption{%
        \textbf{ABC simulation (Dec.\ 2026): time to success and per-task wall-clock duration.}
        (a)~Mean wall-clock duration on successful episodes only: post-RL \ourmodel (FP8, live 30\,Hz) completes solved trials in 25.7\,s on average (median 19.6\,s), 27.8$\times$ faster than GPT-6.2 Astra (11.9\,min) and 12.6--37.3$\times$ faster than all seven Tier~2 reference systems (5.4--16.0\,min).
        (b)~Mean episode wall-clock duration (log scale, matched \texttt{env\_success} early stop) across 12 representative ABC tasks spanning all four categories, with per-task speedup of \ourmodel over GPT-6.2 Astra annotated at right (33.2$\times$ median across all 29 tasks).
    }
    \label{fig:eval-time-comparison}
\end{figure}

\Cref{fig:eval-time-comparison,tab:eval-efficiency} summarize wall-clock latency, time to first success, call/turn counts, cumulative token consumption, and termination distributions across all seven Tier~2 frontier reference systems and post-RL \ourmodel. On successful episodes, \ourmodel (FP8) completes tasks in 25.7\,s on average (median 19.6\,s), versus 5.4--16.0\,min across the seven Tier~2 models (12.6--37.3$\times$ faster; 27.8$\times$ faster than GPT-6.2 Astra). Across all 29 tasks, \ourmodel achieves a 33.2$\times$ median per-task wall-clock speedup over Astra (mean 30.0$\times$). Beyond the eight unsolved tasks, Tier~2 termination traces expose distinct failure signatures: GPT-6.2 Astra and Gemini~3.8 Flash prematurely invoke \texttt{done} on 38.5\% and 69.0\% of episodes (failing visual self-verification), Claude Opus~5.5 and Sonnet~5.5 terminate early via \texttt{give\_up} or premature \texttt{done} on 77.6\% and 88.9\% of episodes respectively, GPT-6.1 Terra exhausts the 3{,}600-step budget on 60.3\% of episodes, and Claude Fable~5.2 ends 54.2\% of its trials (312 of 576) by replying three consecutive times without a tool call.

\begin{table}[htbp]
    \centering
    \scriptsize
    \setlength{\tabcolsep}{2.2pt}
    \renewcommand{\colhead}[1]{{\color{omniMuted}\ttfamily\fontsize{6.5}{7.5}\selectfont #1}}
    \begin{tabular}{@{}lcccccccccc@{}}
        \toprule
        & & & & & & & \multicolumn{4}{c}{\colhead{Non-success (\%)}} \\
        \cmidrule(l){8-11}
        \colhead{System} & \colhead{Valid (err)} & \colhead{Succ.} & \colhead{Wall (m)} & \colhead{Succ.\ (m)} & \colhead{Calls} & \colhead{In / Out} & \colhead{done} & \colhead{give\_up} & \colhead{Cap} & \colhead{No tool} \\
        \midrule
        \textbf{\ourmodel (post-RL, BF16)} & \textbf{580 (0)} & \textbf{72.6 / 72.6} & -- & -- & -- & -- & -- & -- & -- & -- \\
        \ourmodel (post-RL, FP8) & 580 (0) & 69.0 / 69.0 & 1.31 / 0.42 & 0.43 & -- & 0.24M / 6.4k & -- & -- & -- & -- \\
        \midrule
        \multicolumn{11}{@{}l}{\textit{Reference: Tier~2 zero-shot tool-calling agents (RGB-D + IK, paused physics; separate protocol)}} \\
        GPT-6.2 Astra (T2) & 569 (11) & 28.3 / 28.1 & 20.3 / 16.2 & 11.9 & 59.4 & 4.28M / 11.6k & 38.5 & 18.8 & 7.6 & 0.0 \\
        Claude Fable 5.2 (T2) & 576 (4) & 17.7 / 17.5 & 12.4 / 10.1 & 7.8 & 46.2 & 3.26M / 26.3k & 9.9 & 12.3 & 0.2 & 54.2 \\
        Claude Opus 5.5 (T2) & 572 (8) & 15.7 / 15.4 & 16.8 / 17.7 & 8.4 & 73.0 & 6.87M / 39.5k & 39.5 & 38.1 & 0.0 & 0.0 \\
        GPT-6.2 Sol (T2) & 568 (12) & 13.5 / 13.4 & 54.9 / 51.5 & 16.0 & 101.7 & 10.57M / 40.7k & 25.7 & 37.3 & 17.1 & 0.0 \\
        GPT-6.1 Terra (T2) & 574 (6) & 12.8 / 12.5 & 13.6 / 13.0 & 8.9 & 79.9 & 7.33M / 23.6k & 16.2 & 4.0 & 60.3 & 0.0 \\
        Gemini 3.8 Flash (T2) & 578 (2) & 12.1 / 12.1 & 17.5 / 17.5 & 11.0 & 49.6 & 6.83M / 61.2k & 69.0 & 3.6 & 8.8 & 0.0 \\
        Claude Sonnet 5.5 (T2) & 575 (5) & 6.5 / 6.4 & 4.0 / 1.0 & 5.4 & 24.2 & 1.74M / 10.3k & 44.0 & 44.9 & 0.2 & 0.0 \\
        \bottomrule
    \end{tabular}
    \caption{\textbf{Efficiency and termination breakdown across all 29 ABC tasks (Dec.\ 2026).} \emph{Valid (err)}: valid trials out of 580 planned (infrastructure errors excluded). \emph{Succ.}: macro / micro binary success rate (\%). \emph{Wall (m)}: mean / median wall-clock duration per valid episode under matched \texttt{env\_success} early termination; \emph{Succ.\ (m)}: mean wall-clock duration on successful episodes only (min; 0.43\,min = 25.7\,s for \ourmodel FP8). \emph{Calls}: mean API calls per valid episode (Tier~2). \emph{In / Out}: mean cumulative input (M) and generated output (k) tokens per episode (\ourmodel FP8 input at deployed camera resolution; 0.41M at $3\times 600{\times}450$; output over full rollouts averaging 19.5 text turns and 952 action chunks). Right columns report Tier~2 non-success termination shares; the remainder ended in \texttt{env\_success} or \texttt{env\_failed} (4.5--7.0\%). Tier~2 agents act zero-shot under a separate protocol and are shown for reference.}
    \label{tab:eval-efficiency}
\end{table}

\subsection{Per-Task Results on ABC Simulation}
\label{app:eval:pertask}

\Cref{tab:eval-per-task} reports per-task binary success rates with Wilson 95\% confidence intervals across all 29 ABC tasks for the seven Tier~2 reference systems and post-RL \ourmodel (BF16), and \Cref{tab:eval-per-task-progress} reports mean native task-progress scores alongside mean wall-clock durations for every system (with \ourmodel profiled in FP8).

\begin{table}[htbp]
    \centering
    \scriptsize
    \setlength{\tabcolsep}{2.4pt}
    \renewcommand{\colhead}[1]{{\color{omniMuted}\ttfamily\fontsize{6.5}{7.5}\selectfont #1}}
    \begin{tabular}{@{}lcccccccc@{}}
        \toprule
        \colhead{Task} & \colhead{Astra} & \colhead{Fable 5.2} & \colhead{Opus 5.5} & \colhead{Sol} & \colhead{Terra} & \colhead{3.8 Flash} & \colhead{Sonnet 5.5} & \colhead{\ourmodel (BF16)} \\
        \midrule
        \multicolumn{9}{@{}l}{\textit{Dexterity and dynamics}} \\
        Put bottles in bin & 32 {\color{omniMuted}\tiny[15,54]} & 10 {\color{omniMuted}\tiny[3,30]} & 0 {\color{omniMuted}\tiny[0,17]} & 5 {\color{omniMuted}\tiny[1,24]} & 0 {\color{omniMuted}\tiny[0,16]} & 10 {\color{omniMuted}\tiny[3,30]} & 0 {\color{omniMuted}\tiny[0,17]} & 100 {\color{omniMuted}\tiny[84,100]} \\
        Throw bottles in bin & 22 {\color{omniMuted}\tiny[9,45]} & 0 {\color{omniMuted}\tiny[0,16]} & 0 {\color{omniMuted}\tiny[0,17]} & 10 {\color{omniMuted}\tiny[3,30]} & 5 {\color{omniMuted}\tiny[1,24]} & 0 {\color{omniMuted}\tiny[0,16]} & 0 {\color{omniMuted}\tiny[0,16]} & 95 {\color{omniMuted}\tiny[76,99]} \\
        Turn mug upright & 10 {\color{omniMuted}\tiny[3,31]} & 0 {\color{omniMuted}\tiny[0,16]} & 0 {\color{omniMuted}\tiny[0,16]} & 5 {\color{omniMuted}\tiny[1,24]} & 0 {\color{omniMuted}\tiny[0,16]} & 0 {\color{omniMuted}\tiny[0,16]} & 0 {\color{omniMuted}\tiny[0,16]} & 90 {\color{omniMuted}\tiny[70,97]} \\
        Load plates into dish rack & 6 {\color{omniMuted}\tiny[1,27]} & 0 {\color{omniMuted}\tiny[0,17]} & 0 {\color{omniMuted}\tiny[0,16]} & 0 {\color{omniMuted}\tiny[0,16]} & 0 {\color{omniMuted}\tiny[0,16]} & 0 {\color{omniMuted}\tiny[0,17]} & 0 {\color{omniMuted}\tiny[0,16]} & 55 {\color{omniMuted}\tiny[34,74]} \\
        Sweep paper scraps$^\dagger$ & 0 {\color{omniMuted}\tiny[0,16]} & 0 {\color{omniMuted}\tiny[0,16]} & 0 {\color{omniMuted}\tiny[0,16]} & 0 {\color{omniMuted}\tiny[0,16]} & 0 {\color{omniMuted}\tiny[0,16]} & 0 {\color{omniMuted}\tiny[0,16]} & 0 {\color{omniMuted}\tiny[0,16]} & 35 {\color{omniMuted}\tiny[18,57]} \\
        Hang mug on rack$^\dagger$ & 0 {\color{omniMuted}\tiny[0,16]} & 0 {\color{omniMuted}\tiny[0,16]} & 0 {\color{omniMuted}\tiny[0,17]} & 0 {\color{omniMuted}\tiny[0,18]} & 0 {\color{omniMuted}\tiny[0,16]} & 0 {\color{omniMuted}\tiny[0,16]} & 0 {\color{omniMuted}\tiny[0,17]} & 20 {\color{omniMuted}\tiny[8,42]} \\
        In-hand transfer & 25 {\color{omniMuted}\tiny[11,47]} & 55 {\color{omniMuted}\tiny[34,74]} & 20 {\color{omniMuted}\tiny[8,42]} & 0 {\color{omniMuted}\tiny[0,16]} & 20 {\color{omniMuted}\tiny[8,42]} & 20 {\color{omniMuted}\tiny[8,42]} & 5 {\color{omniMuted}\tiny[1,24]} & 100 {\color{omniMuted}\tiny[84,100]} \\
        Conveyor pick$^\dagger$ & 0 {\color{omniMuted}\tiny[0,16]} & 0 {\color{omniMuted}\tiny[0,16]} & 0 {\color{omniMuted}\tiny[0,16]} & 0 {\color{omniMuted}\tiny[0,17]} & 0 {\color{omniMuted}\tiny[0,16]} & 0 {\color{omniMuted}\tiny[0,16]} & 0 {\color{omniMuted}\tiny[0,16]} & 0 {\color{omniMuted}\tiny[0,16]} \\
        Ball-tray balancing$^\dagger$ & 0 {\color{omniMuted}\tiny[0,16]} & 0 {\color{omniMuted}\tiny[0,16]} & 0 {\color{omniMuted}\tiny[0,16]} & 0 {\color{omniMuted}\tiny[0,16]} & 0 {\color{omniMuted}\tiny[0,16]} & 0 {\color{omniMuted}\tiny[0,16]} & 0 {\color{omniMuted}\tiny[0,16]} & 0 {\color{omniMuted}\tiny[0,16]} \\
        Pouring & 0 {\color{omniMuted}\tiny[0,16]} & 20 {\color{omniMuted}\tiny[8,42]} & 10 {\color{omniMuted}\tiny[3,30]} & 0 {\color{omniMuted}\tiny[0,16]} & 0 {\color{omniMuted}\tiny[0,16]} & 0 {\color{omniMuted}\tiny[0,17]} & 0 {\color{omniMuted}\tiny[0,16]} & 70 {\color{omniMuted}\tiny[48,85]} \\
        \midrule
        \multicolumn{9}{@{}l}{\textit{Grounding and spatial relations}} \\
        Grab object from clutter & 85 {\color{omniMuted}\tiny[64,95]} & 40 {\color{omniMuted}\tiny[22,61]} & 45 {\color{omniMuted}\tiny[26,66]} & 70 {\color{omniMuted}\tiny[48,86]} & 35 {\color{omniMuted}\tiny[18,57]} & 40 {\color{omniMuted}\tiny[22,61]} & 21 {\color{omniMuted}\tiny[8,43]} & 90 {\color{omniMuted}\tiny[70,97]} \\
        Put object relative & 65 {\color{omniMuted}\tiny[43,82]} & 47 {\color{omniMuted}\tiny[27,68]} & 58 {\color{omniMuted}\tiny[36,77]} & 40 {\color{omniMuted}\tiny[22,61]} & 30 {\color{omniMuted}\tiny[14,52]} & 50 {\color{omniMuted}\tiny[30,70]} & 30 {\color{omniMuted}\tiny[14,52]} & 85 {\color{omniMuted}\tiny[64,95]} \\
        \midrule
        \multicolumn{9}{@{}l}{\textit{Symbolic and long-horizon}} \\
        Spell CAT & 55 {\color{omniMuted}\tiny[34,74]} & 5 {\color{omniMuted}\tiny[1,24]} & 10 {\color{omniMuted}\tiny[3,30]} & 15 {\color{omniMuted}\tiny[5,36]} & 10 {\color{omniMuted}\tiny[3,30]} & 0 {\color{omniMuted}\tiny[0,16]} & 0 {\color{omniMuted}\tiny[0,16]} & 90 {\color{omniMuted}\tiny[70,97]} \\
        Spell DOG & 10 {\color{omniMuted}\tiny[3,30]} & 0 {\color{omniMuted}\tiny[0,16]} & 0 {\color{omniMuted}\tiny[0,16]} & 10 {\color{omniMuted}\tiny[3,30]} & 35 {\color{omniMuted}\tiny[18,57]} & 0 {\color{omniMuted}\tiny[0,16]} & 0 {\color{omniMuted}\tiny[0,16]} & 85 {\color{omniMuted}\tiny[64,95]} \\
        Spell FISH & 5 {\color{omniMuted}\tiny[1,24]} & 0 {\color{omniMuted}\tiny[0,16]} & 0 {\color{omniMuted}\tiny[0,16]} & 5 {\color{omniMuted}\tiny[1,24]} & 10 {\color{omniMuted}\tiny[3,30]} & 0 {\color{omniMuted}\tiny[0,16]} & 0 {\color{omniMuted}\tiny[0,16]} & 90 {\color{omniMuted}\tiny[70,97]} \\
        Spell XDOF & 15 {\color{omniMuted}\tiny[5,36]} & 0 {\color{omniMuted}\tiny[0,16]} & 0 {\color{omniMuted}\tiny[0,16]} & 15 {\color{omniMuted}\tiny[5,36]} & 10 {\color{omniMuted}\tiny[3,30]} & 0 {\color{omniMuted}\tiny[0,16]} & 0 {\color{omniMuted}\tiny[0,16]} & 80 {\color{omniMuted}\tiny[58,92]} \\
        Spell ABC & 55 {\color{omniMuted}\tiny[34,74]} & 5 {\color{omniMuted}\tiny[1,24]} & 0 {\color{omniMuted}\tiny[0,16]} & 15 {\color{omniMuted}\tiny[5,36]} & 15 {\color{omniMuted}\tiny[5,36]} & 0 {\color{omniMuted}\tiny[0,16]} & 0 {\color{omniMuted}\tiny[0,16]} & 100 {\color{omniMuted}\tiny[84,100]} \\
        Spell YAM & 40 {\color{omniMuted}\tiny[22,61]} & 0 {\color{omniMuted}\tiny[0,16]} & 5 {\color{omniMuted}\tiny[1,24]} & 10 {\color{omniMuted}\tiny[3,30]} & 15 {\color{omniMuted}\tiny[5,36]} & 0 {\color{omniMuted}\tiny[0,16]} & 0 {\color{omniMuted}\tiny[0,16]} & 85 {\color{omniMuted}\tiny[64,95]} \\
        Spell AGI & 25 {\color{omniMuted}\tiny[11,47]} & 0 {\color{omniMuted}\tiny[0,16]} & 0 {\color{omniMuted}\tiny[0,16]} & 25 {\color{omniMuted}\tiny[11,47]} & 20 {\color{omniMuted}\tiny[8,42]} & 0 {\color{omniMuted}\tiny[0,16]} & 0 {\color{omniMuted}\tiny[0,16]} & 95 {\color{omniMuted}\tiny[76,99]} \\
        Spell BAIR & 15 {\color{omniMuted}\tiny[5,36]} & 0 {\color{omniMuted}\tiny[0,16]} & 0 {\color{omniMuted}\tiny[0,16]} & 10 {\color{omniMuted}\tiny[3,30]} & 0 {\color{omniMuted}\tiny[0,16]} & 0 {\color{omniMuted}\tiny[0,16]} & 0 {\color{omniMuted}\tiny[0,16]} & 85 {\color{omniMuted}\tiny[64,95]} \\
        Sort nuts and bolts$^\dagger$ & 0 {\color{omniMuted}\tiny[0,16]} & 0 {\color{omniMuted}\tiny[0,16]} & 0 {\color{omniMuted}\tiny[0,16]} & 0 {\color{omniMuted}\tiny[0,16]} & 0 {\color{omniMuted}\tiny[0,16]} & 0 {\color{omniMuted}\tiny[0,16]} & 0 {\color{omniMuted}\tiny[0,16]} & 75 {\color{omniMuted}\tiny[53,89]} \\
        Sort LEGO blocks$^\dagger$ & 0 {\color{omniMuted}\tiny[0,16]} & 0 {\color{omniMuted}\tiny[0,16]} & 0 {\color{omniMuted}\tiny[0,16]} & 0 {\color{omniMuted}\tiny[0,16]} & 0 {\color{omniMuted}\tiny[0,16]} & 0 {\color{omniMuted}\tiny[0,16]} & 0 {\color{omniMuted}\tiny[0,16]} & 80 {\color{omniMuted}\tiny[58,92]} \\
        Set up chess pieces$^\dagger$ & 0 {\color{omniMuted}\tiny[0,16]} & 0 {\color{omniMuted}\tiny[0,16]} & 0 {\color{omniMuted}\tiny[0,16]} & 0 {\color{omniMuted}\tiny[0,16]} & 0 {\color{omniMuted}\tiny[0,16]} & 0 {\color{omniMuted}\tiny[0,16]} & 0 {\color{omniMuted}\tiny[0,16]} & 0 {\color{omniMuted}\tiny[0,16]} \\
        \midrule
        \multicolumn{9}{@{}l}{\textit{Counting and memory}} \\
        Count prompted into box & 84 {\color{omniMuted}\tiny[62,94]} & 70 {\color{omniMuted}\tiny[48,86]} & 60 {\color{omniMuted}\tiny[39,78]} & 40 {\color{omniMuted}\tiny[22,61]} & 37 {\color{omniMuted}\tiny[19,59]} & 30 {\color{omniMuted}\tiny[15,52]} & 5 {\color{omniMuted}\tiny[1,24]} & 75 {\color{omniMuted}\tiny[53,89]} \\
        Count one into box & 68 {\color{omniMuted}\tiny[46,85]} & 100 {\color{omniMuted}\tiny[84,100]} & 60 {\color{omniMuted}\tiny[39,78]} & 53 {\color{omniMuted}\tiny[32,73]} & 35 {\color{omniMuted}\tiny[18,57]} & 65 {\color{omniMuted}\tiny[43,82]} & 55 {\color{omniMuted}\tiny[34,74]} & 100 {\color{omniMuted}\tiny[84,100]} \\
        Count two into box & 79 {\color{omniMuted}\tiny[57,92]} & 60 {\color{omniMuted}\tiny[39,78]} & 74 {\color{omniMuted}\tiny[51,88]} & 44 {\color{omniMuted}\tiny[23,67]} & 40 {\color{omniMuted}\tiny[22,61]} & 55 {\color{omniMuted}\tiny[34,74]} & 37 {\color{omniMuted}\tiny[19,59]} & 100 {\color{omniMuted}\tiny[84,100]} \\
        Count three into box & 70 {\color{omniMuted}\tiny[48,86]} & 53 {\color{omniMuted}\tiny[32,73]} & 56 {\color{omniMuted}\tiny[34,75]} & 21 {\color{omniMuted}\tiny[8,43]} & 16 {\color{omniMuted}\tiny[6,38]} & 45 {\color{omniMuted}\tiny[26,66]} & 32 {\color{omniMuted}\tiny[15,54]} & 95 {\color{omniMuted}\tiny[76,99]} \\
        Count four into box & 53 {\color{omniMuted}\tiny[32,73]} & 47 {\color{omniMuted}\tiny[27,68]} & 58 {\color{omniMuted}\tiny[36,77]} & 0 {\color{omniMuted}\tiny[0,18]} & 38 {\color{omniMuted}\tiny[18,61]} & 35 {\color{omniMuted}\tiny[18,57]} & 5 {\color{omniMuted}\tiny[1,24]} & 95 {\color{omniMuted}\tiny[76,99]} \\
        Multi-drawer search$^\dagger$ & 0 {\color{omniMuted}\tiny[0,16]} & 0 {\color{omniMuted}\tiny[0,16]} & 0 {\color{omniMuted}\tiny[0,16]} & 0 {\color{omniMuted}\tiny[0,17]} & 0 {\color{omniMuted}\tiny[0,16]} & 0 {\color{omniMuted}\tiny[0,16]} & 0 {\color{omniMuted}\tiny[0,16]} & 35 {\color{omniMuted}\tiny[18,57]} \\
        \midrule
        \textbf{Macro average (29 tasks)} & \textbf{28.3} & \textbf{17.7} & \textbf{15.7} & \textbf{13.5} & \textbf{12.8} & \textbf{12.1} & \textbf{6.5} & \textbf{72.6} \\
        \bottomrule
    \end{tabular}
    \caption{\textbf{Per-task binary success (\%) with Wilson 95\% confidence intervals.} Each cell reports valid-trial binary success rate (\%) and its Wilson 95\% interval \texttt{[lo,hi]} across 20 fixed seeds (excluding Tier~2 infrastructure errors). Tasks marked $^\dagger$ (8 of 29) were solved in 0 trials across all seven Tier~2 reference models. Post-RL \ourmodel (BF16) completes 421/580 trials (72.6\% binary success; 74.1\% ever-success) with zero infrastructure errors; under native FP8 serving, the same checkpoint reaches 69.0\% (400/580; \Cref{tab:eval-efficiency}). Tier~2 reference models act zero-shot under a separate protocol (not apples-to-apples).}
    \label{tab:eval-per-task}
\end{table}

\begin{table}[htbp]
    \centering
    \scriptsize
    \setlength{\tabcolsep}{2.1pt}
    \renewcommand{\colhead}[1]{{\color{omniMuted}\ttfamily\fontsize{6.5}{7.5}\selectfont #1}}
    \begin{tabular}{@{}lcccccccc@{}}
        \toprule
        \colhead{Task} & \colhead{Astra} & \colhead{Fable 5.2} & \colhead{Opus 5.5} & \colhead{Sol} & \colhead{Terra} & \colhead{3.8 Flash} & \colhead{Sonnet 5.5} & \colhead{\ourmodel (FP8)} \\
        \midrule
        \multicolumn{9}{@{}l}{\textit{Dexterity and dynamics}} \\
        Put bottles in bin & 0.58 / 26.7 & 0.34 / 21.7 & 0.14 / 21.6 & 0.31 / 56.6 & 0.25 / 15.9 & 0.17 / 20.5 & 0.00 / 15.2 & 0.97 / 0.52 \\
        Throw bottles in bin & 0.69 / 27.5 & 0.47 / 17.8 & 0.20 / 19.3 & 0.44 / 74.2 & 0.29 / 13.8 & 0.10 / 19.0 & 0.07 / 8.4 & 0.97 / 0.39 \\
        Turn mug upright & 0.27 / 15.5 & 0.05 / 20.7 & 0.05 / 22.1 & 0.23 / 45.4 & 0.09 / 12.6 & 0.02 / 19.3 & 0.05 / 4.8 & 1.00 / 0.35 \\
        Load plates into dish rack & 0.06 / 54.1 & 0.00 / 21.7 & 0.00 / 19.6 & 0.00 / 108.9 & 0.00 / 18.2 & 0.00 / 23.9 & 0.00 / 1.9 & 0.65 / 1.43 \\
        Sweep paper scraps$^\dagger$ & 0.00 / 2.4 & 0.01 / 5.9 & 0.00 / 4.6 & 0.01 / 25.4 & 0.00 / 2.9 & 0.00 / 8.5 & 0.00 / 0.9 & 0.15 / 2.16 \\
        Hang mug on rack$^\dagger$ & 0.00 / 32.7 & 0.00 / 21.6 & 0.00 / 28.0 & 0.00 / 57.0 & 0.00 / 14.7 & 0.00 / 20.3 & 0.00 / 8.5 & 0.28 / 2.05 \\
        In-hand transfer & 0.95 / 17.5 & 0.87 / 12.3 & 0.65 / 11.5 & 0.62 / 63.6 & 0.58 / 7.8 & 0.38 / 19.1 & 0.27 / 5.2 & 1.00 / 0.25 \\
        Conveyor pick$^\dagger$ & 0.02 / 1.3 & 0.00 / 3.1 & 0.00 / 1.6 & 0.00 / 1.0 & 0.00 / 0.8 & 0.00 / 4.6 & 0.00 / 1.1 & 0.13 / 1.07 \\
        Ball-tray balancing$^\dagger$ & 0.00 / 20.7 & 0.01 / 12.3 & 0.01 / 15.1 & 0.00 / 48.4 & 0.00 / 8.7 & 0.01 / 7.4 & 0.01 / 3.7 & 0.11 / 2.15 \\
        Pouring & 0.00 / 19.7 & 0.20 / 10.8 & 0.16 / 15.0 & 0.01 / 69.2 & 0.02 / 12.3 & 0.00 / 17.5 & 0.07 / 2.5 & 0.88 / 0.53 \\
        \midrule
        \multicolumn{9}{@{}l}{\textit{Grounding and spatial relations}} \\
        Grab object from clutter & 0.85 / 11.6 & 0.40 / 13.2 & 0.45 / 17.0 & 0.70 / 31.8 & 0.35 / 15.7 & 0.40 / 20.3 & 0.21 / 10.7 & 0.90 / 0.34 \\
        Put object relative & 0.67 / 7.7 & 0.50 / 6.9 & 0.63 / 10.9 & 0.52 / 5.5 & 0.42 / 7.9 & 0.58 / 10.6 & 0.36 / 6.5 & 0.92 / 0.31 \\
        \midrule
        \multicolumn{9}{@{}l}{\textit{Symbolic and long-horizon}} \\
        Spell CAT & 0.73 / 16.0 & 0.60 / 9.7 & 0.53 / 16.3 & 0.57 / 51.6 & 0.47 / 16.6 & 0.43 / 19.8 & 0.61 / 0.2 & 0.99 / 0.53 \\
        Spell DOG & 0.66 / 19.7 & 0.53 / 10.8 & 0.52 / 18.4 & 0.58 / 61.4 & 0.69 / 13.3 & 0.43 / 19.7 & 0.60 / 0.3 & 0.99 / 0.42 \\
        Spell FISH & 0.58 / 27.4 & 0.54 / 10.0 & 0.56 / 22.9 & 0.46 / 78.9 & 0.53 / 19.8 & 0.46 / 20.0 & 0.59 / 0.1 & 0.97 / 0.71 \\
        Spell XDOF & 0.63 / 27.2 & 0.55 / 7.0 & 0.51 / 26.4 & 0.54 / 69.2 & 0.50 / 20.4 & 0.50 / 18.9 & 0.57 / 0.1 & 0.96 / 0.94 \\
        Spell ABC & 0.82 / 15.7 & 0.56 / 12.1 & 0.51 / 17.2 & 0.56 / 42.3 & 0.54 / 14.0 & 0.44 / 22.2 & 0.60 / 0.1 & 0.99 / 0.41 \\
        Spell YAM & 0.72 / 17.6 & 0.54 / 11.3 & 0.54 / 19.3 & 0.57 / 50.3 & 0.50 / 19.2 & 0.44 / 19.3 & 0.60 / 0.2 & 0.98 / 0.53 \\
        Spell AGI & 0.59 / 21.5 & 0.53 / 14.8 & 0.45 / 24.6 & 0.56 / 50.5 & 0.61 / 19.9 & 0.40 / 18.1 & 0.62 / 0.3 & 0.99 / 0.41 \\
        Spell BAIR & 0.59 / 22.3 & 0.56 / 8.7 & 0.49 / 20.1 & 0.58 / 53.4 & 0.52 / 14.8 & 0.46 / 20.9 & 0.57 / 0.2 & 0.96 / 0.75 \\
        Sort nuts and bolts$^\dagger$ & 0.17 / 45.4 & 0.04 / 24.3 & 0.04 / 23.2 & 0.09 / 114.5 & 0.06 / 22.8 & 0.02 / 23.0 & 0.01 / 3.6 & 0.97 / 3.73 \\
        Sort LEGO blocks$^\dagger$ & 0.30 / 33.6 & 0.05 / 17.4 & 0.06 / 22.1 & 0.06 / 100.7 & 0.04 / 14.9 & 0.03 / 21.4 & 0.01 / 5.8 & 0.93 / 5.13 \\
        Set up chess pieces$^\dagger$ & 0.00 / 53.4 & 0.00 / 18.4 & 0.00 / 23.7 & 0.00 / 119.1 & 0.01 / 28.6 & 0.00 / 16.0 & 0.00 / 0.2 & 0.05 / 6.31 \\
        \midrule
        \multicolumn{9}{@{}l}{\textit{Counting and memory}} \\
        Count prompted into box & 0.87 / 11.4 & 0.77 / 7.5 & 0.77 / 9.5 & 0.43 / 35.9 & 0.48 / 14.2 & 0.41 / 17.9 & 0.13 / 6.1 & 0.79 / 0.67 \\
        Count one into box & 0.68 / 6.3 & 1.00 / 4.1 & 0.60 / 6.0 & 0.53 / 16.6 & 0.35 / 4.8 & 0.65 / 10.7 & 0.55 / 4.2 & 0.95 / 0.19 \\
        Count two into box & 0.89 / 7.3 & 0.68 / 7.7 & 0.84 / 8.5 & 0.53 / 26.8 & 0.55 / 9.5 & 0.68 / 16.8 & 0.50 / 7.5 & 1.00 / 0.19 \\
        Count three into box & 0.88 / 11.1 & 0.72 / 11.2 & 0.72 / 13.6 & 0.44 / 49.6 & 0.44 / 11.9 & 0.65 / 17.5 & 0.49 / 8.9 & 1.00 / 0.31 \\
        Count four into box & 0.82 / 10.3 & 0.54 / 8.4 & 0.74 / 11.8 & 0.28 / 43.2 & 0.58 / 8.7 & 0.69 / 18.6 & 0.30 / 9.0 & 0.95 / 0.49 \\
        Multi-drawer search$^\dagger$ & 0.00 / 9.4 & 0.00 / 8.6 & 0.00 / 17.3 & 0.00 / 27.5 & 0.00 / 9.4 & 0.00 / 16.0 & 0.00 / 0.7 & 0.51 / 4.71 \\
        \midrule
        \textbf{Macro average (29 tasks)} & \textbf{0.48} / 20.3 & \textbf{0.38} / 12.4 & \textbf{0.35} / 16.8 & \textbf{0.33} / 54.9 & \textbf{0.31} / 13.6 & \textbf{0.29} / 17.5 & \textbf{0.27} / 4.0 & \textbf{0.79 / 1.31} \\
        \bottomrule
    \end{tabular}
    \caption{\textbf{Per-task native task-progress score and mean wall-clock duration.} Each cell reports mean native task reward in $[0,1]$ / mean wall-clock duration in minutes over valid trials (under matched \texttt{env\_success} early termination for all systems; post-RL \ourmodel is profiled in native FP8 running live at 30\,Hz). Note that ABC's native spelling verifiers initialize at 0.60 (3-letter words) or 0.57 (4-letter words) before any robot motion (\Cref{app:eval:protocol}).}
    \label{tab:eval-per-task-progress}
\end{table}

\clearpage